\pdfoutput=1
\documentclass{article} 
\usepackage{iclr2027_conference,times}

\usepackage{amsmath,amsfonts,bm}

\def\eqref#1{equation~\ref{#1}}

\def\1{\bm{1}}

\def\va{{\bm{a}}}

\def\vc{{\bm{c}}}
\def\vd{{\bm{d}}}
\def\ve{{\bm{e}}}
\def\vf{{\bm{f}}}
\def\vg{{\bm{g}}}

\def\vp{{\bm{p}}}

\def\vr{{\bm{r}}}

\def\vu{{\bm{u}}}
\def\vv{{\bm{v}}}
\def\vw{{\bm{w}}}
\def\vx{{\bm{x}}}
\def\vy{{\bm{y}}}
\def\vz{{\bm{z}}}

\def\mA{{\bm{A}}}

\def\mI{{\bm{I}}}
\def\mJ{{\bm{J}}}

\DeclareMathAlphabet{\mathsfit}{\encodingdefault}{\sfdefault}{m}{sl}
\SetMathAlphabet{\mathsfit}{bold}{\encodingdefault}{\sfdefault}{bx}{n}

\def\gA{{\mathcal{A}}}

\def\gC{{\mathcal{C}}}
\def\gD{{\mathcal{D}}}

\def\gL{{\mathcal{L}}}

\def\gN{{\mathcal{N}}}

\def\gR{{\mathcal{R}}}

\newcommand{\E}{\mathbb{E}}

\newcommand{\R}{\mathbb{R}}

\newcommand{\KL}{D_{\mathrm{KL}}}

\DeclareMathOperator*{\argmin}{arg\,min}

\usepackage{amsmath,amssymb,amsthm}
\usepackage{url}
\usepackage{graphicx}
\usepackage{microtype}
\newtheorem{theorem}{Theorem}
\newtheorem{lemma}{Lemma}
\newtheorem{corollary}{Corollary}
\newtheorem{proposition}{Proposition}
\usepackage{algorithm,algpseudocode}
\usepackage{float}
\usepackage{booktabs}
\usepackage{subcaption}
\usepackage{multirow}
\usepackage{array,longtable}
\newcolumntype{L}[1]{>{\raggedright\arraybackslash}p{#1}}
\usepackage{hyperref}
\hypersetup{hidelinks}

\providecommand{\vdelta}{\bm{\delta}}
\providecommand{\vtau}{\bm{\tau}}
\providecommand{\valpha}{\bm{\alpha}}
\providecommand{\vR}{\bm{R}}
\providecommand{\vU}{\bm{U}}
\usepackage{pifont}

\title{Learning Inference Clocks for Finite-Step\\Generative ODEs}

\author{%
Zinuo You$^{1}$,\ \ Zijian Shi$^{2}$,\ \ Xin Tian$^{3}$,\ \ Hongbo Bo$^{1}$,\ \ Pengju Zhang$^{4}$ \\[6pt]
\normalfont $^{1}$University of Bristol \quad $^{2}$Xiaohongshu \quad $^{3}$University of Oxford \quad $^{4}$Aalto University
}
\iclrfinalcopy
\begin{document}
\maketitle

\begin{abstract}
Finite-step sampling from generative ODEs depends on where a solver evaluates the frozen vector field. We present the Generative Inference Clock Optimization (GICO), an offline method for utility-aware allocation with the generator and solver fixed. A clock is a normalized flow-time density whose inverse CDF yields a grid at the requested evaluation budget. A surrogate fitted to completed-solve utility weights reference densities to anchor a policy conditioned on context, solver, and budget. It guides regularized refinement without further generator evaluations or differentiation through the generator. An exact finite-budget adjoint identity links solver defects to terminal utility; smooth asymptotics motivate a separate allocation surrogate. Experiments cover temporal sequences, molecular 3D coordinates, and images. Temporal errors decrease by up to 10.0\% and Kabsch RMSD by 5.4--7.9\% relative to uniform grids. Deterministic GICO attains the lowest mean FID in 10/12 low-resolution image settings; its stochastic extension leads in the other two. FID reductions over fixed-reference envelopes reach 30.9\%. At full observation budgets on frozen SANA, GICO-global outperforms Bayesian optimization and GICO-prompt outperforms PPO-style clock policies on ImageReward and VQAScore at all tested NFEs. Ablations isolate weighting and refinement gains beyond selection and averaging; held-out tests support context and budget transfer without refitting.
\end{abstract}

\section{Introduction}
Continuous-time generative models transport a source distribution toward a data distribution using learned dynamics. Diffusion and score-based models derive sampling dynamics from a prescribed corruption process; continuous normalizing flows, flow matching, and rectified flow learn transport fields directly or along chosen paths~\citep{chen2018neuralode,grathwohl2019ffjord,ho2020ddpm,song2021scorebased,lipman2023flowmatching,liu2023rectifiedflow}. Smoothly increasing time changes with fixed endpoints preserve the exact ODE endpoint. Finite-step integration, however, generally breaks this invariance: the numerical endpoint depends on where the solver evaluates the frozen field.

For a generic generative ODE, we ask: \emph{with the field, solver, and number of function evaluations (NFE) fixed, how should evaluations be allocated to improve terminal utility?} Probability paths and couplings can ease integration~\citep{lipman2023flowmatching,liu2023rectifiedflow,tong2024otcfm}, but do not by themselves determine the finite-budget grid best suited to a chosen utility. General transport fields also need not inherit a prescribed diffusion noise coordinate (Appx.~\ref{app:coordinate-clocks}). The utility-aware allocation must thus account for how finite-step numerical errors affect the quality measure evaluated on the completed samples. Existing methods optimize direct sampling grids~\citep{sabour2024align,tong2024learning} or learn reward-driven instance-adaptive schedules~\citep{ye2025schedule,ding2025rass,yu2026instance}; continuous trajectory transformations can support transfer across NFEs~\citep{min2026bezierflow}. We explore offline contextual policy optimization: learning a reusable allocation policy from fixed completed-solve utilities while keeping the field and solver rule fixed. This requires a shared clock representation and a learning procedure that converts finite reference-clock evidence into conditional allocations across contexts and NFE budgets, without per-setting optimization at deployment.

\textbf{Generative Inference Clock Optimization} predicts a normalized flow-time density. Inverse cumulative distribution function (CDF) decoding separates allocation from the solver's node count, while continuous NFE conditioning adapts the density to the requested budget. The resulting policy deploys at unseen contexts and NFEs without refitting. A utility surrogate fitted to completed solves weights reference densities to form an anchor and guides Kullback--Leibler (KL)-regularized refinement. Deployment requires neither surrogate scoring nor additional generator evaluations.

The learning construction and allocation analysis have distinct roles. A KL-regularized utility tilt defines a law over reference clocks; its forward-KL projection gives the weighted-mean density anchor, not a law over clocks. Separately, an exact finite-budget adjoint identity links signed solver defects to terminal-utility error. Its smooth asymptotic specialization motivates utility supervision rather than a field-only error proxy. GICO learns from measured finite-step utility, without computing adjoints or defect profiles. Neither analysis provides an unconditional guarantee for a fitted policy.

Our contributions are: (i) an offline utility-supervised clock policy using reference-weighted density anchors and regularized refinement; (ii) an exact finite-budget defect identity and a distinct asymptotic allocation surrogate; and (iii) matched-NFE experiments across temporal, molecular, and image tasks, including selection, weighting, refinement, representation, context, and held-out-budget controls. The deterministic policy deployment takes approximately 0.45--13.56 ms at batch size 64 across tasks (Appx.~\ref{app:policy-latency}). Anonymized code is available: \url{https://anonymous.4open.science/r/GenODE-Inference-6A5B}.

\section{Related Work}

\textbf{Continuous-time generative models.}
Neural ODEs define continuous-depth dynamics, and continuous normalizing flows use invertible ODE transport and the instantaneous change-of-variables formula for likelihood modeling~\citep{chen2018neuralode,grathwohl2019ffjord}. Diffusion and score-based models reverse a prescribed corruption process; with exact scores, their probability-flow ODEs share marginals with the stochastic dynamics~\citep{ho2020ddpm,song2021scorebased}. Flow matching, rectified flow, stochastic interpolants, and conditional flow matching train velocity fields along prescribed probability paths or couplings~\citep{lipman2023flowmatching,liu2023rectifiedflow,albergo2023stochastic,tong2024otcfm}. These choices shape the trajectory geometry and integration difficulty, but local numerical fidelity and downstream generation utility are distinct objectives. GICO complements field and path design by changing where a frozen field is evaluated, not how its transport is learned.

\textbf{Finite-step sampling and acceleration.}
DDIM, DPM-Solver, DEIS, EDM, and UniPC accelerate sampling through solver design~\citep{song2021ddim,lu2022dpmsolver,zhang2023deis,karras2022edm,zhao2023unipc}; realized NFE distinguishes field-evaluation cost from step count. AYS, GITS, and OTS optimize discretization grids~\citep{sabour2024align,chen2024trajectory,xue2024accelerating}. Bespoke Solvers learn a solver tailored to a pretrained generative flow, while Differentiable Solver Search jointly searches timesteps and solver coefficients~\citep{shaul2024bespoke,wang2025dss}. LD3 and S4S use teacher-output matching, with S4S also learning solver coefficients~\citep{tong2024learning,frankel2025s4s}. B\'{e}zierFlow learns continuous trajectory transformations that transfer across NFEs~\citep{min2026bezierflow}. Score-Optimal, Entropic Time, and SharpEuler derive field-, information-, or acceleration-based scheduling criteria~\citep{williams2024score,stancevic2025entropic,gupta2026sharpeuler}. TPDM and RaSS adapt solver decisions during generation~\citep{ye2025schedule,ding2025rass}, while the James--Stein policy scheduler learns an instance-level interval policy by policy gradients~\citep{yu2026instance}. GICO also relates to weighted policy fitting~\citep{peng2019awr} and offline optimization through learned objective models~\citep{trabucco2021coms}. Its utility-weighted anchors and surrogate refinement act in the node-count-independent density space, amortizing allocation across contexts, solvers, and budgets while keeping the field and solver rule fixed. The matched-NFE comparisons retain method-specific supervision, documented in Appx.~\ref{app:method-comparison}.

\section{Preliminaries: Inference Clocks and Utility Tilting}
\label{sec:prelim}

\subsection{Inference clocks as flow-time densities}
Let \(\vc\) denote the context and \(\vx_0\sim p_0(\cdot\mid\vc)\). We use column vectors and the Jacobian convention \([\mJ_{\vx}\vf]_{ij}=\partial f_i/\partial x_j\). The frozen generative ODE is defined by
\begin{equation}
\label{eq:generative-ode}
\frac{\mathrm{d}\vx_t}{\mathrm{d} t}
=
\vv_{\theta}(\vx_t,t;\vc),
\qquad t\in[0,1].
\end{equation}
An \emph{inference clock} allocates solver evaluations over flow time \(t\), represented as a positive normalized density
\begin{equation}
\label{eq:clock-density-space}
\gR
=
\left\{
\rho\in L^1([0,1]):
\rho(t)>0\ \text{a.e.},
\int_0^1\rho(t)\,\mathrm{d}t=1
\right\}.
\end{equation}
For \(\rho\in\gR\), define its cumulative mass and inverse
\begin{equation}
\label{eq:clock-cdf}
F_\rho(t)=\int_0^t\rho(a)\,\mathrm{d}a,
\qquad
\phi_\rho(\lambda)
=
\inf\{t\in[0,1]:F_\rho(t)\ge\lambda\},
\qquad \lambda\in[0,1].
\end{equation}
Here, \(\lambda\) is clock time and \(t=\phi_\rho(\lambda)\) is flow time. Positivity almost everywhere makes \(F_\rho\) continuous and strictly increasing. Let \(s\) be the solver, \(b\) its realized NFE, and \(K=K_s(b)\) its macro-step count. The boundaries are
\begin{equation}
\label{eq:inverse-cdf-nodes}
\tau_k^{\rho,s,b}
=
\phi_\rho\left(\frac{k}{K}\right),
\qquad k=0,\ldots,K.
\end{equation}
Internal field evaluations follow the fixed solver rule. Each interval carries density mass \(1/K\), so greater density allocates finer resolution. Write \(\tau_k^\rho:=\tau_k^{\rho,s,b}\) and \(\Delta t_k^\rho:=\tau_{k+1}^\rho-\tau_k^\rho\).

For a given partition of flow time into \(B\) bins, positive probability masses \(\vp\in\Delta_B^\circ\) define a piecewise-constant density \(\rho_\vp\), constant within each bin. Here, \(\Delta_B\) is the probability simplex. Its dimension is independent of \(K\), so prediction, averaging, and regularization share the same allocation space as the node count changes. Appx.~\ref{app:density-representation} provides the numerical realization.

Smooth re-clocking preserves the exact ODE endpoint. At finite NFE, however, applying the solver on the induced \(t\)-grid need not coincide with integrating the transformed ODE uniformly in clock time. Here, clocks specify node placement for the original field and solver. Appx.~\ref{app:reclocked}--\ref{app:node-density} derive the time change, an Euler example of finite-step dependence, and the node-density interpretation.

\begin{figure}[t]
\centering
\includegraphics[width=\linewidth]{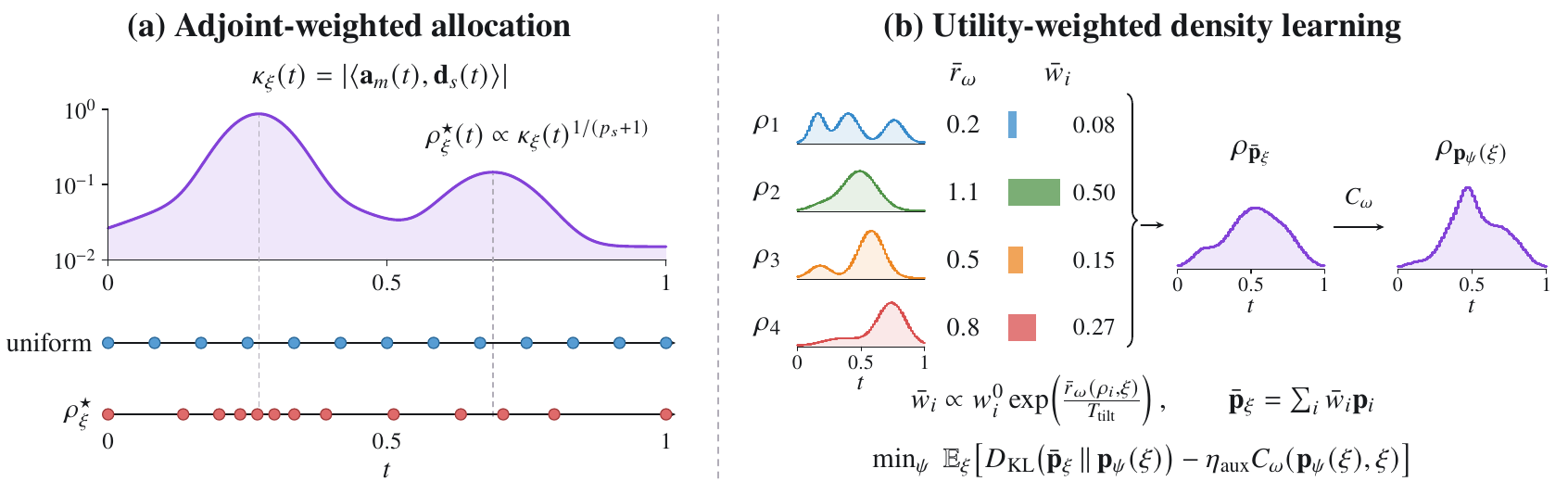}
\caption{Utility-specific clock allocation: analysis and learning. \textbf{(a)} Adjoint-weighted asymptotics explain how terminal utility shapes the preferred allocation of the surrogate (Sec.~\ref{sec:fermat}). \textbf{(b)} A fitted utility surrogate weights reference densities to construct an anchor and guide regularized refinement of a conditional clock policy (Sec.~\ref{sec:implementation}).}
\label{fig:fermat-doob}
\end{figure}

\subsection{Finite-step utility and its tilted clock law}
\label{sec:doob}
Let \(\xi=(m,s,b,\vc)\) collect the task, solver, budget, and context. The utility specification \(m\) fixes the metrics, transformations, and scalarization weights throughout each learning problem. A clock induces the numerical endpoint
\begin{equation}
\label{eq:finite-solver-endpoint}
\widehat{\vx}_1^\rho
=
\operatorname{Solve}_s
\left(
\vv_\theta,\vx_0,\vc,
\vtau^{\rho,s,b}
\right).
\end{equation}
For a fixed higher-is-better utility \(U_m\), possibly evaluated jointly on a batch of endpoints, define
\begin{equation}
\label{eq:terminal-score-main}
S_\xi(\rho)
=
\E\!\left[
U_m(\widehat{\vx}_1^\rho,\vc)
\mid \rho,\xi
\right].
\end{equation}
Selecting a whole clock at \(\xi\) is a contextual-bandit decision with expected utility \(S_\xi(\rho)\), averaging source and evaluation randomness. A reference law \(q_0(\mathrm d\rho\mid\xi)\) on a measurable feasible family \(\gR_{\mathrm f}\subseteq\gR\) gives the KL-regularized objective:
\begin{equation}
\label{eq:kl-regularized-main}
\max_{\pi\ll q_0}
\left\{
\E_{\rho\sim\pi}[S_\xi(\rho)]
-
\frac{1}{\beta}
\KL\!\left(\pi\,\|\,q_0\right)
\right\}.
\end{equation}
For \(\beta>0\), \(0<Z_\beta(\xi)<\infty\), and finite expected utility and KL of the tilted law, the unique solution is
\begin{equation}
\label{eq:utility-tilted-law-main}
Z_\beta(\xi)
=
\int_{\gR_{\mathrm f}}
e^{\beta S_\xi(\widetilde\rho)}
q_0(\mathrm{d}\widetilde\rho\mid\xi),
\qquad
\pi_\beta^\star(\mathrm{d}\rho\mid\xi)
=
\frac{e^{\beta S_\xi(\rho)}}{Z_\beta(\xi)}
q_0(\mathrm{d}\rho\mid\xi).
\end{equation}
This Gibbs variational characterization (Appx.~\ref{app:kl-tilt}) turns clock preferences into a regularized target distribution. The reference law determines accessible clocks; \(\beta\) controls how strongly utility changes their relative weights. A density \(\rho\) allocates evaluations over time, whereas \(\pi_\beta^\star\) assigns probability to entire clocks. The target law in Eq.~(\ref{eq:utility-tilted-law-main}) applies directly to finite-budget utility. Sec.~\ref{sec:implementation} constructs learning targets using its finite-reference specialization (Alg.~\ref{alg:gico}), while Sec.~\ref{sec:fermat} analyzes the source of utility-dependent preferences.

\section{Learning Inference Clocks from Completed Solves}
\label{sec:implementation}

\begin{algorithm}[H]
\caption{Generative Inference Clock Optimization (GICO)}
\label{alg:gico}

\begin{algorithmic}[1]
\Require Frozen field \(\vv_\theta\), settings \(\Xi\), reference families \(\{\gC_\xi\}\), and utility specification \(m\).
\Ensure Deterministic density policy \(\vp_\psi\) or stochastic clock policy \(P_\psi\)
\State Collect reference-clock utilities and paired uniform measurements before fitting (Eq.~(\ref{eq:empirical-utility-main})).
\State Fit the utility surrogate \(\vr_\omega\) by ranking and regression (Eq.~(\ref{eq:surrogate-loss-main})).
\State Construct utility-weighted anchors (Eq.~(\ref{eq:policy-candidate-weights-main}); stochastic: Appx.~\ref{app:causal-doob-distillation}).
\State Optimize the anchored policy objective (Eq.~(\ref{eq:policy-kl-main}); stochastic: Appx.~\ref{app:causal-doob-distillation}).
\State For a requested setting, predict or sample a density and decode its grid by Eq.~(\ref{eq:inverse-cdf-nodes}).
\State \Return the conditional clock policy.
\end{algorithmic}
\end{algorithm}

\subsection{Measured utilities and the utility surrogate}
For each \(\xi\), let \(\gC_\xi=(\rho_i)_{i=1}^{n_\xi}\) contain reference clocks with positive base weights \(w_i^0(\xi)\) summing to one. They define the empirical design law \(q_{0,n_\xi}=\sum_i w_i^0(\xi)\delta_{\rho_i}\). For collected references, source draws \(\gD_\xi=\{\vx_0^{(r)}\}_{r=1}^{N_\xi}\) shared with the uniform anchor give
\begin{equation}
\label{eq:empirical-utility-main}
\widehat{\vu}_i(\xi)
=
\widehat{\vU}_{m,\gD_\xi}
\!\left(
\left\{
\operatorname{Solve}_s(
\vv_\theta,\vx_0^{(r)},\vc,
\vtau^{\rho_i,s,b}
)
\right\}_{r=1}^{N_\xi},
\vc
\right),
\qquad
\widehat S_i(\xi)
=
\widetilde{\valpha}_m^\top
\widehat{\vu}_i(\xi).
\end{equation}
Here \(\widehat{\vU}_{m,\gD_\xi}\) averages samplewise components over draws or evaluates batchwise components jointly. The nonnegative component weights are fixed by the utility specification. The target can thus express sample quality or a distributional criterion, rather than only fidelity to a high-accuracy numerical endpoint or rollout. The metric estimators and scalarizations are specified in Appx.~\ref{app:rows-settings-candidates}--\ref{app:evaluation-protocol}.

The \emph{utility surrogate} \(\vr_\omega(\rho,\xi)\) predicts utility components, with scalar score \(\bar r_\omega(\rho,\xi)=\widetilde{\valpha}_m^\top\vr_\omega(\rho,\xi)\). It is fitted to the measured reference utilities using
\begin{equation}
\label{eq:surrogate-loss-main}
\min_\omega\
\gL_{\mathrm{surr}}(\omega)
=
\gL_{\mathrm{rank}}(\omega)
+
\lambda_{\mathrm{reg}}
\gL_{\mathrm{reg}}(\omega).
\end{equation}
Ranking learns the within-setting preferences; regression calibrates score gaps for Gibbs weighting, whose effective temperature depends on score scale. The collected utilities remain fixed throughout surrogate and policy fitting. The surrogate predicts clock utilities rather than target samples. Objective and fitting details are in Appx.~\ref{app:surrogate-implementation} and \ref{app:training-settings}.

\subsection{Utility-weighted density targets}
Let \(\vp_i\) denote the bin masses of \(\rho_i\). The surrogate scores every reference in \(\gC_\xi\), including unmeasured context--clock pairs. Applying the finite-reference tilt to these predictions with \(\beta=1/T_{\mathrm{tilt}}\) gives
\begin{equation}
\label{eq:policy-candidate-weights-main}
\begin{aligned}
\bar w_i(\xi)
&=
\frac{w_i^0(\xi)e^{\bar r_\omega(\rho_i,\xi)/T_{\mathrm{tilt}}}}
{\sum_{j=1}^{n_\xi}w_j^0(\xi)e^{\bar r_\omega(\rho_j,\xi)/T_{\mathrm{tilt}}}},\\
\bar{\vp}_\xi
&=
\sum_{i=1}^{n_\xi}\bar w_i(\xi)\vp_i
=
\argmin_{\vp\in\Delta_B}
\sum_{i=1}^{n_\xi}\bar w_i(\xi)\KL(\vp_i\,\|\,\vp).
\end{aligned}
\end{equation}
Eq.~(\ref{eq:policy-candidate-weights-main}) defines the finite tilted clock law \(\widehat\pi_\omega=\sum_i\bar w_i\delta_{\rho_i}\) and its forward-KL projection: the weighted-mean density anchor (Appx.~\ref{app:finite-buffer-tilt}). Linear reconstruction gives \(\rho_{\bar\vp_\xi}=\sum_i\bar w_i\rho_{\vp_i}\), so the anchor remains a normalized density in the same family. It thus averages reference allocations in a common, node-count-independent density space, rather than selecting one clock or averaging individual grid nodes.

\subsection{Anchored conditional policy optimization}
The deterministic policy predicts \(\vp_\psi(\xi)\in\Delta_B^\circ\). Let \(C_\omega(\vp,\xi)\) be a normalized utility score derived from the frozen utility surrogate (Appx.~\ref{app:policy-implementation}). For \(\eta_{\mathrm{aux}}\ge0\), we minimize
\begin{equation}
\label{eq:policy-kl-main}
\min_\psi\ \gL_{\mathrm{pol}}(\psi)
=
\E_\xi\!\left[
\KL(\bar{\vp}_\xi\,\|\,\vp_\psi(\xi))
-\eta_{\mathrm{aux}} C_\omega(\vp_\psi(\xi),\xi)
\right].
\end{equation}
This KL acts on allocation densities, not laws over clocks, and equals the utility-weighted forward KL from reference allocations up to a constant. At \(\eta_{\mathrm{aux}}=0\), the per-setting optimum is the centroid. For \(\eta_{\mathrm{aux}}>0\), a per-setting solution with objective value no greater than the anchor's can depart from it only if the surrogate-utility gain offsets the KL penalty. This permits refinement beyond the scored clocks while regularizing departures from the anchor, with a local natural-gradient interpretation under the categorical Fisher metric (Appx.~\ref{app:finite-buffer-tilt}). Thus, the shared policy amortizes this optimization across contexts, solvers, and budgets; Eq.~(\ref{eq:inverse-cdf-nodes}) then converts the predicted density into the grid at the requested solver budget. Parameterization and fitting details are in Appx.~\ref{app:implementation}--\ref{app:hyperparameters}.

\textbf{Stochastic extension.}
The same utility-weighted reference law supports a stochastic policy: weighted autoregressive likelihood fits a distribution over clock representations, while expected surrogate utility guides refinement over its samples. A clock is sampled before ODE integration. Appx.~\ref{app:sequential-doob}--\ref{app:causal-doob-distillation} relate the population likelihood target to the Doob transform on clock-construction paths and define the empirical target and objective.

\section{Allocation Analysis and Learning Interpretation}
\label{sec:fermat}

Fix a source draw and \((m,s,\vc)\). For smooth one-step maps and utility \(u_m\), the exact finite-budget utility error is \(-\sum_k\langle\bar\va_{k+1},\vdelta_{s,k}^\rho\rangle\), using full local defects and averaged discrete adjoints (Appx.~\ref{app:effective-medium}). This identity retains nonlinear propagation without a small-step approximation. Under the stated smoothness and stability assumptions, an order-\(p_s\) solver's principal defect \(\vd_s(\vx_t,t;\vc)(\Delta t)^{p_s+1}\) and continuous adjoint \(\va_m(t)=[\mJ_{\vx}\Phi_{t,1}(\vx_t)]^\top\nabla_{\vx}u_m(\vx_1,\vc)\), with exact flow map \(\Phi\), give, as \(K=K_s(b_K)\to\infty\),
\begin{equation}
\label{eq:adjoint-defect-main}
u_m(\widehat{\vx}_1^\rho,\vc)-u_m(\vx_1,\vc)
=
-\sum_{k=0}^{K-1}
\left\langle
\va_m(\tau_{k+1}^\rho),
\vd_s(\vx_{\tau_k^\rho},\tau_k^\rho;\vc)
\right\rangle
(\Delta t_k^\rho)^{p_s+1}
+
o(K^{-p_s}),
\end{equation}
uniformly over common density bounds \(0<\rho_{\min}\le\rho\le\rho_{\max}<\infty\). Both forms weight defects by terminal sensitivity rather than their norms, and retain signed cancellation. Appx.~\ref{app:effective-medium} also bounds the finite-budget linearization remainder and gives a sufficient condition for allocation improvement; large numerical amplification can make this bound loose.

To isolate the allocation effect, consider a nonnegative profile \(\kappa_\xi(t)\) that ignores signed cancellation and is treated as clock-independent. Inverse-CDF placement gives approximate local widths \([K\rho(t)]^{-1}\) and interval count \(K\rho(t)\,\mathrm{d}t\), yielding the allocation surrogate
\begin{equation}
\label{eq:fermat-action-main}
\gA_{\xi,K}^{\mathrm{disc}}(\rho)
=
\sum_{k=0}^{K-1}
\kappa_\xi(\tau_k^\rho)
(\Delta t_k^\rho)^{p_s+1}
\ \approx\
\gA_\xi(\rho)
:=
K^{-p_s}
\int_0^1
\kappa_\xi(t)\rho(t)^{-p_s}\,\mathrm{d}t.
\end{equation}
For smooth utilities, an average or envelope of \(\lvert\langle\va_m(t),\vd_s(\vx_t,t;\vc)\rangle\rvert\) motivates \(\kappa_\xi\). This clock-independent profile is a surrogate, not an exact low-NFE or nonsmooth-utility representation. If \(\kappa_\xi>0\) almost everywhere and \(\kappa_\xi^{1/(p_s+1)}\in L^1\), strict convexity gives the unique unconstrained surrogate minimizer
\begin{equation}
\label{eq:fermat-optimal-density-main}
\rho_\xi^\star(t)
=
\frac{
\kappa_\xi(t)^{1/(p_s+1)}
}{
\int_0^1
\kappa_\xi(a)^{1/(p_s+1)}\,\mathrm{d}a
}.
\end{equation}
This assigns denser resolution where local defects have larger propagated effects on terminal utility (Appx.~\ref{app:fermat-action}). For a fixed profile, \(K^{-p_s}\) changes only the surrogate's scale, not its optimum. Finite-budget preferences can differ beyond this leading-order model. GICO thereby shares an allocation representation across budgets but allows the predicted density to depend on NFE, using completed-solve utility as supervision.

\textbf{A synthetic example.} In an exactly solvable two-dimensional ODE, analytical allocations reduce Euler terminal-utility error by \(14.77\%/43.47\%\) for two utilities at NFE 2 and \(20.05\%/49.10\%\) at NFE 4. Full-defect identities remain exact where leading-order predictions are inaccurate (Appx.~\ref{app:fermat-action}).

\textbf{Connection to learning.}
For smooth utilities, the finite-budget identity exposes signed, propagated defects. The asymptotic profile in Eq.~(\ref{eq:fermat-optimal-density-main}) is an allocation surrogate, not a target computed by GICO (Fig.~\ref{fig:fermat-doob}a). The implemented method instead uses measured finite-step utilities to form a finite-support Gibbs tilt over references. Its forward-KL centroid is the exact density-space projection of that weighted reference law and supplies one allocation anchor (Fig.~\ref{fig:fermat-doob}b), not a distribution over whole clocks. The conditional policy is then refined by Eq.~(\ref{eq:policy-kl-main}). Proposition~\ref{prop:calibrated-refinement} gives a sufficient true-utility improvement condition when surrogate error is controlled at both the anchor and refined allocation; neither the KL penalty nor accuracy on reference clocks alone guarantees this condition.

\section{Experiments}
\label{sec:experiments}
\textbf{Protocol and setup.}
Experiments and comparisons fix the generator, context encoder, solver, realized NFE, and source seeds; test data are excluded from fitting and selection. Temporal sequences (solar, traffic, weather~\citep{godahewa2021monash}) and molecular relaxation coordinates (sets 1--3; Appx.~\ref{app:data-calibration}) use four solvers; CIFAR-10~\citep{krizhevsky2009learning} and EDM-prepared ImageNet-64~\citep{karras2022edm} use Euler. References include uniform, Late-$p$, transferred AYS/GITS/OTS, a FlowTS-inspired $t$-power clock, and reversals~\citep{sabour2024align,chen2024trajectory,xue2024accelerating,hu2024flowts}. Appx.~\ref{app:clock-mapping-solver-semantics}, \ref{app:data-calibration}, and \ref{app:evaluation-protocol} specify the mappings and evaluation. COCO~\citep{lin2014coco} uses frozen SANA/FlowEuler and SD1.5/iPNDM-2~\citep{xie2025sana,rombach2022latent}, comparing deterministic global and prompt-conditioned GICO (Appx.~\ref{app:t2i-protocol}--\ref{app:t2i-baselines}).

\subsection{Low-NFE Downstream Performance}
\label{sec:low-nfe-performance}

\textbf{Temporal and 3D.}
GICO improves over fixed-reference envelopes in 20/24 temporal and all 24 molecular aggregate cells (Tabs.~\ref{tab:GICO-temporal-low-nfe}--\ref{tab:GICO-3d-low-nfe}), using four-solver means at the final 20k field checkpoint. C, M, and K denote rCRPS, rMASE, and rKabsch relative to uniform (lower is better); U is dynamics utility \(U_{\rm comp}\), excluding Kabsch (higher is better). Envelopes select within each family/solver and then select a family after solver averaging, rather than using a solver-wise oracle. Traffic and weather improve both temporal metrics at every tested NFE; across the 20 winning temporal cells, errors decrease by 1.1--10.0\% relative to uniform. Molecular Kabsch root-mean-square deviation (RMSD) falls by 5.4--7.9\%; dynamics utility remains positive throughout. These gains cover coordinate fidelity and the fitted velocity/acceleration terms (Eq.~(\ref{eq:empirical-utility-main}); Appx.~\ref{app:rows-settings-candidates}), not just coordinate error. Appendix SDs report solver spread (Appx.~\ref{app:result-conventions}) and matched comparisons (Appx.~\ref{app:matched-comparisons}).

\textbf{Low-resolution images.}
Deterministic GICO lowers mean FID versus the fixed-reference envelope in all 12 settings and leads all evaluated methods in 10/12 (Tab.~\ref{tab:GICO-image-low-nfe-diagnostic}); stochastic GICO leads CIFAR-10 RF++ at NFE 8 and ImageNet-64 RF++ at NFE 4. ImageNet-64 EDM-VE$\to$RF FID at NFE 8 falls from 21.820 to 15.077, a 30.9\% reduction. Kernel Inception Distance (KID) supplies supervision, whereas Fréchet Inception Distance (FID), Inception Score (IS), precision, and recall are evaluation-only metrics, so the FID gains extend beyond the fitting metric. Across temporal, molecular, and image studies, deterministic GICO improves 85/96 aggregate mean cells over fixed-reference envelopes: 20/24, 24/24, and 41/48. Full tables are in Appx.~\ref{app:full-temporal-results}--\ref{app:full-image-results}.

\begin{table*}[!t]
\begin{minipage}[t]{0.52\linewidth}
\caption{Temporal: GICO / reference envelope.}
\label{tab:GICO-temporal-low-nfe}
\centering\small
\setlength{\tabcolsep}{2pt}
\renewcommand{\arraystretch}{1.05}
\resizebox{\linewidth}{!}{%
\begin{tabular}{@{}lcccc@{}}
\toprule
Dataset & NFE 4 & NFE 6 & NFE 8 & NFE 10 \\
\midrule
Solar/C & \textbf{0.961}/0.998 & \textbf{0.958}/0.993 & 1.004/\textbf{0.987} & 1.007/\textbf{0.990} \\
Solar/M & \textbf{0.989}/1.000 & \textbf{0.982}/0.997 & 1.005/\textbf{0.993} & 1.002/\textbf{0.986} \\
\addlinespace[2pt]
Traffic/C & \textbf{0.980}/0.983 & \textbf{0.963}/0.971 & \textbf{0.958}/0.968 & \textbf{0.958}/0.971 \\
Traffic/M & \textbf{0.946}/0.961 & \textbf{0.928}/0.940 & \textbf{0.910}/0.924 & \textbf{0.908}/0.914 \\
\addlinespace[2pt]
Weather/C & \textbf{0.934}/0.950 & \textbf{0.925}/0.934 & \textbf{0.914}/0.929 & \textbf{0.914}/0.934 \\
Weather/M & \textbf{0.925}/0.932 & \textbf{0.917}/0.919 & \textbf{0.901}/0.921 & \textbf{0.900}/0.919 \\
\bottomrule
\end{tabular}}
\end{minipage}%
\hfill%
\begin{minipage}[t]{0.46\linewidth}
\caption{3D: GICO / reference envelope.}
\label{tab:GICO-3d-low-nfe}
\centering\small
\setlength{\tabcolsep}{2pt}
\renewcommand{\arraystretch}{1.05}
\resizebox{\linewidth}{!}{%
\begin{tabular}{@{}lcccc@{}}
\toprule
Dataset & NFE 4 & NFE 6 & NFE 8 & NFE 10 \\
\midrule
Set 1/K & \textbf{0.945}/0.991 & \textbf{0.935}/0.989 & \textbf{0.926}/0.989 & \textbf{0.923}/0.991 \\
Set 1/U & \textbf{0.064}/0.002 & \textbf{0.078}/0.001 & \textbf{0.089}/0.000 & \textbf{0.093}/0.000 \\
\addlinespace[2pt]
Set 2/K & \textbf{0.946}/0.984 & \textbf{0.937}/0.983 & \textbf{0.929}/0.986 & \textbf{0.927}/0.985 \\
Set 2/U & \textbf{0.057}/0.003 & \textbf{0.069}/0.003 & \textbf{0.079}/0.000 & \textbf{0.082}/0.001 \\
\addlinespace[2pt]
Set 3/K & \textbf{0.946}/0.991 & \textbf{0.936}/0.986 & \textbf{0.923}/0.983 & \textbf{0.921}/0.981 \\
Set 3/U & \textbf{0.067}/0.003 & \textbf{0.079}/0.001 & \textbf{0.087}/0.000 & \textbf{0.090}/0.001 \\
\bottomrule
\end{tabular}}
\end{minipage}
\end{table*}

\begin{table*}[!t]
\centering
\caption{Image FID50k $\downarrow$ (Euler, five seeds). Bold/underline: best/second-best.}
\label{tab:GICO-image-low-nfe-diagnostic}
\small
\setlength{\tabcolsep}{5pt}
\renewcommand{\arraystretch}{0.9}
\begin{tabular*}{\linewidth}{@{\extracolsep{\fill}}llrrrr@{}}
\toprule
Dataset / backbone & NFE & Reference envelope & SharpEuler & GICO-det. & GICO-stoch. \\
\midrule
CIFAR-10 RF++ & 2 (seen) & 2.466 & $\underline{2.438}$ & $\mathbf{2.402}$ & 2.478 \\
 & 4 (unseen) & 2.290 & $\underline{2.225}$ & $\mathbf{2.218}$ & 2.266 \\
 & 8 (seen) & 2.215 & $\underline{2.187}$ & 2.210 & $\mathbf{2.002}$ \\
\addlinespace[2pt]
CIFAR-10 EDM-VE$\to$RF & 2 (seen) & 128.943 & $\underline{124.802}$ & $\mathbf{121.247}$ & 130.765 \\
 & 4 (unseen) & 41.955 & $\underline{39.913}$ & $\mathbf{39.542}$ & 49.015 \\
 & 8 (seen) & 15.450 & $\underline{14.568}$ & $\mathbf{14.244}$ & 18.303 \\
\addlinespace[2pt]
ImageNet-64 RF++ & 2 (seen) & $\underline{3.655}$ & 4.531 & $\mathbf{3.334}$ & 3.661 \\
 & 4 (unseen) & 3.324 & 4.187 & $\underline{3.061}$ & $\mathbf{2.986}$ \\
 & 8 (seen) & 3.200 & 4.070 & $\mathbf{2.930}$ & $\underline{3.192}$ \\
\addlinespace[2pt]
ImageNet-64 EDM-VE$\to$RF & 2 (seen) & 174.098 & 186.759 & $\mathbf{152.510}$ & $\underline{172.350}$ \\
 & 4 (unseen) & $\underline{59.235}$ & 89.421 & $\mathbf{43.718}$ & 74.732 \\
 & 8 (seen) & 21.820 & 23.047 & $\mathbf{15.077}$ & $\underline{21.507}$ \\
\bottomrule
\end{tabular*}
\end{table*}
\begin{table*}[!t]
\centering
\caption{COCO text-to-image at full observation budget (IR and VQA $\uparrow$).}
\label{tab:latent-t2i-main}
\small
\setlength{\tabcolsep}{5pt}
\renewcommand{\arraystretch}{0.9}
\begin{tabular*}{\linewidth}{@{\extracolsep{\fill}}lrrrrrr@{}}
\toprule
& \multicolumn{2}{c}{NFE 4} & \multicolumn{2}{c}{NFE 6} & \multicolumn{2}{c}{NFE 8} \\
\cmidrule(lr){2-3}\cmidrule(lr){4-5}\cmidrule(lr){6-7}
Method & IR & VQA & IR & VQA & IR & VQA \\
\midrule
\multicolumn{7}{@{}l}{\textit{SANA-600M-512px}} \\
Uniform & $-0.6799$ & $0.6391$ & $0.2441$ & $0.7972$ & $0.6140$ & $0.8432$ \\
Native & $-0.1864$ & $0.7191$ & $0.7347$ & $0.8488$ & $0.8830$ & $0.8696$ \\
Selected fixed & $0.3384$ & $0.8092$ & $0.7760$ & $0.8502$ & $0.8603$ & $0.8648$ \\
Bayesian optimization & $0.3382$ & $0.7960$ & $0.5174$ & $0.8275$ & $0.6140$ & $0.8432$ \\
PPO-style clock PG & $-0.1028$ & $0.7310$ & $0.5328$ & $0.8250$ & $0.6546$ & $0.8434$ \\
\textbf{GICO-global} & $0.4429$ & $0.8167$ & $0.7531$ & $0.8464$ & $0.8883$ & $0.8699$ \\
\textbf{GICO-prompt} & $0.4236$ & $0.8099$ & $0.7700$ & $0.8534$ & $0.8831$ & $0.8682$ \\
\midrule
\multicolumn{7}{@{}l}{\textit{SD1.5 EMA}} \\
Native / uniform & $-0.4155$ & $0.7235$ & $-0.0153$ & $0.7688$ & $0.1028$ & $0.7819$ \\
Selected fixed & $-0.4155$ & $0.7235$ & $-0.0510$ & $0.7565$ & $0.1238$ & $0.7812$ \\
LD3 & $-0.4513$ & $0.7228$ & $-0.1741$ & $0.7429$ & $0.0481$ & $0.7730$ \\
\textbf{GICO-global} & $-0.4117$ & $0.7220$ & $-0.0243$ & $0.7666$ & $0.1837$ & $0.7711$ \\
\textbf{GICO-prompt} & $-0.4212$ & $0.7175$ & $-0.0478$ & $0.7606$ & $0.1705$ & $0.7732$ \\
\bottomrule
\end{tabular*}
\end{table*}

\textbf{Frozen text-to-image models.}
Tab.~\ref{tab:latent-t2i-main} reports ImageReward (IR) and VQAScore (VQA) on 512 held-out prompts, testing generalization of completed-solve reward supervision across disjoint contexts. At SANA NFE 4, GICO-global gains 0.6292 IR over native and 0.1044 over selected fixed, with paired 95\% intervals [0.5747, 0.6842] and [0.0711, 0.1386]; at NFE 8, gains over selected fixed reach 0.0280 IR and 0.0051 VQA, both with positive intervals (Appx.~\ref{app:t2i-paired}). At the full 6,400-observation budget, GICO-global exceeds BO and GICO-prompt exceeds PPO-style clock PG on both SANA rewards at every tested NFE, again with positive paired intervals; at NFE 4, the latter gains are 0.5264 IR and 0.0789 VQA, and GICO-prompt also leads at 1,600/3,200 observations (Fig.~\ref{fig:t2i-budget}). Against our separate JS-REINFORCE reconstruction, GICO leads in five of six metric--NFE cells (Appx.~\ref{app:t2i-js}).

\begin{figure}[t]
\centering
\includegraphics[width=\linewidth]{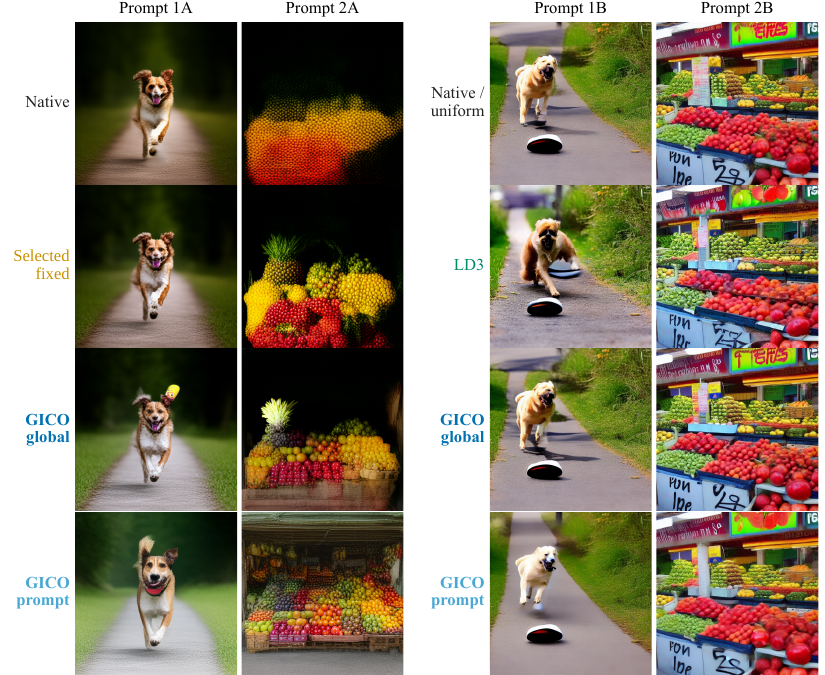}
\caption{Matched COCO examples: \textbf{A}, SANA at NFE 4; \textbf{B}, SD1.5 at NFE 6. Prompts and noise are shared across methods. Score-independent selection and the extended gallery: Appx.~\ref{app:t2i-visuals}.}
\label{fig:t2i-main-gallery}
\end{figure}

\subsection{Budget Transfer and Design Controls}
\label{sec:unseen-nfe}

\textbf{Held-out NFEs.}
Transfer tests the separation between density prediction and node count in Secs.~\ref{sec:prelim}--\ref{sec:implementation}. Target NFEs are excluded from fitting, normalization, and selection (Appx.~\ref{app:nfe-handling}). The temporal/3D policies fit at 4/8 NFEs and transfer to 6 (interpolation) and 10 (extrapolation); low-resolution images transfer 2/8-to-4. The deterministic GICO improves 36/40 held-out mean cells over fixed-reference envelopes (22/24 temporal/3D; 14/16 image). On frozen B\'{e}zierFlow, 4/8/10-to-6 transfer reduces FID by 9.0\%, showing that learned allocation can transfer on top of an existing trajectory transformation (Appx.~\ref{app:bezier-composition}). COCO provides another zero-shot test: policies fitted at 4/8 deploy at NFE 6 without refitting, with networks and normalizers frozen. At matched total observation budgets (3,200 and 6,400 solves), transfer-minus-direct IR/VQA differences are mixed across backbones and policies (Appx.~\ref{app:t2i-matched-transfer}). Full transfer setting uses 12,800 observations versus 6,400 for direct fitting; its positive SANA IR differences thus do not establish a general sample-efficiency advantage (Appx.~\ref{app:t2i-transfer}).

\begin{figure}[t]
\centering
\includegraphics[width=\linewidth]{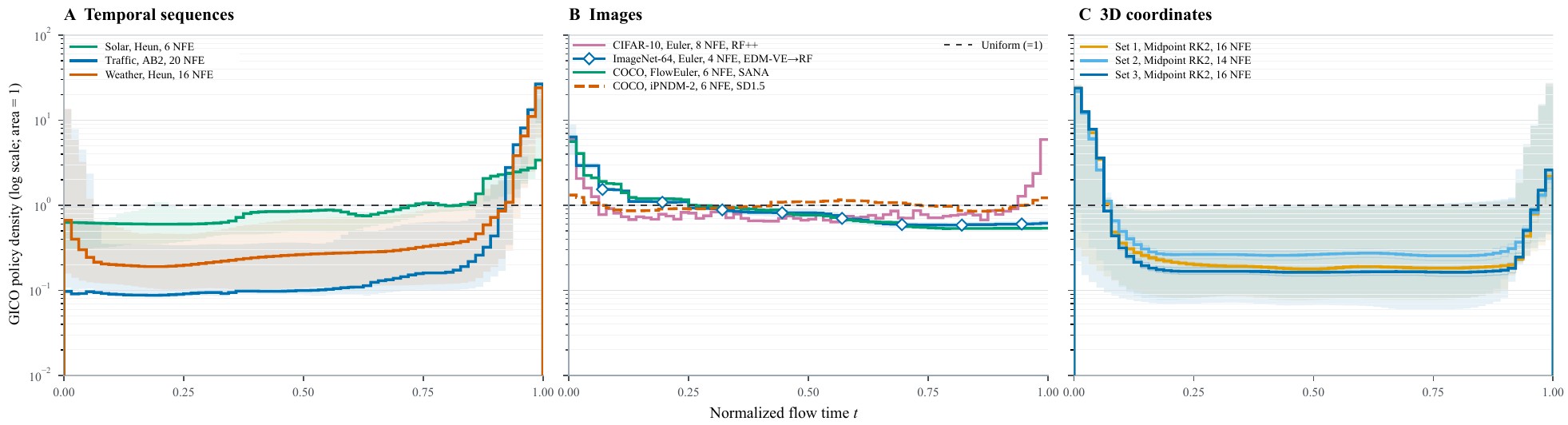}
\caption{Learned normalized flow-time densities (log scale), not direct estimates of \(\kappa_\xi\); shading shows context-level variation. Values above one indicate denser allocation and vice versa. Additional learned deterministic and stochastic densities are shown in Fig.~\ref{fig:gico-image-policy-densities}.}
\label{fig:learned-policy-densities}
\end{figure}

\textbf{Structure and controls.}
The direct-grid ablation replaces density decoding with direct node prediction; the context-free control removes the context while retaining solver and NFE inputs. Under matched supervision and optimization, their metric ratios to GICO are 1.300 and 1.187, respectively, and 1.364 when combined (Appx.~\ref{app:representation-context-ablation}). These ablations support the shared density representation and conditional allocation of Sec.~\ref{sec:implementation}. Learned densities also vary across settings (Fig.~\ref{fig:learned-policy-densities}), consistent with Sec.~\ref{sec:fermat}: propagated utility sensitivity can favor different allocations across tasks, contexts, and solvers. Stochastic image policies retain within-context clock diversity while their mean-density total variation distances from deterministic GICO peak at 0.1391/0.1225 on CIFAR-10/ImageNet-64 (Appx.~\ref{app:image-policy-diagnostics}). Across the extended temporal/3D diagnostic, aggregate effects remain favorable from 4k to 20k frozen-field checkpoints and NFEs 4--20, although their magnitude varies non-monotonically with field maturity and budget (Appx.~\ref{app:robustness-maturity-nfe}). In the SANA NFE 6 controls, GICO-prompt exceeds surrogate top-1 by 0.0481 IR with no resolved VQA difference; IR-only weighting increases IR by 0.0236 without a resolved VQA change, while neither metric resolves a difference between 12-clock support and the 25-clock baseline (Appx.~\ref{app:t2i-controls}). These controls distinguish density learning from discrete reference selection and show that reference count alone does not determine performance.

\begin{figure}[t]
\centering
\includegraphics[width=\linewidth]{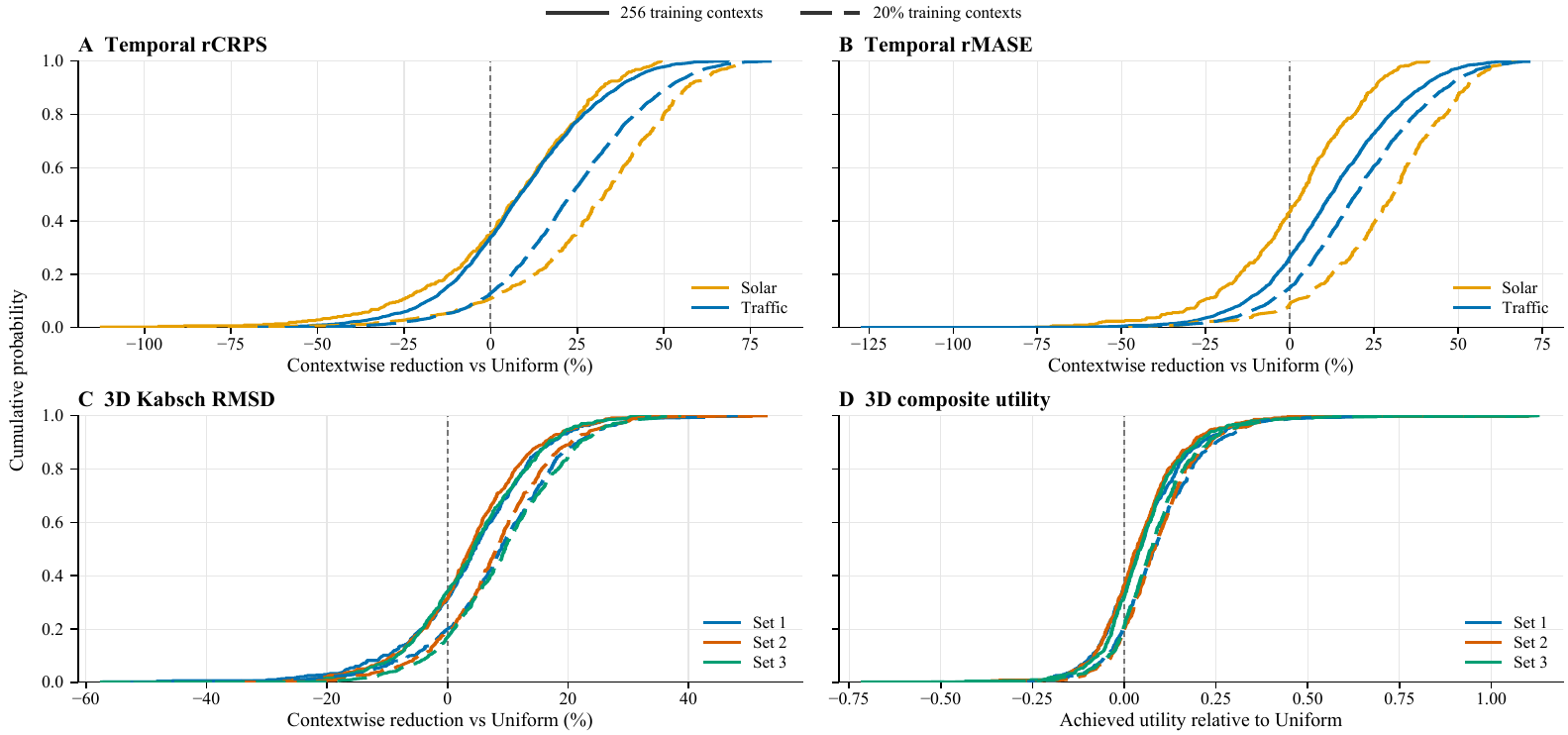}
\caption{Context-wise improvement over uniform with the stochastic policy. Positive is favorable; solid/dashed curves: 256 contexts/20\% train set contexts. Negative tails show individual regressions.}
\label{fig:contextwise-summary}
\end{figure}

\textbf{Scope.}
Yet, gains are not universal: Solar errors rise by 0.2--0.7\% at NFEs 8/10, and contextwise distributions include negative tails (Appx.~Fig.~\ref{fig:contextwise-summary}). Off-hull densities can decode to grids reproducible by reference mixtures (Appx.~\ref{app:hull-diagnostics}). Fixed or native schedules remain competitive, and metric trade-offs occur across backbones and budgets. Utility specification matters: at SANA NFE 6, VQA-only weighting lowers both IR and VQA relative to balanced GICO-prompt (Appx.~\ref{app:t2i-paired}--\ref{app:t2i-controls}). Comparisons with BO and clock PG match utility-observation allowances, not fitting computation or supervision; LD3 matches inference NFE only and uses LPIPS teacher targets (Appx.~\ref{app:t2i-baselines}). The separate JS-REINFORCE reconstruction has higher mean SANA VQA at NFE 4 (Appx.~\ref{app:t2i-js}), and composition with frozen B\'{e}zierFlow is budget-dependent (Appx.~\ref{app:bezier-composition}).

\subsection{Mechanism and Surrogate Reliability}
\label{sec:mechanism-reliability}
\setlength{\intextsep}{4pt}
\setlength{\abovecaptionskip}{3pt}
\setlength{\belowcaptionskip}{2pt}

\begin{figure}[h]
\centering
\includegraphics[width=\linewidth]{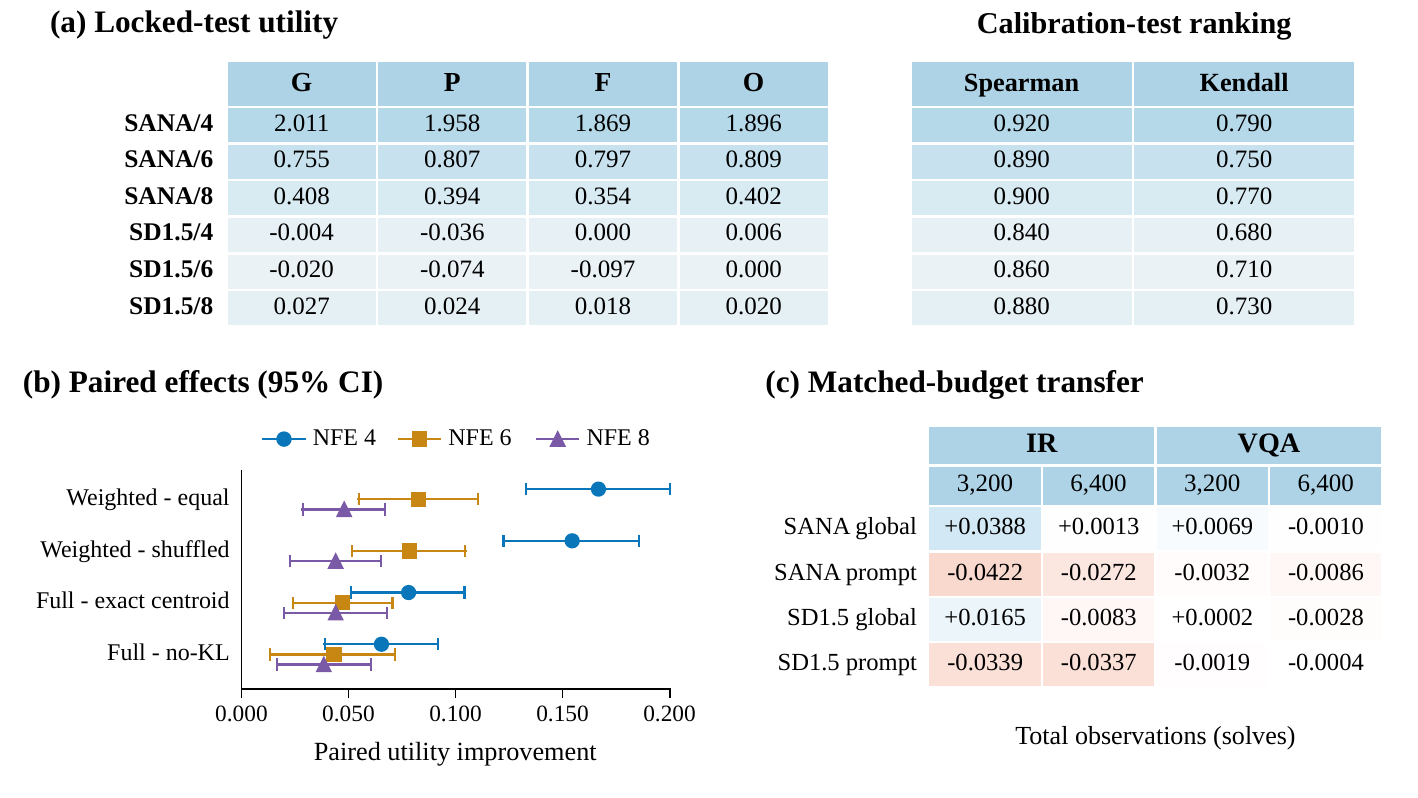}
\caption{\textbf{(a)} Utility: G/P, global/prompt; F/O, calibration-selected/test-best fixed references. \textbf{(b)} Paired gains with pointwise 95\% intervals conditional on fitted runs. \textbf{(c)} Transfer-minus-direct means; IR/VQA use separate zero-centred colour scales.}
\label{fig:additional-overview}
\end{figure}

\textbf{Utility-aware selection and refinement.}
Balanced IR/VQA reference rankings transfer from calibration to 512 locked prompts (Spearman 0.84--0.92; Fig.~\ref{fig:additional-overview}a). On SANA, GICO-global exceeds selected/test-best reference means at NFEs 4/8, not 6; NFE-4 raw VQA is unresolved. Matched 256-prompt/two-seed controls show weighting gains over equal/shuffled centroids and regularized refinement gains over exact-centroid/No-KL controls; paired CIs condition on fits (Tab.~\ref{tab:additional-controls}a; Fig.~\ref{fig:additional-overview}b).

\textbf{Conditional generalization and generated clocks.}
Crossed panels show informative rankings but mixed conditioning gains (Tab.~\ref{tab:additional-controls}b). Generated SANA-6 clock rank/gain correlations are 0.81/0.76; raw MAE rises from 0.016 (references) to 0.027 (refined). Measured refinement gain is 0.052 [0.031, 0.073] versus 0.060 predicted (Tab.~\ref{tab:additional-audit}a): positive sensitivity intervals do not certify calibration.

\textbf{Parameterization, evaluation, and transfer.}
Density outperforms direct intervals within both optimizers, whose data collection differs (Tab.~\ref{tab:additional-audit}b). Disjoint evaluation-only FID/CLIPScore improve in point estimates, without excluding reward overfitting (Tab.~\ref{tab:additional-audit}c). Matched-budget transfer is mixed (Fig.~\ref{fig:additional-overview}c); further KID, pool, coverage, VQA-only/BO, and compute audits appear in Appx.~\ref{app:t2i-new-controls}.

\begin{table}[H]
\centering
\caption{Matched controls and context--clock evaluations; $\Delta U$ is prompt-minus-global utility.}
\label{tab:additional-controls}
\captionsetup[subtable]{font=scriptsize,labelfont=bf,justification=centering,singlelinecheck=false,skip=3pt,position=top}
\scriptsize
\setlength{\tabcolsep}{1.5pt}
\renewcommand{\arraystretch}{1.02}
\begin{subtable}[t]{0.475\linewidth}
\centering
\caption{Matched control utility $\pm$ fitting SD.}
\label{tab:control-utilities}
\begin{tabular*}{\linewidth}{@{\extracolsep{\fill}}lccc@{}}
\toprule
Control & NFE 4 & NFE 6 & NFE 8 \\
\midrule
Calibration top-1 & 0.850 & 0.720 & 0.342 \\
Surrogate top-1 & 0.872$\pm$0.024 & 0.735$\pm$0.022 & 0.351$\pm$0.013 \\
Equal centroid & 0.812 & 0.701 & 0.327 \\
Shuffled centroid & 0.823$\pm$0.023 & 0.707$\pm$0.019 & 0.333$\pm$0.013 \\
Weighted centroid & 0.978$\pm$0.018 & 0.790$\pm$0.014 & 0.382$\pm$0.010 \\
Anchor-only & 0.972$\pm$0.019 & 0.786$\pm$0.016 & 0.378$\pm$0.011 \\
No-KL & 0.994$\pm$0.035 & 0.798$\pm$0.031 & 0.391$\pm$0.019 \\
Full GICO-prompt & \textbf{1.060$\pm$0.016} & \textbf{0.842$\pm$0.012} & \textbf{0.430$\pm$0.009} \\
\bottomrule
\end{tabular*}
\end{subtable}\hfill
\begin{subtable}[t]{0.505\linewidth}
\centering
\caption{Crossed panels; $r$: Spearman, $R$: normalized regret.}
\label{tab:crossed-panels}
\begin{tabular*}{\linewidth}{@{\extracolsep{\fill}}lrrrr@{}}
\toprule
Panel & $n$ & $r$ & $R$ & $\Delta U$ [95\% CI] \\
\midrule
Traffic/Euler 8 & 32 & 0.82 & 0.035 & --- \\
Molecular 1/Euler 8 & 32 & 0.85 & 0.028 & --- \\
ImageNet/RF++ 8 & 32 & 0.79 & 0.049 & --- \\
SANA, NFE 6 & 256 & 0.73 & 0.061 & 0.060 [0.025,0.095] \\
SANA, NFE 4 & 256 & 0.68 & 0.074 & -0.051 [-0.090,-0.012] \\
SANA, NFE 8 & 256 & 0.70 & 0.067 & -0.013 [-0.033,0.007] \\
SD1.5, NFE 6 & 256 & 0.66 & 0.082 & -0.042 [-0.068,-0.016] \\
SD1.5, NFE 8 & 256 & 0.74 & 0.063 & 0.052 [0.019,0.083] \\
\bottomrule
\end{tabular*}
\end{subtable}
\end{table}

\begin{table}[H]
\centering
\caption{SANA NFE-6 audit, representation, and evaluation.}
\label{tab:additional-audit}
\captionsetup[subtable]{font=scriptsize,labelfont=bf,justification=centering,singlelinecheck=false,skip=3pt,position=top}
\scriptsize
\setlength{\tabcolsep}{1.4pt}
\renewcommand{\arraystretch}{1.01}
\begin{subtable}[t]{0.36\linewidth}
\centering
\caption{Generated-clock audit, where generated-control rank/gain correlations are 0.81/0.76.}
\label{tab:generated-audit}
\begin{tabular*}{\linewidth}{@{\extracolsep{\fill}}lcc@{}}
\toprule
Clock & \shortstack{MAE\\raw/clip} & \shortstack{Gain\\pred./measured} \\
\midrule
References & 0.016/0.018 & --- \\
Anchor & 0.022/0.024 & 0.000/0.000 \\
Refined & 0.027/0.029 & 0.060/0.052 \\
\bottomrule
\end{tabular*}
\end{subtable}\hfill
\begin{subtable}[t]{0.32\linewidth}
\centering
\caption{Controls of density representation/direct interval prediction and optimization methods.}
\label{tab:representation-optimization}
\begin{tabular*}{\linewidth}{@{\extracolsep{\fill}}lcc@{}}
\toprule
Optimizer & Density & Direct \\
\midrule
\shortstack[l]{Offline\\surrogate} & 0.826$\pm$0.014 & 0.792$\pm$0.017 \\
\shortstack[l]{JS-\\REINFORCE} & 0.817$\pm$0.020 & 0.754$\pm$0.024 \\
\bottomrule
\end{tabular*}
\end{subtable}\hfill
\begin{subtable}[t]{0.28\linewidth}
\centering
\caption{Evaluation-only metrics beyond fitted IR and VQAScore.}
\label{tab:independent-metrics}
\begin{tabular*}{\linewidth}{@{\extracolsep{\fill}}lrr@{}}
\toprule
Method & FID$_{30k}$ $\downarrow$ & CLIPScore $\uparrow$ \\
\midrule
Native & 23.6 & 0.307 \\
Selected fixed & 22.8 & 0.309 \\
GICO-global & 21.3 & 0.314 \\
GICO-prompt & 21.1 & 0.319 \\
\bottomrule
\end{tabular*}
\end{subtable}
\end{table}

\section{Conclusion}
With the generator and solver fixed, GICO learns utility-aware clocks from completed solves, improving most temporal, molecular, and image settings over fixed references and transferring to held-out NFEs. Matched controls identify gains from weighting and refinement beyond selection or averaging; density improves on direct intervals within both optimizers. The exact finite-budget adjoint identity retains signed defect propagation for smooth utilities; the asymptotic allocation surrogate motivates, but cannot certify, low-NFE improvement.

Crossed panels and generated-clock controls show useful but imperfect surrogate guidance: measured gains persist despite prediction errors. Evaluation-only metrics and repeated KID estimates reinforce the results without guaranteeing calibration or reward robustness. Coverage, utility specification, metric trade-offs, and mixed prompt conditioning/transfer make the gains setting-dependent. Future work targets active collection of clock--utility evidence and calibration bounds for generated allocations.

\clearpage
\bibliographystyle{iclr2027_conference}
\bibliography{iclr2027_conference}

\begin{thebibliography}{62}
\providecommand{\natexlab}[1]{#1}
\providecommand{\url}[1]{\texttt{#1}}
\expandafter\ifx\csname urlstyle\endcsname\relax
  \providecommand{\doi}[1]{doi: #1}\else
  \providecommand{\doi}{doi: \begingroup \urlstyle{rm}\Url}\fi

\bibitem[Albergo et~al.(2025)Albergo, Boffi, and
  Vanden-Eijnden]{albergo2023stochastic}
Michael Albergo, Nicholas~M. Boffi, and Eric Vanden-Eijnden.
\newblock Stochastic interpolants: A unifying framework for flows and
  diffusions.
\newblock \emph{Journal of Machine Learning Research}, 26\penalty0
  (209):\penalty0 1--80, 2025.
\newblock URL \url{https://www.jmlr.org/papers/v26/23-1605.html}.

\bibitem[Ament et~al.(2023)Ament, Daulton, Eriksson, Balandat, and
  Bakshy]{ament2023logei}
Sebastian Ament, Samuel Daulton, David Eriksson, Maximilian Balandat, and Eytan
  Bakshy.
\newblock Unexpected improvements to expected improvement for {Bayesian}
  optimization.
\newblock In \emph{Advances in Neural Information Processing Systems},
  volume~36, pp.\  20577--20612, 2023.
\newblock \doi{10.52202/075280-0904}.
\newblock URL
  \url{https://proceedings.neurips.cc/paper/2023/hash/419f72cbd568ad62183f8132a3605a2a-Abstract-Conference.html}.

\bibitem[Balandat et~al.(2020)Balandat, Karrer, Jiang, Daulton, Letham, Wilson,
  and Bakshy]{balandat2020botorch}
Maximilian Balandat, Brian Karrer, Daniel Jiang, Samuel Daulton, Ben Letham,
  Andrew~G. Wilson, and Eytan Bakshy.
\newblock {BoTorch}: A framework for efficient {Monte-Carlo Bayesian}
  optimization.
\newblock In \emph{Advances in Neural Information Processing Systems},
  volume~33, 2020.
\newblock URL
  \url{https://proceedings.neurips.cc/paper/2020/hash/f5b1b89d98b7286673128a5fb112cb9a-Abstract.html}.

\bibitem[Bi{\'n}kowski et~al.(2018)Bi{\'n}kowski, Sutherland, Arbel, and
  Gretton]{binkowski2018demystifying}
Miko{\l}aj Bi{\'n}kowski, Danica~J. Sutherland, Michael Arbel, and Arthur
  Gretton.
\newblock Demystifying {MMD GANs}.
\newblock In \emph{International Conference on Learning Representations}, 2018.
\newblock URL \url{https://arxiv.org/abs/1801.01401}.

\bibitem[Black et~al.(2024)Black, Janner, Du, Kostrikov, and
  Levine]{black2024ddpo}
Kevin Black, Michael Janner, Yilun Du, Ilya Kostrikov, and Sergey Levine.
\newblock Training diffusion models with reinforcement learning.
\newblock In \emph{International Conference on Learning Representations}, 2024.
\newblock URL
  \url{https://proceedings.iclr.cc/paper_files/paper/2024/hash/14f75513f0f1ca01de1e826b52e6b840-Abstract-Conference.html}.

\bibitem[Cao \& Petzold(2004)Cao and Petzold]{cao2004adjoint}
Yang Cao and Linda Petzold.
\newblock A posteriori error estimation and global error control for ordinary
  differential equations by the adjoint method.
\newblock \emph{SIAM Journal on Scientific Computing}, 26\penalty0
  (2):\penalty0 359--374, 2004.
\newblock \doi{10.1137/S1064827503420969}.

\bibitem[Chen et~al.(2024)Chen, Zhou, Wang, Shen, and Lyu]{chen2024trajectory}
Defang Chen, Zhenyu Zhou, Can Wang, Chunhua Shen, and Siwei Lyu.
\newblock On the trajectory regularity of {ODE}-based diffusion sampling.
\newblock In \emph{Proceedings of the 41st International Conference on Machine
  Learning}, volume 235 of \emph{Proceedings of Machine Learning Research},
  pp.\  7905--7934. PMLR, 2024.
\newblock URL \url{https://proceedings.mlr.press/v235/chen24bm.html}.

\bibitem[Chen et~al.(2018)Chen, Rubanova, Bettencourt, and
  Duvenaud]{chen2018neuralode}
Ricky T.~Q. Chen, Yulia Rubanova, Jesse Bettencourt, and David~K. Duvenaud.
\newblock Neural ordinary differential equations.
\newblock In \emph{Advances in Neural Information Processing Systems},
  volume~31, pp.\  6571--6583, 2018.
\newblock URL
  \url{https://proceedings.neurips.cc/paper/2018/hash/69386f6bb1dfed68692a24c8686939b9-Abstract.html}.

\bibitem[Chen et~al.(2015)Chen, Fang, Lin, Vedantam, Gupta, Doll{\'a}r, and
  Zitnick]{chen2015cococaptions}
Xinlei Chen, Hao Fang, Tsung-Yi Lin, Ramakrishna Vedantam, Saurabh Gupta, Piotr
  Doll{\'a}r, and C.~Lawrence Zitnick.
\newblock {Microsoft COCO} captions: Data collection and evaluation server.
\newblock \emph{arXiv preprint arXiv:1504.00325}, 2015.
\newblock URL \url{https://arxiv.org/abs/1504.00325}.

\bibitem[Chetrite \& Touchette(2015)Chetrite and
  Touchette]{chetrite2015nonequilibrium}
Rapha{\"e}l Chetrite and Hugo Touchette.
\newblock Nonequilibrium {Markov} processes conditioned on large deviations.
\newblock \emph{Annales Henri Poincar{\'e}}, 16:\penalty0 2005--2057, 2015.
\newblock \doi{10.1007/s00023-014-0375-8}.
\newblock URL
  \url{https://link.springer.com/article/10.1007/s00023-014-0375-8}.

\bibitem[Chrabaszcz et~al.(2017)Chrabaszcz, Loshchilov, and
  Hutter]{chrabaszcz2017downsampled}
Patryk Chrabaszcz, Ilya Loshchilov, and Frank Hutter.
\newblock A downsampled variant of {ImageNet} as an alternative to the {CIFAR}
  datasets.
\newblock \emph{arXiv preprint arXiv:1707.08819}, 2017.
\newblock URL \url{https://arxiv.org/abs/1707.08819}.

\bibitem[Ding et~al.(2025)Ding, Yu, Li, Tu, Chen, Hu, and Chen]{ding2025rass}
Xin Ding, Lei Yu, Xin Li, Zhijun Tu, Hanting Chen, Jie Hu, and Zhibo Chen.
\newblock {RaSS}: Improving denoising diffusion samplers with reinforced active
  sampling scheduler.
\newblock In \emph{Proceedings of the IEEE/CVF Conference on Computer Vision
  and Pattern Recognition}, pp.\  12923--12933, 2025.
\newblock URL
  \url{https://openaccess.thecvf.com/content/CVPR2025/html/Ding_RaSS_Improving_Denoising_Diffusion_Samplers_with_Reinforced_Active_Sampling_Scheduler_CVPR_2025_paper.html}.

\bibitem[Doob(1957)]{doob1957conditional}
J.~L. Doob.
\newblock Conditional {Brownian} motion and the boundary limits of harmonic
  functions.
\newblock \emph{Bulletin de la Soci{\'e}t{\'e} Math{\'e}matique de France},
  85:\penalty0 431--458, 1957.
\newblock \doi{10.24033/bsmf.1494}.
\newblock URL \url{https://www.numdam.org/articles/10.24033/bsmf.1494/}.

\bibitem[Frankel et~al.(2025)Frankel, Chen, Li, Koh, Ratliff, and
  Oh]{frankel2025s4s}
Eric Frankel, Sitan Chen, Jerry Li, Pang~Wei Koh, Lillian~J. Ratliff, and
  Sewoong Oh.
\newblock {S4S}: Solving for a fast diffusion model solver.
\newblock In \emph{Proceedings of the 42nd International Conference on Machine
  Learning}, volume 267 of \emph{Proceedings of Machine Learning Research},
  pp.\  17542--17574, 2025.
\newblock URL \url{https://proceedings.mlr.press/v267/frankel25a.html}.

\bibitem[Gneiting \& Raftery(2007)Gneiting and Raftery]{gneiting2007proper}
Tilmann Gneiting and Adrian~E. Raftery.
\newblock Strictly proper scoring rules, prediction, and estimation.
\newblock \emph{Journal of the American Statistical Association}, 102\penalty0
  (477):\penalty0 359--378, 2007.
\newblock \doi{10.1198/016214506000001437}.

\bibitem[Godahewa et~al.(2021)Godahewa, Bergmeir, Webb, Hyndman, and
  Montero-Manso]{godahewa2021monash}
Rakshitha Godahewa, Christoph Bergmeir, Geoffrey~I. Webb, Rob~J. Hyndman, and
  Pablo Montero-Manso.
\newblock Monash time series forecasting archive.
\newblock In \emph{Proceedings of the Neural Information Processing Systems
  Track on Datasets and Benchmarks}, volume~1, 2021.
\newblock URL \url{https://openreview.net/forum?id=wEc1mgAjU-}.

\bibitem[Grathwohl et~al.(2019)Grathwohl, Chen, Bettencourt, Sutskever, and
  Duvenaud]{grathwohl2019ffjord}
Will Grathwohl, Ricky T.~Q. Chen, Jesse Bettencourt, Ilya Sutskever, and David
  Duvenaud.
\newblock {FFJORD}: Free-form continuous dynamics for scalable reversible
  generative models.
\newblock In \emph{International Conference on Learning Representations}, 2019.
\newblock URL \url{https://openreview.net/forum?id=rJxgknCcK7}.

\bibitem[Gupta et~al.(2026)Gupta, Lim, Yu, and Erichson]{gupta2026sharpeuler}
Aditi Gupta, Soon~Hoe Lim, Annan Yu, and N.~Benjamin Erichson.
\newblock Sharpen your flow: Sharpness-aware sampling for flow matching.
\newblock \emph{arXiv preprint arXiv:2605.11547}, 2026.
\newblock URL \url{https://arxiv.org/abs/2605.11547}.

\bibitem[Heusel et~al.(2017)Heusel, Ramsauer, Unterthiner, Nessler, and
  Hochreiter]{heusel2017fid}
Martin Heusel, Hubert Ramsauer, Thomas Unterthiner, Bernhard Nessler, and Sepp
  Hochreiter.
\newblock {GANs} trained by a two time-scale update rule converge to a local
  {Nash} equilibrium.
\newblock In \emph{Advances in Neural Information Processing Systems},
  volume~30, 2017.
\newblock URL
  \url{https://proceedings.neurips.cc/paper/2017/hash/8a1d694707eb0fefe65871369074926d-Abstract.html}.

\bibitem[Ho \& Salimans(2022)Ho and Salimans]{ho2022cfg}
Jonathan Ho and Tim Salimans.
\newblock Classifier-free diffusion guidance.
\newblock \emph{arXiv preprint arXiv:2207.12598}, 2022.
\newblock URL \url{https://arxiv.org/abs/2207.12598}.

\bibitem[Ho et~al.(2020)Ho, Jain, and Abbeel]{ho2020ddpm}
Jonathan Ho, Ajay Jain, and Pieter Abbeel.
\newblock Denoising diffusion probabilistic models.
\newblock In \emph{Advances in Neural Information Processing Systems},
  volume~33, pp.\  6840--6851, 2020.
\newblock URL \url{https://arxiv.org/abs/2006.11239}.

\bibitem[Hu et~al.(2024)Hu, Wang, Ding, Wu, Zhang, Li, Wang, Zhang, Li, and
  Chen]{hu2024flowts}
Yang Hu, Xiao Wang, Zezhen Ding, Lirong Wu, Huatian Zhang, Stan~Z. Li, Sheng
  Wang, Jiheng Zhang, Ziyun Li, and Tianlong Chen.
\newblock {FlowTS}: Time series generation via rectified flow.
\newblock \emph{arXiv preprint arXiv:2411.07506}, 2024.
\newblock URL \url{https://arxiv.org/abs/2411.07506}.

\bibitem[Huber(1964)]{huber1964robust}
Peter~J. Huber.
\newblock Robust estimation of a location parameter.
\newblock \emph{The Annals of Mathematical Statistics}, 35\penalty0
  (1):\penalty0 73--101, 1964.
\newblock \doi{10.1214/aoms/1177703732}.

\bibitem[Hyndman \& Koehler(2006)Hyndman and Koehler]{hyndman2006mase}
Rob~J. Hyndman and Anne~B. Koehler.
\newblock Another look at measures of forecast accuracy.
\newblock \emph{International Journal of Forecasting}, 22\penalty0
  (4):\penalty0 679--688, 2006.
\newblock \doi{10.1016/j.ijforecast.2006.03.001}.

\bibitem[Kabsch(1976)]{kabsch1976rotation}
W.~Kabsch.
\newblock A solution for the best rotation to relate two sets of vectors.
\newblock \emph{Acta Crystallographica Section A}, 32\penalty0 (5):\penalty0
  922--923, 1976.
\newblock \doi{10.1107/S0567739476001873}.

\bibitem[Karras et~al.(2022)Karras, Aittala, Aila, and Laine]{karras2022edm}
Tero Karras, Miika Aittala, Timo Aila, and Samuli Laine.
\newblock Elucidating the design space of diffusion-based generative models.
\newblock In \emph{Advances in Neural Information Processing Systems},
  volume~35, pp.\  26565--26577, 2022.
\newblock \doi{10.52202/068431-1926}.

\bibitem[Krizhevsky(2009)]{krizhevsky2009learning}
Alex Krizhevsky.
\newblock Learning multiple layers of features from tiny images.
\newblock Technical report, University of Toronto, 2009.
\newblock URL
  \url{https://cave.cs.toronto.edu/kriz/learning-features-2009-TR.pdf}.

\bibitem[Kynk{\"a}{\"a}nniemi et~al.(2019)Kynk{\"a}{\"a}nniemi, Karras, Laine,
  Lehtinen, and Aila]{kynkaanniemi2019precision}
Tuomas Kynk{\"a}{\"a}nniemi, Tero Karras, Samuli Laine, Jaakko Lehtinen, and
  Timo Aila.
\newblock Improved precision and recall metric for assessing generative models.
\newblock In \emph{Advances in Neural Information Processing Systems},
  volume~32, 2019.
\newblock URL
  \url{https://proceedings.neurips.cc/paper/2019/hash/0234c510bc6d908b28c70ff313743079-Abstract.html}.

\bibitem[Lee et~al.(2024)Lee, Lin, and Fanti]{lee2024improving}
Sangyun Lee, Zinan Lin, and Giulia Fanti.
\newblock Improving the training of rectified flows.
\newblock In \emph{Advances in Neural Information Processing Systems},
  volume~37, pp.\  63082--63109, 2024.
\newblock \doi{10.52202/079017-2014}.
\newblock URL
  \url{https://proceedings.neurips.cc/paper_files/paper/2024/hash/7343a5c976f8399880b695267f1f9e9f-Abstract-Conference.html}.

\bibitem[L{\'e}onard(2014)]{leonard2014survey}
Christian L{\'e}onard.
\newblock A survey of the {Schr{\"o}dinger} problem and some of its connections
  with optimal transport.
\newblock \emph{Discrete and Continuous Dynamical Systems}, 34\penalty0
  (4):\penalty0 1533--1574, 2014.
\newblock \doi{10.3934/dcds.2014.34.1533}.
\newblock URL \url{https://doi.org/10.3934/dcds.2014.34.1533}.

\bibitem[Lin et~al.(2014)Lin, Maire, Belongie, Hays, Perona, Ramanan,
  Doll{\'a}r, and Zitnick]{lin2014coco}
Tsung-Yi Lin, Michael Maire, Serge Belongie, James Hays, Pietro Perona, Deva
  Ramanan, Piotr Doll{\'a}r, and C.~Lawrence Zitnick.
\newblock {Microsoft COCO}: Common objects in context.
\newblock In \emph{Computer Vision -- ECCV 2014}, pp.\  740--755, 2014.
\newblock \doi{10.1007/978-3-319-10602-1_48}.

\bibitem[Lin et~al.(2025)Lin, Pathak, Li, Li, Xia, Neubig, Zhang, and
  Ramanan]{lin2024vqascore}
Zhiqiu Lin, Deepak Pathak, Baiqi Li, Jiayao Li, Xide Xia, Graham Neubig,
  Pengchuan Zhang, and Deva Ramanan.
\newblock Evaluating text-to-visual generation with image-to-text generation.
\newblock In \emph{Computer Vision -- ECCV 2024}, pp.\  366--384, 2025.
\newblock \doi{10.1007/978-3-031-72673-6_20}.

\bibitem[Lipman et~al.(2023)Lipman, Chen, Ben-Hamu, Nickel, and
  Le]{lipman2023flowmatching}
Yaron Lipman, Ricky T.~Q. Chen, Heli Ben-Hamu, Maximilian Nickel, and Matt Le.
\newblock Flow matching for generative modeling.
\newblock In \emph{International Conference on Learning Representations}, 2023.
\newblock URL \url{https://openreview.net/forum?id=PqvMRDCJT9t}.

\bibitem[Liu et~al.(2023)Liu, Gong, and Liu]{liu2023rectifiedflow}
Xingchao Liu, Chengyue Gong, and Qiang Liu.
\newblock Flow straight and fast: Learning to generate and transfer data with
  rectified flow.
\newblock In \emph{International Conference on Learning Representations}, 2023.
\newblock URL \url{https://openreview.net/forum?id=XVjTT1nw5z}.

\bibitem[Loshchilov \& Hutter(2019)Loshchilov and Hutter]{loshchilov2019adamw}
Ilya Loshchilov and Frank Hutter.
\newblock Decoupled weight decay regularization.
\newblock In \emph{International Conference on Learning Representations}, 2019.
\newblock URL \url{https://arxiv.org/abs/1711.05101}.

\bibitem[Lu et~al.(2022)Lu, Zhou, Bao, Chen, Li, and Zhu]{lu2022dpmsolver}
Cheng Lu, Yuhao Zhou, Fan Bao, Jianfei Chen, Chongxuan Li, and Jun Zhu.
\newblock {DPM-Solver}: A fast {ODE} solver for diffusion probabilistic model
  sampling in around 10 steps.
\newblock In \emph{Advances in Neural Information Processing Systems},
  volume~35, pp.\  5775--5787, 2022.
\newblock \doi{10.52202/068431-0418}.

\bibitem[Min et~al.(2026)Min, Koo, Yoo, and Sung]{min2026bezierflow}
Yunhong Min, Juil Koo, Seungwoo Yoo, and Minhyuk Sung.
\newblock {B\'ezierFlow}: Learning {B\'ezier} stochastic interpolant schedulers
  for few-step generation.
\newblock In \emph{International Conference on Learning Representations}, 2026.
\newblock URL \url{https://openreview.net/forum?id=PCuDI32xhQ}.

\bibitem[Obukhov et~al.(2020)Obukhov, Seitzer, Wu, Zhydenko, Kyl, and
  Lin]{obukhov2020torchfidelity}
Anton Obukhov, Maximilian Seitzer, Po-Wei Wu, Semen Zhydenko, Jonathan Kyl, and
  Elvis Yu-Jing Lin.
\newblock High-fidelity performance metrics for generative models in {PyTorch},
  2020.
\newblock URL \url{https://github.com/toshas/torch-fidelity}.
\newblock Version 0.4.0; DOI: 10.5281/zenodo.3786539.

\bibitem[Peng et~al.(2019)Peng, Kumar, Zhang, and Levine]{peng2019awr}
Xue~Bin Peng, Aviral Kumar, Grace Zhang, and Sergey Levine.
\newblock Advantage-weighted regression: Simple and scalable off-policy
  reinforcement learning.
\newblock \emph{arXiv preprint arXiv:1910.00177}, 2019.
\newblock URL \url{https://arxiv.org/abs/1910.00177}.

\bibitem[Rombach et~al.(2022)Rombach, Blattmann, Lorenz, Esser, and
  Ommer]{rombach2022latent}
Robin Rombach, Andreas Blattmann, Dominik Lorenz, Patrick Esser, and Bj{\"o}rn
  Ommer.
\newblock High-resolution image synthesis with latent diffusion models.
\newblock In \emph{Proceedings of the IEEE/CVF Conference on Computer Vision
  and Pattern Recognition}, pp.\  10684--10695, 2022.
\newblock URL
  \url{https://openaccess.thecvf.com/content/CVPR2022/html/Rombach_High-Resolution_Image_Synthesis_With_Latent_Diffusion_Models_CVPR_2022_paper.html}.

\bibitem[Sabour et~al.(2024)Sabour, Fidler, and Kreis]{sabour2024align}
Amirmojtaba Sabour, Sanja Fidler, and Karsten Kreis.
\newblock Align your steps: Optimizing sampling schedules in diffusion models.
\newblock In \emph{Proceedings of the 41st International Conference on Machine
  Learning}, volume 235 of \emph{Proceedings of Machine Learning Research},
  pp.\  42947--42975. PMLR, 2024.
\newblock URL \url{https://proceedings.mlr.press/v235/sabour24a.html}.

\bibitem[Salimans et~al.(2016)Salimans, Goodfellow, Zaremba, Cheung, Radford,
  and Chen]{salimans2016improved}
Tim Salimans, Ian Goodfellow, Wojciech Zaremba, Vicki Cheung, Alec Radford, and
  Xi~Chen.
\newblock Improved techniques for training {GANs}.
\newblock In \emph{Advances in Neural Information Processing Systems},
  volume~29, 2016.
\newblock URL
  \url{https://proceedings.neurips.cc/paper/2016/hash/8a3363abe792db2d8761d6403605aeb7-Abstract.html}.

\bibitem[Schulman et~al.(2017)Schulman, Wolski, Dhariwal, Radford, and
  Klimov]{schulman2017ppo}
John Schulman, Filip Wolski, Prafulla Dhariwal, Alec Radford, and Oleg Klimov.
\newblock Proximal policy optimization algorithms.
\newblock \emph{arXiv preprint arXiv:1707.06347}, 2017.
\newblock URL \url{https://arxiv.org/abs/1707.06347}.

\bibitem[Shaul et~al.(2024)Shaul, Perez, Chen, Thabet, Pumarola, and
  Lipman]{shaul2024bespoke}
Neta Shaul, Juan Perez, Ricky T.~Q. Chen, Ali Thabet, Albert Pumarola, and
  Yaron Lipman.
\newblock Bespoke solvers for generative flow models.
\newblock In \emph{International Conference on Learning Representations}, 2024.
\newblock URL \url{https://openreview.net/forum?id=1PXEY7ofFX}.

\bibitem[Song et~al.(2021{\natexlab{a}})Song, Meng, and Ermon]{song2021ddim}
Jiaming Song, Chenlin Meng, and Stefano Ermon.
\newblock Denoising diffusion implicit models.
\newblock In \emph{International Conference on Learning Representations},
  2021{\natexlab{a}}.
\newblock URL \url{https://openreview.net/forum?id=St1giarCHLP}.

\bibitem[Song et~al.(2021{\natexlab{b}})Song, Sohl-Dickstein, Kingma, Kumar,
  Ermon, and Poole]{song2021scorebased}
Yang Song, Jascha Sohl-Dickstein, Diederik~P. Kingma, Abhishek Kumar, Stefano
  Ermon, and Ben Poole.
\newblock Score-based generative modeling through stochastic differential
  equations.
\newblock In \emph{International Conference on Learning Representations},
  2021{\natexlab{b}}.
\newblock URL \url{https://openreview.net/forum?id=PxTIG12RRHS}.

\bibitem[Stancevic et~al.(2025)Stancevic, Handke, and
  Ambrogioni]{stancevic2025entropic}
Dejan Stancevic, Florian Handke, and Luca Ambrogioni.
\newblock Entropic time schedulers for generative diffusion models.
\newblock In \emph{Advances in Neural Information Processing Systems},
  volume~38, pp.\  44222--44252, 2025.
\newblock \doi{10.52202/085713-1474}.
\newblock URL
  \url{https://proceedings.neurips.cc/paper_files/paper/2025/hash/3ed10616ecdd776be283c0a45cf9332d-Abstract-Conference.html}.

\bibitem[Su et~al.(2024)Su, Ahmed, Lu, Pan, Bo, and Liu]{su2024roformer}
Jianlin Su, Murtadha Ahmed, Yu~Lu, Shengfeng Pan, Wen Bo, and Yunfeng Liu.
\newblock {RoFormer}: Enhanced transformer with {Rotary Position Embedding}.
\newblock \emph{Neurocomputing}, 568:\penalty0 127063, 2024.
\newblock \doi{10.1016/j.neucom.2023.127063}.

\bibitem[Tong et~al.(2024)Tong, Fatras, Malkin, Huguet, Zhang, Rector-Brooks,
  Wolf, and Bengio]{tong2024otcfm}
Alexander Tong, Kilian Fatras, Nikolay Malkin, Guillaume Huguet, Yanlei Zhang,
  Jarrid Rector-Brooks, Guy Wolf, and Yoshua Bengio.
\newblock Improving and generalizing flow-based generative models with
  minibatch optimal transport.
\newblock \emph{Transactions on Machine Learning Research}, 2024.
\newblock ISSN 2835-8856.
\newblock URL \url{https://openreview.net/forum?id=CD9Snc73AW}.

\bibitem[Tong et~al.(2025)Tong, Hoang, Liu, Van~den Broeck, and
  Niepert]{tong2024learning}
Vinh Tong, Trung-Dung Hoang, Anji Liu, Guy Van~den Broeck, and Mathias Niepert.
\newblock Learning to discretize denoising diffusion {ODEs}.
\newblock In \emph{International Conference on Learning Representations}, 2025.
\newblock URL
  \url{https://proceedings.iclr.cc/paper_files/paper/2025/hash/750046157471c56235a781f2eff6e226-Abstract-Conference.html}.

\bibitem[Trabucco et~al.(2021)Trabucco, Kumar, Geng, and
  Levine]{trabucco2021coms}
Brandon Trabucco, Aviral Kumar, Xinyang Geng, and Sergey Levine.
\newblock Conservative objective models for effective offline model-based
  optimization.
\newblock In \emph{Proceedings of the 38th International Conference on Machine
  Learning}, volume 139 of \emph{Proceedings of Machine Learning Research},
  pp.\  10358--10368. PMLR, 2021.
\newblock URL \url{https://proceedings.mlr.press/v139/trabucco21a.html}.

\bibitem[Vaswani et~al.(2017)Vaswani, Shazeer, Parmar, Uszkoreit, Jones, Gomez,
  Kaiser, and Polosukhin]{vaswani2017attention}
Ashish Vaswani, Noam Shazeer, Niki Parmar, Jakob Uszkoreit, Llion Jones,
  Aidan~N. Gomez, {\L}ukasz Kaiser, and Illia Polosukhin.
\newblock Attention is all you need.
\newblock In \emph{Advances in Neural Information Processing Systems},
  volume~30, 2017.
\newblock URL
  \url{https://proceedings.neurips.cc/paper_files/paper/2017/hash/3f5ee243547dee91fbd053c1c4a845aa-Abstract.html}.

\bibitem[Wang et~al.(2025)Wang, Li, Zhang, Song, Li, Ge, Zheng, and
  Wang]{wang2025dss}
Shuai Wang, Zexian Li, Qipeng Zhang, Tianhui Song, Xubin Li, Tiezheng Ge,
  Bo~Zheng, and Limin Wang.
\newblock Differentiable solver search for fast diffusion sampling.
\newblock In \emph{Proceedings of the 42nd International Conference on Machine
  Learning}, volume 267 of \emph{Proceedings of Machine Learning Research},
  pp.\  63549--63568. PMLR, 2025.
\newblock URL \url{https://proceedings.mlr.press/v267/wang25bh.html}.

\bibitem[Williams et~al.(2024)Williams, Campbell, Doucet, and
  Syed]{williams2024score}
Christopher Williams, Andrew Campbell, Arnaud Doucet, and Saifuddin Syed.
\newblock Score-optimal diffusion schedules.
\newblock In \emph{Advances in Neural Information Processing Systems},
  volume~37, pp.\  107960--107983, 2024.
\newblock \doi{10.52202/079017-3428}.
\newblock URL
  \url{https://proceedings.neurips.cc/paper_files/paper/2024/hash/c34057f0cfb685eadf7d8d7cc99f734a-Abstract-Conference.html}.

\bibitem[Xie et~al.(2025)Xie, Chen, Chen, Cai, Tang, Lin, Zhang, Li, Zhu, Lu,
  and Han]{xie2025sana}
Enze Xie, Junsong Chen, Junyu Chen, Han Cai, Haotian Tang, Yujun Lin, Zhekai
  Zhang, Muyang Li, Ligeng Zhu, Yao Lu, and Song Han.
\newblock {SANA}: Efficient high-resolution text-to-image synthesis with linear
  diffusion transformers.
\newblock In \emph{International Conference on Learning Representations}, 2025.
\newblock URL
  \url{https://proceedings.iclr.cc/paper_files/paper/2025/hash/34345e243156da67605d4b63d71c8d98-Abstract-Conference.html}.

\bibitem[Xu et~al.(2023)Xu, Liu, Wu, Tong, Li, Ding, Tang, and
  Dong]{xu2023imagereward}
Jiazheng Xu, Xiao Liu, Yuchen Wu, Yuxuan Tong, Qinkai Li, Ming Ding, Jie Tang,
  and Yuxiao Dong.
\newblock {ImageReward}: Learning and evaluating human preferences for
  text-to-image generation.
\newblock In \emph{Advances in Neural Information Processing Systems},
  volume~36, pp.\  15903--15935, 2023.
\newblock \doi{10.52202/075280-0700}.

\bibitem[Xue et~al.(2024)Xue, Liu, Chen, Zhang, Hu, Xie, and
  Li]{xue2024accelerating}
Shuchen Xue, Zhaoqiang Liu, Fei Chen, Shifeng Zhang, Tianyang Hu, Enze Xie, and
  Zhenguo Li.
\newblock Accelerating diffusion sampling with optimized time steps.
\newblock In \emph{Proceedings of the IEEE/CVF Conference on Computer Vision
  and Pattern Recognition}, pp.\  8292--8301, 2024.
\newblock \doi{10.1109/CVPR52733.2024.00792}.

\bibitem[Ye et~al.(2025)Ye, Chen, Li, Huang, Luo, and Qi]{ye2025schedule}
Zilyu Ye, Zhiyang Chen, Tiancheng Li, Zemin Huang, Weijian Luo, and Guo-Jun Qi.
\newblock Schedule on the fly: Diffusion time prediction for faster and better
  image generation.
\newblock In \emph{Proceedings of the IEEE/CVF Conference on Computer Vision
  and Pattern Recognition}, pp.\  23412--23422, 2025.
\newblock URL
  \url{https://openaccess.thecvf.com/content/CVPR2025/html/Ye_Schedule_On_the_Fly_Diffusion_Time_Prediction_for_Faster_and_CVPR_2025_paper.html}.

\bibitem[Yu et~al.(2026)Yu, Kothawade, Xie, Wu, and Fei]{yu2026instance}
Peiyu Yu, Suraj Kothawade, Sirui Xie, Ying~Nian Wu, and Hongliang Fei.
\newblock Designing instance-level sampling schedules via {REINFORCE} with
  {James--Stein} shrinkage.
\newblock In \emph{Proceedings of the IEEE/CVF Conference on Computer Vision
  and Pattern Recognition}, pp.\  36040--36050, 2026.
\newblock URL
  \url{https://openaccess.thecvf.com/content/CVPR2026/html/Yu_Designing_Instance-Level_Sampling_Schedules_via_REINFORCE_with_James-Stein_Shrinkage_CVPR_2026_paper.html}.

\bibitem[Zhang \& Chen(2023)Zhang and Chen]{zhang2023deis}
Qinsheng Zhang and Yongxin Chen.
\newblock Fast sampling of diffusion models with exponential integrator.
\newblock In \emph{International Conference on Learning Representations}, 2023.
\newblock URL \url{https://openreview.net/forum?id=Loek7hfb46P}.

\bibitem[Zhang et~al.(2018)Zhang, Isola, Efros, Shechtman, and
  Wang]{zhang2018lpips}
Richard Zhang, Phillip Isola, Alexei~A. Efros, Eli Shechtman, and Oliver Wang.
\newblock The unreasonable effectiveness of deep features as a perceptual
  metric.
\newblock In \emph{Proceedings of the IEEE Conference on Computer Vision and
  Pattern Recognition}, pp.\  586--595, 2018.
\newblock URL
  \url{https://openaccess.thecvf.com/content_cvpr_2018/html/Zhang_The_Unreasonable_Effectiveness_CVPR_2018_paper.html}.

\bibitem[Zhao et~al.(2023)Zhao, Bai, Rao, Zhou, and Lu]{zhao2023unipc}
Wenliang Zhao, Lujia Bai, Yongming Rao, Jie Zhou, and Jiwen Lu.
\newblock {UniPC}: A unified predictor-corrector framework for fast sampling of
  diffusion models.
\newblock In \emph{Advances in Neural Information Processing Systems},
  volume~36, pp.\  49842--49869, 2023.
\newblock \doi{10.52202/075280-2170}.

\end{thebibliography}

\newpage

\appendix

\section{Supporting Proofs and Derivations}
\label{app:clock_theory}
This appendix supports the representation and utility tilt in Sec.~\ref{sec:prelim}, the learning targets and refinement in Sec.~\ref{sec:implementation}, and the allocation analysis in Sec.~\ref{sec:fermat}. It gives exact finite-budget defect identities and conditional improvement bounds, their asymptotic allocation specialization, utility-tilt and Doob characterizations, and the finite-target and stochastic-policy details. The population clock laws, empirical allocation anchors, and refined policies are distinguished throughout.

\subsection{Exact re-clocking and fixed-field scope}
\label{app:reclocked}

For clock time \(\lambda\) and \(\vy_\lambda=\vx_{\phi_\rho(\lambda)}\), the transformed ODE is
\begin{equation}
\label{eq:reclocked-ode-main}
\frac{\mathrm{d}\vy_\lambda}{\mathrm{d}\lambda}
=
\frac{
\vv_\theta(\vy_\lambda,\phi_\rho(\lambda);\vc)
}{
\rho(\phi_\rho(\lambda))
}.
\end{equation}

\begin{lemma}[Exact re-clocking]
\label{lem:reclocked-ode}
Let \(\rho\in\gR\) satisfy
\(0<\rho_{\min}\le\rho(t)\le\rho_{\max}<\infty\) almost everywhere. Define
\(F_\rho(t)=\int_0^t\rho(a)\,\mathrm{d}a\) and \(\phi_\rho=F_\rho^{-1}\). If \(\vx_t\) solves Eq.~(\ref{eq:generative-ode}), then
\(\vy_\lambda=\vx_{\phi_\rho(\lambda)}\) is absolutely continuous and satisfies Eq.~(\ref{eq:reclocked-ode-main}) almost everywhere. In particular, \(\vy_1=\vx_1\).
\end{lemma}

\begin{proof}
The bounds on \(\rho\) make \(F_\rho\) strictly increasing, absolutely continuous, and bi-Lipschitz from \([0,1]\) onto itself. Its inverse is absolutely continuous and obeys
\[
\phi_\rho'(\lambda)
=
\frac{1}{\rho(\phi_\rho(\lambda))}
\quad\text{for a.e. }\lambda.
\]
The chain rule for absolutely continuous functions gives
\[
\frac{\mathrm{d}\vy_\lambda}{\mathrm{d}\lambda}
=
\vv_\theta(\vx_{\phi_\rho(\lambda)},\phi_\rho(\lambda);\vc)
\phi_\rho'(\lambda)
=
\frac{\vv_\theta(\vy_\lambda,\phi_\rho(\lambda);\vc)}
{\rho(\phi_\rho(\lambda))}
\]
almost everywhere. Since \(F_\rho(1)=1\), \(\phi_\rho(1)=1\), so the endpoint is unchanged.
\end{proof}

This result includes the positive piecewise-constant densities used in the finite-bin implementation. Reparameterization preserves the exact endpoint; the implementation evaluates the original frozen field on the induced grid, as specified in Sec.~\ref{sec:prelim}.

\subsection{Finite-step non-invariance: an Euler witness}
\label{app:euler-defect}

For a smooth frozen field, the exact-minus-Euler local defect on an induced interval is
\begin{equation}
\label{eq:euler-clock-defect}
\vdelta_{\mathrm{FE},k}^{\rho}
=
\frac{(\Delta t_k^\rho)^2}{2}
(\mathrm{D}_t\vv_\theta)
(\vx_{\tau_k^\rho},\tau_k^\rho;\vc)
+
O((\Delta t_k^\rho)^3).
\end{equation}
Here \(\mathrm D_t=\partial_t+\vv_\theta\!\cdot\!\nabla_{\vx}\), with \(\mathrm D_t\vv_\theta=\partial_t\vv_\theta+(\mJ_{\vx}\vv_\theta)\vv_\theta\). We use column vectors and \([\mJ_{\vx}\vf]_{ij}=\partial f_i/\partial x_j\). Both interval width and evaluation time depend on the clock.

\begin{lemma}[Forward-Euler local defect]
\label{lem:euler-clock-defect}
Assume \(\vv_\theta\) is twice continuously differentiable on a neighborhood of the exact trajectory. For a step of width \(\Delta t>0\) beginning at \((\vx_t,t)\), the exact-minus-Euler local defect is
\[
\Phi_{t,t+\Delta t}(\vx_t)
-
\{\vx_t+\Delta t\,\vv_\theta(\vx_t,t;\vc)\}
=
\frac{(\Delta t)^2}{2}
(\mathrm{D}_t\vv_\theta)(\vx_t,t;\vc)
+O((\Delta t)^3),
\]
where
\[
\mathrm{D}_t
:=
\partial_t+\vv_\theta(\vx,t;\vc)\!\cdot\!\nabla_{\vx},
\qquad
(\mathrm{D}_t\vv_\theta)(\vx,t;\vc)
=
\partial_t\vv_\theta(\vx,t;\vc)
+
\mJ_{\vx}\vv_\theta(\vx,t;\vc)\,\vv_\theta(\vx,t;\vc).
\]
The operator \(\mathrm{D}_t\) is the material derivative induced by the frozen field.
\end{lemma}

\begin{proof}
Along the solution, \(\dot\vx_t=\vv_\theta(\vx_t,t;\vc)\) and
\[
\ddot\vx_t
=
\partial_t\vv_\theta(\vx_t,t;\vc)
+
\mJ_{\vx}\vv_\theta(\vx_t,t;\vc)\dot\vx_t
=
(\mathrm{D}_t\vv_\theta)(\vx_t,t;\vc).
\]
Taylor expansion of \(\vx_{t+\Delta t}\) about \(t\) gives the result.
\end{proof}

For \(\Delta t=\Delta t_k^\rho\) and \(t=\tau_k^\rho\), this is the defect in Eq.~(\ref{eq:euler-clock-defect}); both its width and evaluation point depend on \(\rho\). The resulting endpoint dependence is generic rather than universal: the coefficient can vanish, a method can be exact for a special field, or propagated signed defects can cancel.

\subsection{Node density induced by inverse-CDF placement}
\label{app:node-density}

\begin{lemma}[Clock-induced step widths]
\label{lem:node-density}
Let \(0<\rho_{\min}\le\rho(t)\le\rho_{\max}<\infty\) almost everywhere and set
\(\tau_k^\rho=F_\rho^{-1}(k/K)\). Then
\[
\frac{1}{K\rho_{\max}}
\le
\Delta t_k^\rho
:=
\tau_{k+1}^\rho-\tau_k^\rho
\le
\frac{1}{K\rho_{\min}}.
\]
If \(\rho\) is continuous on \([\tau_k^\rho,\tau_{k+1}^\rho]\), there is a
\(\zeta_k^\rho\) in that interval such that
\[
\Delta t_k^\rho
=
\frac{1}{K\rho(\zeta_k^\rho)}.
\]
Moreover, for every continuous \(f\),
\[
\frac{1}{K}\sum_{k=0}^{K-1}f(\tau_k^\rho)
\longrightarrow
\int_0^1 f(t)\rho(t)\,\mathrm{d}t.
\]
\end{lemma}

\begin{proof}
Inverse-CDF placement gives
\[
\int_{\tau_k^\rho}^{\tau_{k+1}^\rho}\rho(t)\,\mathrm{d}t
=
\frac{1}{K}.
\]
The density bounds imply the two-sided step-width bound, and continuity on the interval gives the stated \(\zeta_k^\rho\) by the integral mean-value theorem. For the final claim, with \(\lambda_k=k/K\),
\[
\frac{1}{K}\sum_{k=0}^{K-1}f(\tau_k^\rho)
=
\frac{1}{K}\sum_{k=0}^{K-1}f(\phi_\rho(\lambda_k))
\longrightarrow
\int_0^1 f(\phi_\rho(\lambda))\,\mathrm{d}\lambda
=
\int_0^1 f(t)\rho(t)\,\mathrm{d}t.
\]
\end{proof}

Thus \(K\rho(t)\,\mathrm{d}t\) is the asymptotic number of macro-steps assigned near \(t\), and the uniform lower density bound gives \(\max_k\Delta t_k^\rho=O(K^{-1})\). For multistage solvers, the \(\tau_k^\rho\) are macro-step boundaries; internal stage times remain those prescribed by the fixed solver on each interval.

\subsection{Finite-budget defects and asymptotic allocation analysis}
\label{app:effective-medium}
Let \(\Phi_{t_0,t_1}(\vx)\) denote the exact flow map of Eq.~(\ref{eq:generative-ode}) with fixed context suppressed, and let \(\Psi_{s,\Delta t}(\vx,t;\vc)\) denote one macro-step of solver \(s\). On the clock grid, the full exact-minus-numerical local defect is
\begin{equation}
\label{eq:local-defect-app}
\vdelta_{s,k}^{\rho}
=
\Phi_{\tau_k^\rho,\tau_{k+1}^\rho}(\vx_{\tau_k^\rho})
-
\Psi_{s,\Delta t_k^\rho}(\vx_{\tau_k^\rho},\tau_k^\rho;\vc).
\end{equation}

\textbf{Exact finite-budget propagation.}
Fix a finite grid with \(K=K_s(b)\ge1\), and abbreviate
\(\vx_k=\vx_{\tau_k^\rho}\), \(\vy_k=\widehat{\vx}_{\tau_k^\rho}^\rho\),
\(\Psi_k(\vx)=\Psi_{s,\Delta t_k^\rho}(\vx,\tau_k^\rho;\vc)\), and
\(\vdelta_k=\vdelta_{s,k}^\rho\). Thus \(\vy_{k+1}=\Psi_k(\vy_k)\) and \(\vy_0=\vx_0\);
\(\vy_K\) and \(\vx_K\) are the numerical and exact terminal states. Write
\(u(\vx)=u_m(\vx,\vc)\). The following integral mean-value argument specializes
classical adjoint-based error analysis~\citep{cao2004adjoint} to the full
clock-dependent numerical updates; it does not truncate the local defect.

\begin{proposition}[Exact finite-budget utility decomposition]
\label{prop:finite-budget-identity}
Assume each \(\Psi_k\) is continuously differentiable on a neighborhood of the
segment joining \(\vx_k\) and \(\vy_k\), and \(u\) is continuously differentiable
on a neighborhood of the terminal segment. Set \(\ve_k=\vy_k-\vx_k\) and define
\begin{equation}
\label{eq:finite-averaged-adjoint-app}
\begin{aligned}
\overline{\mA}_k
&=\int_0^1\mJ_{\vx}\Psi_k(\vx_k+\theta\ve_k)\,\mathrm{d}\theta,\\
\overline{\va}_K
&=\int_0^1\nabla u(\vx_K+\theta\ve_K)\,\mathrm{d}\theta,
\qquad
\overline{\va}_k=\overline{\mA}_k^\top\overline{\va}_{k+1}.
\end{aligned}
\end{equation}
Then, for this finite grid,
\begin{equation}
\label{eq:finite-utility-identity-app}
u(\vy_K)-u(\vx_K)
=-\sum_{k=0}^{K-1}\langle\overline{\va}_{k+1},\vdelta_k\rangle.
\end{equation}
No small-step or solver-order assumption is required.
\end{proposition}
\begin{proof}
The integral mean-value formula gives
\(\ve_{k+1}=\overline{\mA}_k\ve_k-\vdelta_k\) and
\(u(\vy_K)-u(\vx_K)=\overline{\va}_K^\top\ve_K\). Hence
\[
\overline{\va}_{k+1}^\top\ve_{k+1}
=\overline{\va}_k^\top\ve_k-\overline{\va}_{k+1}^\top\vdelta_k.
\]
Summing and using \(\ve_0=0\) proves the identity.
\end{proof}

Both the full defects and the averaged discrete adjoints depend on the finite
clock and its numerical trajectory. Their dependence retains nonlinear
propagation and large-step effects; Eq.~(\ref{eq:finite-utility-identity-app})
does not identify a clock-independent profile or make these quantities available
from offline utility observations. A bound for an ordinary discrete adjoint
makes the effect of linearization explicit. All norms below are Euclidean or the
corresponding induced operator and bilinear norms.

\begin{proposition}[Finite-budget remainder and allocation comparison]
\label{prop:finite-budget-bound}
Under the preceding setup, suppose the maps and utility are \(C^2\) on the
stated neighborhoods. On the respective state segments, let \(L_k\) and \(H_k\)
bound \(\|\mJ_{\vx}\Psi_k\|\) and \(\|\nabla^2_{\vx}\Psi_k\|\), and let
\(H_u\) bound \(\|\nabla^2u\|\) on the terminal segment. Define
\begin{equation}
\label{eq:finite-linear-adjoint-app}
\begin{aligned}
\va_K^{\mathrm d}&=\nabla u(\vx_K),
&\va_k^{\mathrm d}&=\mJ_{\vx}\Psi_k(\vx_k)^\top\va_{k+1}^{\mathrm d},\\
E_0&=0,
&E_{k+1}&=L_kE_k+\|\vdelta_k\|,\\
\mathcal D_K(\rho)&=\sum_{k=0}^{K-1}\langle\va_{k+1}^{\mathrm d},\vdelta_k\rangle,
&\mathcal B_K(\rho)&=\frac{H_u}{2}E_K^2+
\frac12\sum_{k=0}^{K-1}\|\va_{k+1}^{\mathrm d}\|H_kE_k^2.
\end{aligned}
\end{equation}
Then
\begin{equation}
\label{eq:finite-remainder-app}
\bigl|u(\vy_K)-u(\vx_K)+\mathcal D_K(\rho)\bigr|
\le\mathcal B_K(\rho).
\end{equation}
For two clocks \(\rho,\rho_0\) at the same setting and source draw, it follows that
\begin{equation}
\label{eq:finite-allocation-improvement-app}
u_m(\widehat{\vx}_1^\rho,\vc)-u_m(\widehat{\vx}_1^{\rho_0},\vc)
\ge\mathcal D_K(\rho_0)-\mathcal D_K(\rho)
-\mathcal B_K(\rho_0)-\mathcal B_K(\rho).
\end{equation}
A strictly positive right-hand side is sufficient for finite-budget utility
improvement. If all update maps are affine and \(u\) is linear, we can take
\(H_k=H_u=0\), so \(\mathcal B_K=0\) and Eq.~(\ref{eq:finite-remainder-app}) is an equality with
zero residual at every budget.
\end{proposition}
\begin{proof}
The Jacobian bounds give
\(\|\ve_{k+1}\|\le L_k\|\ve_k\|+\|\vdelta_k\|\), hence
\(\|\ve_k\|\le E_k\). Taylor's formula with its remainder retained gives
\[
\ve_{k+1}=\mJ_{\vx}\Psi_k(\vx_k)\ve_k-\vdelta_k+\vr_k,
\qquad \|\vr_k\|\le\tfrac12H_kE_k^2.
\]
Telescoping with \(\va_k^{\mathrm d}\), and writing the terminal Taylor remainder
as \(r_u\), yields
\[
u(\vy_K)-u(\vx_K)
=-\mathcal D_K(\rho)+\sum_{k=0}^{K-1}
\langle\va_{k+1}^{\mathrm d},\vr_k\rangle+r_u,
\qquad |r_u|\le\tfrac12H_uE_K^2.
\]
The triangle inequality proves Eq.~(\ref{eq:finite-remainder-app}). The exact
endpoint is common to both clocks, so subtraction proves
Eq.~(\ref{eq:finite-allocation-improvement-app}). Affine updates and linear
utility have zero Hessians.
\end{proof}

These are conditional analytical bounds, not computed certificates for the
pretrained-model experiments. Large defects, Jacobian products, or curvature can
make \(\mathcal B_K\) uninformative, even though the identity remains exact.
A differentiable batch utility is covered by the product state; conditional
expectations preserve the identities and inequalities when their terms are
integrable. Nonsmooth scores need not admit this adjoint representation.
For a fixed multistep rule, the finite-budget argument applies to an augmented
history state when its update maps satisfy the stated differentiability
conditions and the full startup defect is included. This does not by itself
establish the classical-order expansion for variable-step AB2: its Euler startup
has an \(O((\Delta t_0)^2)\) defect, of the same order as an
\(O(K^{-2})\) global error, and must be retained in any second-order expansion.

\textbf{Small-mesh specialization.}
The next theorem replaces the full defects by their principal terms and the
discrete propagation by the exact-flow Jacobian. These additional approximations,
not Eq.~(\ref{eq:finite-utility-identity-app}), require mesh refinement.

\begin{theorem}[Asymptotic adjoint-weighted terminal defect]
\label{thm:terminal-utility-defect}
Fix a source draw \(\vx_0\) and \((m,s,\vc)\), and let \(K\to\infty\) through budgets with \(K_s(b_K)=K\). Assume all clocks in the sequence satisfy common bounds
\(0<\rho_{\min}\le\rho(t)\le\rho_{\max}<\infty\). Assume the frozen field and a scalar samplewise utility \(u_m(\cdot,\vc)\) are sufficiently smooth, the one-step map is stable and \(C^2\) in state with \(\|\nabla_{\vx}^2\Psi_{s,\Delta t}\|=O(\Delta t)\) near the trajectory, and the following local-defect expansion holds uniformly together with its state Jacobian:
\begin{equation}
\label{eq:principal-defect-app}
\vdelta_{s,k}^{\rho}
=
\vd_s(\vx_{\tau_k^\rho},\tau_k^\rho;\vc)
(\Delta t_k^\rho)^{p_s+1}
+
O((\Delta t_k^\rho)^{p_s+2}),
\end{equation}
where \(p_s\in\mathbb N\) is the classical order. If \(\widehat{\vx}_1^\rho\) is the numerical endpoint, then
\begin{equation}
\label{eq:state-defect-propagation-app}
\widehat{\vx}_1^\rho-\vx_1
=
-
\sum_{k=0}^{K-1}
\mJ_{\vx}\Phi_{\tau_{k+1}^\rho,1}(\vx_{\tau_{k+1}^\rho})
\vd_s(\vx_{\tau_k^\rho},\tau_k^\rho;\vc)
(\Delta t_k^\rho)^{p_s+1}
+
o(K^{-p_s}),
\end{equation}
and Eq.~(\ref{eq:adjoint-defect-main}) follows with
\[
\va_m(t)
=
\bigl[\mJ_{\vx}\Phi_{t,1}(\vx_t)\bigr]^\top
\nabla_{\vx}u_m(\vx_1,\vc).
\]
Equivalently,
\[
-\dot{\va}_m(t)
=
\bigl[\mJ_{\vx}\vv_\theta(\vx_t,t;\vc)\bigr]^\top\va_m(t),
\qquad
\va_m(1)=\nabla_{\vx}u_m(\vx_1,\vc).
\]
\end{theorem}

\begin{proof}
Let \(\widehat{\vx}_{\tau_k^\rho}^\rho\) be the numerical state and
\(\ve_k^\rho=\widehat{\vx}_{\tau_k^\rho}^\rho-\vx_{\tau_k^\rho}\). Differentiating the uniformly valid defect expansion in the state gives
\[
\mJ_{\vx}\Psi_{s,\Delta t_k^\rho}(\vx_{\tau_k^\rho},\tau_k^\rho;\vc)
=
\mJ_{\vx}\Phi_{\tau_k^\rho,\tau_{k+1}^\rho}(\vx_{\tau_k^\rho})
+
O((\Delta t_k^\rho)^{p_s+1}).
\]
Taylor expansion of the exact error recursion in Proposition~\ref{prop:finite-budget-identity} therefore yields
\[
\ve_{k+1}^\rho
=
\mJ_{\vx}\Phi_{\tau_k^\rho,\tau_{k+1}^\rho}(\vx_{\tau_k^\rho})\ve_k^\rho
-
\vdelta_{s,k}^{\rho}
+
\vR_{s,k}^\rho.
\]
Stability and Lemma~\ref{lem:node-density} give \(\max_k\Delta t_k^\rho=O(K^{-1})\) and \(\max_k\|\ve_k^\rho\|=O(K^{-p_s})\). Together with the Jacobian-level defect remainder and the second-derivative bound, this yields
\[
\sum_{k=0}^{K-1}
O\!\left(
\Delta t_k^\rho\|\ve_k^\rho\|^2
+(\Delta t_k^\rho)^{p_s+1}\|\ve_k^\rho\|
+(\Delta t_k^\rho)^{p_s+2}
\right)
=
o(K^{-p_s}).
\]
Discrete variation of constants then gives Eq.~(\ref{eq:state-defect-propagation-app}); the minus sign follows from defining the defect as exact minus numerical. Finally,
\[
u_m(\widehat{\vx}_1^\rho,\vc)-u_m(\vx_1,\vc)
=
\nabla_{\vx}u_m(\vx_1,\vc)^\top
(\widehat{\vx}_1^\rho-\vx_1)
+
o(K^{-p_s}),
\]
which yields Eq.~(\ref{eq:adjoint-defect-main}). Differentiating the flow-map Jacobian representation gives the adjoint equation.
\end{proof}

Replacing \(\va_m(\tau_{k+1}^\rho)\) by \(\va_m(\tau_k^\rho)\) changes the sum by \(O(K^{-(p_s+1)})=o(K^{-p_s})\): the adjoint is Lipschitz and \(\max_k\Delta t_k^\rho=O(K^{-1})\). The expansion is samplewise and signed; a differentiable batch utility follows by applying the argument to the product ODE. Eq.~(\ref{eq:fermat-action-main}) replaces this signed expansion by a nonnegative allocation surrogate and therefore discards cancellation. For smooth utilities, \(\kappa_\xi(t)\) may be interpreted as an average or envelope over source and evaluation draws of
\[
\left|
\left\langle
\va_m(t),
\vd_s(\vx_t,t;\vc)
\right\rangle
\right|.
\]
The exact finite-budget terms in Eq.~(\ref{eq:finite-utility-identity-app}) generally depend on the clock, so they need not reduce to this fixed profile. For nonsmooth scores and very low NFEs, a clock-independent \(\kappa_\xi\), including a budget-dependent one, remains a modeling choice rather than a consequence of the identity. GICO instead fits the measured finite-budget utility.

\subsection{Allocation surrogate and optimal density}
\label{app:fermat-action}
\label{app:optimal-density}

\begin{theorem}[Allocation surrogate and optimal density]
\label{thm:fermat-allocation}
Let \(p_s\in\mathbb N\).

\emph{(i) Continuum limit.} If \(\rho\) and \(\kappa_\xi\) are continuous, \(0<\rho_{\min}\le\rho\le\rho_{\max}<\infty\), and the profile is fixed along the refinement sequence, then
\[
\gA_{\xi,K}^{\mathrm{disc}}(\rho)
=
\sum_{k=0}^{K-1}
\kappa_\xi(\tau_k^\rho)(\Delta t_k^\rho)^{p_s+1}
\]
satisfies
\begin{equation}
\label{eq:action-limit-app}
K^{p_s}\gA_{\xi,K}^{\mathrm{disc}}(\rho)
\longrightarrow
\int_0^1\kappa_\xi(t)\rho(t)^{-p_s}\,\mathrm{d}t.
\end{equation}

\emph{(ii) Optimal allocation.} If \(\kappa_\xi(t)>0\) almost everywhere and
\(\kappa_\xi^{1/(p_s+1)}\in L^1([0,1])\), then Eq.~(\ref{eq:fermat-optimal-density-main}) is the unique minimizer over \(\gR\), and
\begin{equation}
\label{eq:fermat-minimum-app}
\min_{\rho\in\gR}
\int_0^1\kappa_\xi(t)\rho(t)^{-p_s}\,\mathrm{d}t
=
\left(
\int_0^1\kappa_\xi(t)^{1/(p_s+1)}\,\mathrm{d}t
\right)^{p_s+1}.
\end{equation}
\end{theorem}

\begin{proof}
For part (i), let \(\lambda_k=k/K\) and \(\phi=\phi_\rho\). For some
\(\bar\lambda_k\in(\lambda_k,\lambda_{k+1})\),
\[
K\Delta t_k^\rho
=
K\{\phi(\lambda_{k+1})-\phi(\lambda_k)\}
=
\phi'(\bar\lambda_k).
\]
Therefore
\[
K^{p_s}\gA_{\xi,K}^{\mathrm{disc}}(\rho)
=
\frac{1}{K}\sum_{k=0}^{K-1}
\kappa_\xi(\phi(\lambda_k))
\phi'(\bar\lambda_k)^{p_s+1},
\]
which converges to
\[
\int_0^1
\kappa_\xi(\phi(\lambda))\phi'(\lambda)^{p_s+1}\,\mathrm{d}\lambda
=
\int_0^1\kappa_\xi(t)\rho(t)^{-p_s}\,\mathrm{d}t.
\]
The same limit holds for bounded positive piecewise-continuous densities with finitely many jumps: apply the argument on each continuity interval; after rescaling, the finitely many grid cells crossing jumps contribute \(O(K^{-1})\). For part (ii), H\"older's inequality gives
\begin{align*}
\int_0^1\kappa_\xi(t)^{1/(p_s+1)}\,\mathrm{d}t
&=
\int_0^1
\{\kappa_\xi(t)\rho(t)^{-p_s}\}^{1/(p_s+1)}
\rho(t)^{p_s/(p_s+1)}\,\mathrm{d}t\\
&\le
\left(
\int_0^1\kappa_\xi(t)\rho(t)^{-p_s}\,\mathrm{d}t
\right)^{1/(p_s+1)}
\left(\int_0^1\rho(t)\,\mathrm{d}t\right)^{p_s/(p_s+1)}.
\end{align*}
Since \(\int\rho=1\), this proves the lower bound in Eq.~(\ref{eq:fermat-minimum-app}). Equality holds exactly when
\(\rho(t)^{p_s+1}\propto\kappa_\xi(t)\), and normalization gives Eq.~(\ref{eq:fermat-optimal-density-main}). Strict convexity of \(u\mapsto u^{-p_s}\), together with \(\kappa_\xi>0\) almost everywhere, gives uniqueness.
\end{proof}

The Fermat-type analogy concerns allocation along a fixed trajectory: Eq.~(\ref{eq:fermat-optimal-density-main}) makes each interval's integral of \(\kappa_\xi(t)^{1/(p_s+1)}\) equal to \(K^{-1}\int_0^1\kappa_\xi(t)^{1/(p_s+1)}\,\mathrm{d}t\). This is a weighted-coordinate interpretation, not optical path optimization. For a profile fixed along refinement, \(K^{-p_s}\) changes the surrogate value but not its minimizer. At low NFEs, budget-dependent profiles are a modeling choice; the analysis does not guarantee budget transfer. If \(\kappa_\xi\) vanishes, the unconstrained optimizer may lie on the boundary of \(\gR\). For integrable \(\kappa_\xi>0\) almost everywhere and analytic box constraints
\(0<\rho_{\min}<1<\rho_{\max}<\infty\), the convex KKT solution is
\[
\rho_{\xi,\mathrm{box}}^\star(t)
=
\operatorname{clip}
\left(
\gamma_{\xi,\mathrm{box}}\kappa_\xi(t)^{1/(p_s+1)},
\rho_{\min},
\rho_{\max}
\right),
\]
where \(\gamma_{\xi,\mathrm{box}}>0\) normalizes the density. If either bound equals one, uniform is the only feasible density. If \(\kappa_\xi=0\) on a set of positive measure, the clipped formula fixes \(\rho=\rho_{\min}\) there. If it cannot then be normalized, the remaining mass is allocated on that zero-cost set within the box, and minimizers need not be unique there. The finite-bin numerical guard in Appx~\ref{app:density-representation} separately enforces positive, finite representations; it does not require or estimate \(\kappa_\xi\).

\textbf{Controlled validation of the utility-dependent allocation.}
We specialize Propositions~\ref{prop:finite-budget-identity}--\ref{prop:finite-budget-bound} and Theorems~\ref{thm:terminal-utility-defect}--\ref{thm:fermat-allocation} to an exactly solvable two-dimensional ODE. The dynamics, source draws, and Euler update rule are held fixed while the terminal utility changes. These checks concern analytically constructed allocations. For \(i\in\{1,2\}\), let
\[
\dot x_{t,i}=g_i(t)x_{t,i},\qquad
 g_i(t)=0.05+0.2\,\sigma\bigl(20(t-\zeta_i)\bigr),\qquad
 (\zeta_1,\zeta_2)=(0.25,0.75),
\]
where \(\sigma(z)=(1+e^{-z})^{-1}\). Initial states follow
\(\vx_0\sim\operatorname{Uniform}([0.8,1.2]^2)\), with zero conditioning, and
\(u_1(\vx)=x_1\), \(u_2(\vx)=x_2\). The first coefficient changes most sharply early and the second late.

\textbf{Exact trajectory, adjoint, and allocation.}
Define the integrated coefficient
\[
G_i(t)=\int_0^t g_i(a)\,\mathrm{d}a
=0.05t+0.01\log\!\left(
\frac{1+e^{20(t-\zeta_i)}}{1+e^{-20\zeta_i}}
\right).
\]
Then \(x_{t,i}=x_{0,i}e^{G_i(t)}\). For utility \(u_m\), the terminal condition is the coordinate vector \(\ve_m\), and the backward adjoint has the exact solution
\[
\va_m(t)=e^{G_m(1)-G_m(t)}\ve_m,\qquad
-\dot{\va}_m(t)=\operatorname{diag}(g_1(t),g_2(t))\va_m(t),\qquad
\va_m(1)=\ve_m.
\]
Writing \(q_i(t)=g_i'(t)+g_i(t)^2\), with
\(g_i'(t)=4\sigma(20(t-\zeta_i))[1-\sigma(20(t-\zeta_i))]\), the principal exact-minus-Euler defect is
\(d_{\mathrm{FE},i}(\vx_t,t)=\tfrac12q_i(t)x_{t,i}\). For a fixed source draw, its adjoint-weighted profile therefore simplifies to
\[
\kappa_m(t):=\langle\va_m(t),\vd_{\mathrm{FE}}(\vx_t,t)\rangle
=\frac{x_{1,m}}{2}q_m(t)>0,\qquad
\rho_m^\star(t)=\frac{\sqrt{q_m(t)}}{\int_0^1\sqrt{q_m(a)}\,\mathrm{d}a}.
\]
The positive factor \(x_{1,m}/2\) cancels in normalized density. Thus the allocation is source-independent but utility-dependent: the two profiles are not proportional, so their unique surrogate minimizers differ. A fixed utility-independent defect-norm allocation cannot minimize both allocation surrogates. Positivity also makes all leading contributions sign-consistent; no absolute-value relaxation is needed here.

\textbf{Finite-bin construction and surrogate check.}
Use \(B=64\) equal flow-time bins \(I_j=[j/B,(j+1)/B)\), with the final bin including one. Bin-integrating the continuous adjoint allocation gives
\[
p_{m,j}=\int_{I_j}\rho_m^\star(t)\,\mathrm{d}t,\qquad
\rho_{m,B}(t)=Bp_{m,j}\quad(t\in I_j),\qquad
\tau_k^\rho=F_\rho^{-1}(k/K).
\]
All masses are strictly positive. The represented density is fixed across budgets; only its decoded node count changes. With \(p_s=1\), the surrogate and its ratio to the continuous minimum are
\[
\gA_{m,K}(\rho)=\frac{x_{1,m}}{2K}\int_0^1\frac{q_m(t)}{\rho(t)}\,\mathrm{d}t,\qquad
\operatorname{AR}_m(\rho)=
\frac{\displaystyle\int_0^1 q_m(t)/\rho(t)\,\mathrm{d}t}
{\displaystyle\left(\int_0^1\sqrt{q_m(t)}\,\mathrm{d}t\right)^2}\ge 1.
\]
For \(\rho_{m,B}\), the numerator is
\(\sum_j(Bp_{m,j})^{-1}\int_{I_j}q_m(t)\,\mathrm{d}t\).
The ratios are \(1.0004844\) for \(u_1\) and \(1.0006703\) for \(u_2\), both within \(0.07\%\) of the continuous minimum. This assesses the finite representation of the analytical allocation, not finite-NFE optimality.

\textbf{Finite-budget Euler utility.}
Forward Euler uses one field evaluation per interval, so \(b=K\). For either \(\rho\equiv1\) or \(\rho=\rho_{m,B}\), put \(h_k=\tau_{k+1}^\rho-\tau_k^\rho\). Its endpoint and positive exact-minus-numerical utility error are
\[
\widehat x_{1,m}^{\rho}=x_{0,m}\prod_{k=0}^{K-1}\bigl[1+h_kg_m(\tau_k^\rho)\bigr],\qquad
L_{m,K}(\rho)=x_{1,m}-\widehat x_{1,m}^{\rho}>0.
\]
\textbf{Exact finite-budget allocation.}
The finite-step loss has the equivalent logarithmic form
\begin{equation}
\label{eq:synthetic-log-loss-app}
\Lambda_{m,K}(\rho)=G_m(1)-\sum_{k=0}^{K-1}
\log\bigl(1+h_kg_m(\tau_k^\rho)\bigr),
\qquad
L_{m,K}(\rho)=x_{1,m}\bigl(1-e^{-\Lambda_{m,K}(\rho)}\bigr).
\end{equation}
Because \(g_m>0\) and \(g_m'>0\), each exact integrated coefficient exceeds
\(h_kg_m(\tau_k^\rho)>\log(1+h_kg_m(\tau_k^\rho))\). Thus
\(\Lambda_{m,K}>0\), and decreasing it is exactly equivalent to decreasing
terminal-utility error and increasing \(u_m\), at any finite \(K\).
For \(f_{m,k}=1+h_kg_m(\tau_k^\rho)\), the full defect and discrete adjoint are
\[
\delta_{m,k}=x_{\tau_k^\rho,m}
\left[e^{G_m(\tau_{k+1}^\rho)-G_m(\tau_k^\rho)}-f_{m,k}\right],
\qquad
 a_{m,k+1}^{\mathrm d}=\prod_{\ell=k+1}^{K-1}f_{m,\ell}.
\]
An empty product is one. Euler's update is linear in state and both utilities
are linear, so Proposition~\ref{prop:finite-budget-bound} gives the exact
identity \(L_{m,K}=\sum_k a_{m,k+1}^{\mathrm d}\delta_{m,k}\) with no
linearization remainder. It is distinct from the principal-defect prediction
below.

\textbf{Utility-dependent improving directions at two steps.}
For the grid \((0,a,1)\), maximizing the numerical utility is equivalent to
maximizing
\(\ell_m(a)=\log(1+a g_m(0))+\log(1+(1-a)g_m(a))\), whose derivative is
\begin{equation}
\label{eq:synthetic-two-step-direction-app}
\ell_m'(a)=\frac{g_m(0)}{1+a g_m(0)}+
\frac{(1-a)g_m'(a)-g_m(a)}{1+(1-a)g_m(a)}.
\end{equation}
Direct interval evaluation at the uniform node gives
\(\ell_1'(1/2)\in[-0.15929,-0.15927]\) and
\(\ell_2'(1/2)\in[0.01168,0.01170]\). Differentiability therefore implies that a
sufficiently small earlier movement improves \(u_1\), whereas a later movement
improves \(u_2\). This proves utility-dependent improving directions at
\(K=2\); it does not assert global finite-budget optimality of the analytical
allocations.

\textbf{Leading-order signed-error prediction.}
The right-endpoint adjoint in Eq.~(\ref{eq:adjoint-defect-main}) gives
\begin{align*}
P_{m,K}(\rho)
&=\frac{x_{1,m}}{2}\sum_{k=0}^{K-1}
 e^{G_m(\tau_k^\rho)-G_m(\tau_{k+1}^\rho)}q_m(\tau_k^\rho)h_k^2,\\
u_m(\widehat{\vx}_1^\rho)-u_m(\vx_1)&=-P_{m,K}(\rho)+o(K^{-1}).
\end{align*}
Thus \(P_{m,K}\) predicts \(L_{m,K}\), whereas \(-P_{m,K}\) predicts the signed utility change. Replacing the right-endpoint adjoint by its left-endpoint value removes the exponential factor and changes the sum by \(O(K^{-2})\); we retain that factor in the numerical check. Report
\[
\varepsilon_{m,K}(\rho)=100\frac{|P_{m,K}(\rho)-L_{m,K}(\rho)|}{L_{m,K}(\rho)},\qquad
R_{m,K}(\rho)=100\left(1-\frac{L_{m,K}(\rho)}{L_{m,K}(1)}\right).
\]
Positive \(R_{m,K}\) means less terminal-utility error than uniform, not the same percentage increase in absolute utility. Both ratios cancel the source amplitude exactly. Evaluating at \(\vx_0=(1,1)\) also gives the expected absolute errors under the specified source distribution.

\textbf{Numericals.}
Tab.~\ref{tab:controlled-adjoint-validation} recalculates the exact-formula checks over
\(K\in\{2,4,8,16,32,64,128,256\}\), using float64, adaptive one-dimensional quadrature (absolute and relative tolerances \(10^{-12}\)), and linear inversion of the piecewise-linear CDF. Tightening both tolerances to \(10^{-13}\) leaves every displayed value unchanged. The Euler product uses \(\log(1+z)\) and \(\exp(z)-1\) forms for stability. These calculations are independent of the separate trajectory/backward-adjoint integration check, which agreed with the exact solutions to approximately \(1.23\times10^{-10}\).

\begin{table}[htbp]
\centering
\caption{Controlled Euler validation from the exact formulas. Leading-order prediction discrepancy is the maximum of \(\varepsilon_{m,K}\) over uniform and the matching 64-bin adjoint allocation. Error reduction is \(R_{m,K}(\rho_{m,B})\). All entries except NFE are percentages.}
\label{tab:controlled-adjoint-validation}
\par\addvspace{\baselineskip}
\begin{tabular}{rrrrr}
\toprule
& \multicolumn{2}{c}{Leading-order discrepancy $\downarrow$}
& \multicolumn{2}{c}{Error reduction $\uparrow$} \\
NFE & $u_1$ & $u_2$ & $u_1$ & $u_2$ \\
\midrule
2 & 162.984 & 92.429 & 14.77 & 43.47 \\
4 & 32.638 & 23.505 & 20.05 & 49.10 \\
8 & 7.263 & 1.767 & 25.16 & 50.31 \\
16 & 1.116 & 2.204 & 26.07 & 49.84 \\
32 & 0.171 & 2.121 & 26.20 & 49.58 \\
64 & 0.237 & 1.418 & 26.18 & 49.33 \\
128 & 0.165 & 0.813 & 26.13 & 49.17 \\
256 & 0.095 & 0.436 & 26.10 & 49.07 \\
\bottomrule
\end{tabular}
\end{table}

The binned allocations reduce actual terminal-utility error for both utilities at every tested budget, including \(K=2,4\), although the leading-order predictor is inaccurate there. By contrast, the full discrete-adjoint identity has zero analytical remainder; direct evaluation agrees with the endpoint loss to floating-point precision. At NFE 256, the maximum leading-order prediction discrepancy falls to \(0.436\%\). Allocation benefit and asymptotic prediction accuracy are therefore separate checks.

\textbf{Interval-enclosed low-budget improvements.}
To verify strict improvement without relying on quadrature error heuristics, we enclose each of the 64 bin integrals by sums of integrand ranges on a dyadic mesh of \(65{,}536\) cells over \([0,1]\). Interval arithmetic at 35 decimal digits propagates these enclosures through the piecewise-linear CDF inverse and exact endpoint formulas. Outward-rounded percentage-reduction enclosures are
\[
\begin{aligned}
R_{1,2}(\rho_{1,B})&\in[14.736,14.802],&
R_{2,2}(\rho_{2,B})&\in[43.454,43.492],\\
R_{1,4}(\rho_{1,B})&\in[19.779,20.314],&
R_{2,4}(\rho_{2,B})&\in[48.999,49.207].
\end{aligned}
\]
These strictly positive numerical enclosures concern the specified analytical allocations, not statistical uncertainty or globally optimal grids. Source-amplitude cancellation makes them valid for every draw in the stated source distribution. For continuous allocation, the asymptotic reduction follows from the surrogate:
\[
\lim_{K\to\infty}R_{m,K}(\rho_m^\star)
=100\left[1-
\frac{\left(\int_0^1\sqrt{q_m(t)}\,\mathrm{d}t\right)^2}
{\int_0^1q_m(t)\,\mathrm{d}t}
\right],
\]
namely \(26.09\%\) for \(u_1\) and \(49.01\%\) for \(u_2\). The finite-bin surrogate excess, the leading-order prediction discrepancy, and the exact finite-budget allocation benefit are distinct quantities. This example validates their relationship for smooth, sign-consistent Euler defects.

\subsection{Prescribed Coordinates and Clock Non-Identifiability}
\label{app:coordinate-clocks}

Let \(z\in C^1([0,1])\) be a strictly monotone coordinate on the
finite inference interval, with
\(0<c_z\le |z'(t)|\le C_z<\infty\). Uniform spacing in \(z\)
induces the flow-time density
\begin{equation}
\label{eq:coordinate-clock-density}
\rho_z(t)
=
\frac{|z'(t)|}
{\int_0^1 |z'(a)|\,\mathrm{d}a},
\qquad
F_{\rho_z}(t)
=
\frac{|z(t)-z(0)|}{|z(1)-z(0)|}.
\end{equation}
Thus inverse-CDF placement under \(\rho_z\) is exactly uniform
placement in the normalized \(z\)-coordinate.

\begin{corollary}[Optimality condition for a prescribed coordinate]
\label{cor:coordinate-clock-optimality}
Under the assumptions of Theorem~\ref{thm:fermat-allocation}(ii), the coordinate-induced
clock \(\rho_z\) is the unique minimizer of the allocation surrogate in
Eq.~(\ref{eq:fermat-action-main}) if and only if, for some constant
\(C_\xi>0\),
\begin{equation}
\label{eq:coordinate-profile-matching}
\kappa_\xi(t)
=
C_\xi |z'(t)|^{p_s+1}
\qquad\text{for almost every }t.
\end{equation}
\end{corollary}

\begin{proof}
By Theorem~\ref{thm:fermat-allocation}, the unique unconstrained
minimizer satisfies
\(\rho_\xi^\star(t)\propto
\kappa_\xi(t)^{1/(p_s+1)}\).
Comparing this expression with
\(\rho_z(t)\propto |z'(t)|\) gives
Eq.~(\ref{eq:coordinate-profile-matching}), and the converse follows
by substitution.
\end{proof}

For a diffusion probability-flow ODE, \(z\) may be a noise-scale or
log-SNR coordinate inherited from the chosen forward corruption
process. Corollary~\ref{cor:coordinate-clock-optimality} characterizes when this reference clock minimizes the allocation surrogate: its rate must match the propagated task-cost profile. This condition does not establish true-utility optimality. For flow matching and rectified flow, path time is
also a chosen parameterization rather than a coordinate intrinsic to
the endpoint map: for any smooth increasing bijection
\(\vartheta:[0,1]\to[0,1]\),
\[
\widetilde{\vv}_\theta(\vx,\lambda;\vc)
=
\vartheta'(\lambda)
\vv_\theta(\vx,\vartheta(\lambda);\vc)
\]
induces the same exact endpoint transport, while uniform finite-step
grids in \(t\) and \(\lambda\) generally produce different numerical
endpoints. The endpoint map therefore does not determine a preferred inference
coordinate, even when training specifies a path parameterization.

\textbf{Scalar witness.}
Consider \(\dot x_t=2t\) with arbitrary \(x_0\), so
\(x_1=x_0+1\). For forward Euler and terminal utility \(u(x)=x\), the
effective profile is constant, \(\kappa_\xi(t)\equiv1\), and the surrogate
optimum is the uniform clock. Now take the monotone coordinate
\(z(t)=\tfrac32t-\tfrac12t^2\), which induces
\(\rho_z(t)=\tfrac32-t\). For \(p_s=1\),
\[
\frac{\gA_\xi(\rho_z)}{\gA_\xi(1)}
=
\int_0^1\frac{\mathrm{d}t}{\frac32-t}
=
\log 3
>
1.
\]
Thus even a smooth prescribed coordinate can be suboptimal for the surrogate.
At \(K=2\), uniform flow-time Euler gives
\(\widehat x_1=x_0+\tfrac12\), whereas uniform spacing in \(z\)
uses the interior node
\(a=(3-\sqrt5)/2\) and gives
\(\widehat x_1=x_0+2a(1-a)\approx x_0+0.472\), although the exact
endpoint is unchanged.

For any finite grid in this example, with \(h_k=\tau_{k+1}-\tau_k\), \(\widehat x_1=x_0+1-\sum_k h_k^2\). Since \(\sum_k h_k=1\), Cauchy--Schwarz gives \(\sum_k h_k^2\ge1/K\), with equality only for uniform widths. Thus smoothness alone cannot guarantee that a nonuniform allocation improves finite-budget utility.

\subsection{KL-regularized utility tilt}
\label{app:kl-tilt}
The whole-clock decision in Sec.~\ref{sec:prelim} is a one-step RL problem: \(\xi\) is the observed setting, \(\rho\) the action, and \(S_\xi(\rho)\) its expected terminal utility. Solver steps execute the chosen action rather than supply further policy decisions. Fitting this utility from fixed completed-solve evidence therefore requires neither a transition model nor bootstrapped value targets. The variational problem below optimizes a law over clock actions; Appx.~\ref{app:finite-buffer-tilt} relates it to the deterministic allocation policy.

\begin{theorem}[Gibbs variational characterization]
\label{thm:kl-tilt}
Fix \(\xi\), let \(q_0(\cdot\mid\xi)\) be a probability law on
\(\gR_{\mathrm f}\), assume \(S_\xi\) is measurable, and let
\(0<Z_\beta(\xi)<\infty\). If \(\pi_\beta^\star\) has finite expected utility and finite KL---as holds for bounded scores and finite candidate laws with finite scores---then Eq.~(\ref{eq:utility-tilted-law-main}) uniquely maximizes Eq.~(\ref{eq:kl-regularized-main}) over \(\pi\ll q_0\) for which both terms are finite.
\end{theorem}

\begin{proof}
Suppressing \(\xi\),
\[
\frac{\mathrm{d}\pi_\beta^\star}{\mathrm{d} q_0}(\rho)
=
\frac{e^{\beta S_\xi(\rho)}}{Z_\beta(\xi)}.
\]
Hence, for any admissible \(\pi\ll q_0\),
\[
\KL(\pi\|\pi_\beta^\star)
=
\KL(\pi\|q_0)
-
\beta\E_\pi[S_\xi]
+
\log Z_\beta(\xi).
\]
Rearranging gives
\[
\E_\pi[S_\xi]
-
\frac{1}{\beta}\KL(\pi\|q_0)
=
\frac{1}{\beta}\log Z_\beta(\xi)
-
\frac{1}{\beta}\KL(\pi\|\pi_\beta^\star),
\]
whose unique maximizer is \(\pi=\pi_\beta^\star\) almost everywhere.
\end{proof}

If \(\widetilde S_\xi(\rho)=c_1S_\xi(\rho)+c_0\) with \(c_1>0\), then the tilt built from \((\widetilde S_\xi,\beta)\) equals that built from \((S_\xi,c_1\beta)\): the offset cancels and the scale changes the effective temperature. A nonlinear monotone transformation need not admit this reduction and can therefore change the tilted law.

\subsection{Allocation-surrogate specialization}
\label{app:medium-to-tilt}
Suppose
\(S_\xi(\rho)=S_{\xi,0}-\gA_\xi(\rho)\), and define the support-accessible optimum
\[
\gA_{\xi,q_0}^\star
=
\operatorname*{ess\,inf}_{\rho\sim q_0(\cdot\mid\xi)}
\gA_\xi(\rho)<\infty.
\]
For \(\eta>0\), let
\[
\gN_{\xi,\eta}
=
\{\rho:\gA_\xi(\rho)\le\gA_{\xi,q_0}^\star+\eta\}.
\]
Then \(q_0(\gN_{\xi,\eta}\mid\xi)>0\) by the definition of essential infimum.

\begin{corollary}[Support-limited concentration]
\label{cor:action-concentration}
For \(0<\eta<\varepsilon\),
\begin{equation}
\label{eq:action-concentration-app}
\pi_\beta^\star\!\left(
\gA_\xi(\rho)>\gA_{\xi,q_0}^\star+\varepsilon
\mid\xi
\right)
\le
\frac{e^{-\beta(\varepsilon-\eta)}}{q_0(\gN_{\xi,\eta}\mid\xi)}.
\end{equation}
\end{corollary}

\begin{proof}
The clock-independent baseline cancels, so the tilted density is proportional to
\(e^{-\beta\gA_\xi(\rho)}\). On the event in Eq.~(\ref{eq:action-concentration-app}), the unnormalized mass is at most
\(e^{-\beta(\gA_{\xi,q_0}^\star+\varepsilon)}\). The normalizer is at least its contribution on \(\gN_{\xi,\eta}\), namely
\(q_0(\gN_{\xi,\eta}\mid\xi)e^{-\beta(\gA_{\xi,q_0}^\star+\eta)}\). Taking the ratio proves the bound.
\end{proof}

For fixed \(\xi\), increasing \(\beta\) concentrates only toward support-accessible near-minimizers, not optima outside that support. If the solver, profile, and base law are fixed across \(K\), the exponent depends on \(\beta K^{-p_s}\); keeping this product constant preserves the tilt. This does not prescribe a temperature rule for GICO's measured utilities.

\subsection{Sequential Doob \texorpdfstring{\(h\)}{h}-transform}
\label{app:sequential-doob}
We apply the classical Doob \(h\)-transform~\citep{doob1957conditional,chetrite2015nonequilibrium,leonard2014survey} to clock-construction paths, not feedback decisions along the ODE solve. Fix \(\xi\). Let an initial construction state \(\mathsf z_0\) and Markov transitions
\(Q_{\xi,k}(\mathrm{d}\chi_k\mid \mathsf z_k)\), with
\(\mathsf z_{k+1}=\mathsf T_k(\mathsf z_k,\chi_k)\), induce a path law \(Q_\xi\). The terminal state determines \(\rho(\mathsf z_L)\), and its pushforward under \(Q_\xi\) is \(q_0(\cdot\mid\xi)\). Set
\begin{equation}
\label{eq:h-function-main}
\Gamma_\xi(\mathsf z_L)
=
e^{\beta S_\xi(\rho(\mathsf z_L))},
\qquad
h_{\xi,k}(\mathsf z_k)
=
\E_{Q_\xi}[\Gamma_\xi(\mathsf z_L)\mid \mathsf z_k],
\end{equation}
and assume \(0<h_{\xi,k}(\mathsf z_k)<\infty\) on the relevant states.

\begin{theorem}[Doob realization of the terminal tilt]
\label{thm:sequential-doob}
The kernels
\begin{equation}
\label{eq:doob-transition-main}
Q_{\xi,k}^h(\mathrm{d}\chi_k\mid \mathsf z_k)
=
Q_{\xi,k}(\mathrm{d}\chi_k\mid \mathsf z_k)
\frac{h_{\xi,k+1}(\mathsf T_k(\mathsf z_k,\chi_k))}{h_{\xi,k}(\mathsf z_k)}
\end{equation}
are normalized Markov transitions. Their path law \(Q_\xi^h\) satisfies
\[
\frac{\mathrm{d} Q_\xi^h}{\mathrm{d} Q_\xi}
=
\frac{\Gamma_\xi(\mathsf z_L)}{h_{\xi,0}(\mathsf z_0)},
\qquad
h_{\xi,0}(\mathsf z_0)=Z_\beta(\xi),
\]
and its terminal clock marginal is exactly
\(\pi_\beta^\star(\cdot\mid\xi)\).
\end{theorem}

\begin{proof}
The tower property gives
\[
\int Q_{\xi,k}(\mathrm{d}\chi_k\mid \mathsf z_k)
 h_{\xi,k+1}(\mathsf T_k(\mathsf z_k,\chi_k))
=
h_{\xi,k}(\mathsf z_k),
\]
so each kernel is normalized. Along a completed path, the likelihood ratios telescope:
\[
\prod_{k=0}^{L-1}
\frac{h_{\xi,k+1}(\mathsf z_{k+1})}{h_{\xi,k}(\mathsf z_k)}
=
\frac{h_{\xi,L}(\mathsf z_L)}{h_{\xi,0}(\mathsf z_0)}
=
\frac{\Gamma_\xi(\mathsf z_L)}{h_{\xi,0}(\mathsf z_0)}.
\]
Since \(\mathsf z_0\) is fixed and the clock pushforward of \(Q_\xi\) is \(q_0(\cdot\mid\xi)\),
\[
h_{\xi,0}(\mathsf z_0)
=
\E_{Q_\xi}[e^{\beta S_\xi(\rho(\mathsf z_L))}]
=
Z_\beta(\xi).
\]
For every measurable clock set \(A\),
\[
Q_\xi^h(\rho(\mathsf z_L)\in A)
=
\frac{\int_A e^{\beta S_\xi(\rho)}q_0(\mathrm{d}\rho\mid\xi)}{Z_\beta(\xi)}
=
\pi_\beta^\star(A\mid\xi).
\]
\end{proof}

The potential uses expected utility \(S_\xi(\rho)\). If a completed evaluation \(Y\) remains random conditional on \(\rho\), tilting an augmented path by \(e^{\beta Y}\) instead induces
\[
\pi(\mathrm{d}\rho)
\propto
\E[e^{\beta Y}\mid\rho,\xi]q_0(\mathrm{d}\rho\mid\xi),
\]
which generally differs from
\(e^{\beta\E[Y\mid\rho,\xi]}q_0(\mathrm{d}\rho\mid\xi)\). The two coincide when \(Y\) is deterministic conditional on the completed clock and setting, but not in general.

\subsection{Finite-support tilt and centroid-anchored refinement}
\label{app:finite-buffer-tilt}
For the indexed candidate family \(\gC_\xi=(\rho_i)_{i=1}^{n_\xi}\), define
\[
q_{0,n_\xi}(\mathrm{d}\rho\mid\xi)
=
\sum_{i=1}^{n_\xi}w_i^0(\xi)\delta_{\rho_i}(\mathrm{d}\rho),
\qquad
w_i^0(\xi)>0,
\quad
\sum_i w_i^0(\xi)=1.
\]
This is a configured design law, not a behavior policy estimated from collection frequencies. Experiments use the fixed reference pool in Appx~\ref{app:clock-mapping-solver-semantics}; positive base weights are specified before utility evaluation and never updated from locked-test outcomes. Let
\(\Delta_{n_\xi}=\{\vw\in\R^{n_\xi}:w_i\ge0,\ \sum_i w_i=1\}\).
Treating the measured scores as fixed, specializing Theorem~\ref{thm:kl-tilt} to this support gives
\begin{equation}
\label{eq:finite-buffer-weights}
w_i^\star(\xi)
=
\frac{w_i^0(\xi)e^{\beta\widehat S_i(\xi)}}
{\sum_{j=1}^{n_\xi}w_j^0(\xi)e^{\beta\widehat S_j(\xi)}},
\end{equation}
which uniquely solves
\begin{equation}
\label{eq:finite-buffer-objective}
\max_{\vw\in\Delta_{n_\xi}}
\left\{
\sum_i w_i\widehat S_i(\xi)
-
\frac{1}{\beta}\sum_i w_i\log\frac{w_i}{w_i^0(\xi)}
\right\}.
\end{equation}
The surrogate-defined weights in Eq.~(\ref{eq:policy-candidate-weights-main}) replace \(\widehat S_i(\xi)\) by \(\bar r_\omega(\rho_i,\xi)\) and \(\beta\) by \(1/T_{\mathrm{tilt}}\). If
\(\bar r_\omega(\rho_i,\xi)=c_1\widehat S_i(\xi)+c_0\) exactly with \(c_1>0\), the effective inverse temperature is \(c_1/T_{\mathrm{tilt}}\), while \(c_0\) cancels. If the maximum surrogate score is unique, \(T_{\mathrm{tilt}}\downarrow0\) concentrates on that candidate; under ties, the base-weight proportions among maximizers are retained.

\begin{lemma}[Forward-KL centroid]
\label{lem:forward-kl-centroid}
Let \(\vp_i\in\Delta_B\), \(w_i\ge0\), \(\sum_i w_i=1\), and
\(\bar{\vp}=\sum_i w_i\vp_i\). Then, for every
\(\vp\in\Delta_B\), with the standard extended-value convention for KL,
\begin{equation}
\label{eq:kl-centroid-decomposition-app}
\sum_i w_i\KL(\vp_i\|\vp)
=
\sum_i w_i\KL(\vp_i\|\bar{\vp})
+
\KL(\bar{\vp}\|\vp).
\end{equation}
Consequently, \(\bar{\vp}\) is the unique minimizer of the weighted forward-KL objective.
\end{lemma}

\begin{proof}
Subtracting the first term on the right from the left gives
\[
\sum_{i,j} w_i p_{ij}\log\frac{\bar p_j}{p_j}
=
\sum_j\bar p_j\log\frac{\bar p_j}{p_j}
=
\KL(\bar{\vp}\|\vp).
\]
Nonnegativity of KL gives the result.
\end{proof}

Define \(p_j(\rho)=\int_{j/B}^{(j+1)/B}\rho(t)\,\mathrm{d}t\), \(j=0,\ldots,B-1\). Since the terminal clock marginal of \(Q_\xi^h\) is \(\pi_\beta^\star(\cdot\mid\xi)\), Lemma~\ref{lem:forward-kl-centroid} gives the population projection
\begin{equation}
\label{eq:population-doob-centroid-app}
\vp_\beta^{\mathrm{cent}}(\xi)
=
\argmin_{\vp\in\Delta_B}
\E_{\rho\sim\pi_\beta^\star(\cdot\mid\xi)}
\KL(\vp(\rho)\|\vp)
=
\E_{Q_\xi^h}[\vp(\rho(\mathsf z_L))].
\end{equation}
Eq.~(\ref{eq:policy-candidate-weights-main}) replaces the population law by the finite surrogate-induced tilt \(\widehat\pi_\omega(\cdot\mid\xi)\). Its centroid is one allocation action, not a distribution over clock actions. The weighted forward-KL fit is therefore an allocation projection, not whole-clock likelihood fitting. It supplies the anchor, not the optimizer of the score-augmented objective or a reconstruction of the Doob kernels. For the fixed-bin reconstruction, \(\rho_{\bar{\vp}}=\sum_i w_i\rho_{\vp_i}\), and pointwise convexity of \(u\mapsto u^{-p_s}\) gives
\begin{equation}
\label{eq:fermat-barycenter-app}
\gA_\xi(\rho_{\bar{\vp}})
\le
\sum_i w_i\gA_\xi(\rho_{\vp_i}).
\end{equation}
This Jensen bound compares the anchor's surrogate cost with the weighted mean reference cost. It neither proves improvement over the best candidate nor bounds the true terminal utility. The bound holds for the centroid of guarded references, but need not hold after policy refinement.

\textbf{KL-anchored refinement.}
Fix a cell with positive anchor \(\bar{\vp}=\bar{\vp}_\xi\), set \(\eta=\eta_{\mathrm{aux}}\ge0\), and write
\[
J_\eta(\vp)=\KL(\bar{\vp}\|\vp)-\eta C_\omega(\vp,\xi).
\]
This objective optimizes a clock action against a fitted utility model, penalizing displacement in allocation space. It is not the clock-law objective in Eq.~(\ref{eq:kl-regularized-main}). Any feasible \(\vp_\eta\) satisfying \(J_\eta(\vp_\eta)\le J_\eta(\bar{\vp})\) obeys
\begin{equation}
\label{eq:anchored-score-bound-app}
\KL(\bar{\vp}\|\vp_\eta)
\le\eta\{C_\omega(\vp_\eta,\xi)-C_\omega(\bar{\vp},\xi)\}
\le10\eta.
\end{equation}
The first inequality rearranges the objective comparison; the second uses the clip range. For \(\eta>0\), such a refinement cannot lower the clipped surrogate utility. At \(\eta=0\), the unique optimum is the anchor. Positive \(\eta\) allows departures, including densities outside the candidates' convex hull, but penalizes them according to forward KL.

The local direction is explicit. If \(C_\omega\) is twice continuously differentiable near \(\bar{\vp}\), the interior local minimizer continuous from \(\vp_0=\bar{\vp}\) satisfies, as \(\eta\downarrow0\),
\begin{equation}
\label{eq:anchored-natural-gradient-app}
\vp_\eta
=
\bar{\vp}+\eta\bigl[\operatorname{diag}(\bar{\vp})-\bar{\vp}\bar{\vp}^\top\bigr]\vg+O(\eta^2),
\qquad
\vg=\nabla_{\vp} C_\omega(\bar{\vp},\xi).
\end{equation}
Indeed, stationarity under \(\sum_jp_j=1\) gives
\(-\bar p_j/p_j-\eta\,\partial_j C_\omega+\lambda_{\mathrm{KKT}}=0\).
Expanding about \((\vp,\lambda_{\mathrm{KKT}})=(\bar{\vp},1)\) yields
\(p_j-\bar p_j=\eta \bar p_j(g_j-\bar{\vp}^\top\vg)+O(\eta^2)\).
This is the natural-gradient direction for the categorical Fisher metric \(g_{\bar{\vp}}(\vd,\vd)=\sum_jd_j^2/\bar p_j\) on the tangent space \(\sum_jd_j=0\). It increases predicted utility to first order by
\(\eta\{\sum_j \bar p_jg_j^2-(\sum_j \bar p_jg_j)^2\}\), a nonnegative weighted variance. It describes the per-cell objective's local solution, not the trajectory of AdamW or an exact projection of the full clock law.

\textbf{Conditional true-utility improvement at a fixed budget.}
The objective comparison can be transferred to true utility when calibration
error is controlled at the two compared allocations. Let
\(S(\vp)=S_\xi(\rho_{\vp})\) in the fixed utility units fitted by
\(\bar r_\omega\), and define
\[
\widetilde S_\omega(\vp)=\mu_\xi+\sigma_\xi C_\omega(\vp,\xi),
\qquad \sigma_\xi>0.
\]
The fixed \(\mu_\xi,\sigma_\xi\) are those in
Appx.~\ref{app:policy-implementation}. Thus \(\widetilde S_\omega\) is the
clipped refinement score mapped back to these utility units, not the unclipped
surrogate prediction.

\begin{proposition}[Calibrated finite-budget refinement]
\label{prop:calibrated-refinement}
Fix \(\eta>0\) and a feasible \(\vp\) satisfying
\(J_\eta(\vp)\le J_\eta(\bar\vp)+\delta_{\mathrm{opt}}\), where
\(\delta_{\mathrm{opt}}\ge0\). If
\(\lvert\widetilde S_\omega(\vp)-S(\vp)\rvert\le\epsilon_\vp\) and
\(\lvert\widetilde S_\omega(\bar\vp)-S(\bar\vp)\rvert\le\epsilon_{\bar\vp}\),
then
\begin{equation}
\label{eq:calibrated-refinement-app}
S(\vp)-S(\bar\vp)
\ge\frac{\sigma_\xi}{\eta}
\left[\KL(\bar\vp\|\vp)-\delta_{\mathrm{opt}}\right]
-\epsilon_\vp-\epsilon_{\bar\vp}.
\end{equation}
A strictly positive lower bound certifies improvement over the anchor, without
an NFE asymptotic or a differentiable terminal scorer.
\end{proposition}
\begin{proof}
The objective comparison gives
\(\eta\{C_\omega(\vp,\xi)-C_\omega(\bar\vp,\xi)\}
\ge\KL(\bar\vp\|\vp)-\delta_{\mathrm{opt}}\).
Multiplication by \(\sigma_\xi/\eta\) and subtraction of the two calibration
error bounds prove the claim.
\end{proof}

The errors include clipping bias and must hold at the anchor and refined action,
not just at the reference clocks. This comparison is with the anchor, not
necessarily with uniform. A shared fitted policy need not satisfy the per-setting
objective comparison, and allocation KL neither enforces logged-action support
nor establishes these accuracy bounds. Clipping, delayed refinement, and
selection by held-out anchor KL and frozen-surrogate utility limit the
optimization incentive (Appx.~\ref{app:training-settings}); they do not supply the
calibration certificate required by Proposition~\ref{prop:calibrated-refinement}.

\subsection{Stochastic clock policies and causal distillation}
\label{app:causal-doob-distillation}
Unlike the deterministic allocation policy, this extension fits a law over whole-clock constructions. Its autoregressive coordinates are sampled before integration, not from intermediate solver states. The population likelihood anchor follows Theorem~\ref{thm:sequential-doob}. Let \(\boldsymbol{\chi}=(\chi_0,\ldots,\chi_{L-1})\) denote a complete construction path and factor
\begin{equation}
\label{eq:causal-policy-law-app}
P_\psi(\mathrm{d}\boldsymbol{\chi}\mid\xi)
=
\prod_{k=0}^{L-1}
P_{\psi,k}(\mathrm{d}\chi_k\mid \mathsf z_k,\xi).
\end{equation}
Assume these kernels admit conditional densities \(p_{\psi,k}\) with respect to the same reference measures as the base kernels. From Theorem~\ref{thm:sequential-doob},
\[
W_\xi(\boldsymbol{\chi})
:=
\frac{e^{\beta S_\xi(\rho(\mathsf z_L))}}{Z_\beta(\xi)}
=
\frac{\mathrm{d}Q_\xi^h}{\mathrm{d}Q_\xi}(\boldsymbol{\chi}).
\]
The likelihood-only population objective
\begin{equation}
\label{eq:causal-policy-objective-app}
\gL_{\mathrm{causal}}(\psi)
=
-\E_\xi\E_{\boldsymbol{\chi}\sim Q_\xi}
\left[
W_\xi(\boldsymbol{\chi})
\sum_{k=0}^{L-1}
\log p_{\psi,k}(\chi_k\mid \mathsf z_k,\xi)
\right]
\end{equation}
differs from \(\E_\xi\KL(Q_\xi^h\|P_\psi(\cdot\mid\xi))\) only by a \(\psi\)-independent term whenever the quantities are finite. Hence an expressive optimum recovers the Doob-transformed conditionals on \(Q_\xi^h\)-supported states without explicitly regressing the \(h_{\xi,k}\)-functions.

For the empirical implementation, encode each guarded reference density as a standardized log-ratio vector \(\vz_i\in\mathbb R^L\), with \(L=B-1=63\), using Appx~\ref{app:causal-decoder}. With fixed surrogate weights from Eq.~(\ref{eq:policy-candidate-weights-main}), define the smoothed anchor distribution
\[
\widehat Q_{\xi,\epsilon}
=\sum_{i=1}^{n_\xi}\bar w_i(\xi)
\mathcal N(\vz_i,\epsilon^2\mI_L),\qquad \epsilon=0.1.
\]
Each continuous coordinate \(\chi_k=z_k\) is conditioned on the prefix \(\boldsymbol\chi_{<k}\); \(\vp(\boldsymbol\chi)\) denotes the decoded, guarded masses. With Gaussian conditional densities relative to Lebesgue measure, the implemented objective is
\begin{equation}
\label{eq:finite-causal-policy-objective-app}
\begin{aligned}
\widehat{\gL}_{\mathrm{causal}}(\psi)
&=-\E_\xi\E_{\boldsymbol\chi\sim\widehat Q_{\xi,\epsilon}}
\sum_{k=0}^{L-1}\log p_{\psi,k}(\chi_k\mid\boldsymbol\chi_{<k},\xi),\\
\gL_{\mathrm{sto}}(\psi)
&=L^{-1}\widehat{\gL}_{\mathrm{causal}}(\psi)
-\eta_{\mathrm{aux}}\E_\xi\E_{\boldsymbol\chi\sim P_\psi(\cdot\mid\xi)}
C_\omega(\vp(\boldsymbol\chi),\xi).
\end{aligned}
\end{equation}
The first term equals \(L^{-1}\E_\xi\KL(\widehat Q_{\xi,\epsilon}\|P_\psi)\) plus a parameter-independent term when finite. Smoothing supplies a continuous empirical target: an atomic reference law would not have finite forward KL to this continuous policy. This target is not the population Doob law \(Q_\xi^h\); finite evidence, surrogate approximation, smoothing, and the Gaussian conditional family do not guarantee recovery of that law. Auxiliary refinement uses fresh reparameterized clock samples scored only by the frozen surrogate (Appx~\ref{app:policy-implementation}). These are model-based proposals, not newly scored generator rollouts; fitting remains offline and does not guarantee true-utility gains.

A clock law and its mean density need not yield the same numerical outputs: both inverse-CDF placement and finite-step integration are nonlinear. Expected per-clock utility is linear in the clock law and bounded by its support supremum. A nonlinear metric of the mixed endpoint distribution need not obey this ordering. Therefore, expected per-clock utility and quality measured after pooling outputs from different clocks are distinct.

\section{Implementation}
\label{app:implementation}
This appendix specifies clock construction and the implemented objectives. Architecture and fitting are in Appx~\ref{app:hyperparameters}; data and evaluation are in Appx~\ref{app:datasets}.

\subsection{Finite density representation and decoding}
\label{app:density-representation}
Use \(B=64\) uniform bins with edges \(e_j=j/B\). Raw masses \(\va\in\Delta_B\) are mapped to positive masses by
\[
G_\delta(\va)=(1-\delta)\va+\delta\mathbf{1}/B,
\qquad \delta=10^{-8},\qquad \vp=G_\delta(\va).
\]
Surrogate log-mass features, density KL, and deployed CDFs use \(\vp\), whose density is
\begin{equation}
\label{eq:piecewise-density-app}
\rho_{\vp}(t)=\frac{p_j}{e_{j+1}-e_j},\qquad t\in[e_j,e_{j+1}).
\end{equation}
The affine map \(G_\delta\) commutes with weighted averaging, so the reference centroid and deployed densities use the same representation.

For a reference grid \(0=\tau_0<\cdots<\tau_K=1\), assigning equal clock mass to each interval gives
\begin{equation}
\label{eq:grid-to-mass-app}
a_j=\sum_{k=0}^{K-1}
\frac{|[e_j,e_{j+1})\cap[\tau_k,\tau_{k+1})|}
{K(\tau_{k+1}-\tau_k)}.
\end{equation}
The float64 CDF is inverted by linear interpolation at \(k/K\), with endpoints pinned to zero and one. The generic decoder repairs a non-increasing node by a \(10^{-8}\) increment, capped at one, then validates the grid; deployment also requires strict ordering in float32. Masses must be finite, nonnegative, and normalized.

Reference utilities are measured on the encoded-and-decoded grids, which can differ from the source grids. Each saved observation records the raw masses and exact executed nodes, together with its context, solver, realized NFE, and frozen backbone.

\subsection{Reference-clock mapping and solver/NFE semantics}
\label{app:clock-mapping-solver-semantics}
The pool contains 25 named clocks: uniform; native-coordinate and log-\(\sigma\) AYS, GITS, and OTS; Late-\(p\) for \(p\in\{1.5,2,3,4,8\}\); FlowTS with exponent \(0.03\); and the reversals of the 12 nonuniform clocks. Identical realized densities are merged before weighting, with a uniform prior over distinct densities.

For a descending native coordinate \(z_0>\cdots>z_J\), transfer to normalized flow time uses
\[
t_j=\frac{z_0-z_j}{z_0-z_J}.
\]
AYS uses the listed SD1.5 timesteps or log-\(\sigma\) nodes; its terminal positive \(\sigma\) is reconstructed from the pinned SD1.5 scaled-linear beta schedule. GITS uses the published CIFAR-10 schedule exposed by the official implementation~\citep{chen2024trajectory},
\[
\boldsymbol\sigma=(80,\,10.9836,\,3.8811,\,1.5840,\,0.5666,\,0.1698,\,0.0020).
\]
AYS and GITS are linearly interpolated over normalized source-node index, not directly over \(\sigma\) or time. OTS grids are computed once with the official step-optimization routine~\citep{xue2024accelerating}, using the continuous linear-VP schedule and uniform-time initialization at a fixed source revision. They are stored for macro-step counts
\(K\in\{2,3,4,5,6,7,8,10,12,14,16,20\}\). OTS is evaluated only at these stored counts.

For \(\lambda_j=j/K\), the analytic reference grids and the reversal of a base grid \(\{\tau_j\}_{j=0}^K\) are
\[
\tau_j^{\mathrm{late}\text{-}p}=1-(1-\lambda_j)^p,
\qquad
\tau_j^{\mathrm{FlowTS}}=\lambda_j^{q_{\mathrm F}},\quad q_{\mathrm F}=0.03,
\qquad
\tau_j^{\mathrm{rev}}=1-\tau_{K-j}.
\]
Late-\(p\) gives polynomial late allocation. The FlowTS-inspired power clock follows \(t\)-power sampling~\citep{hu2024flowts}, with \(q_{\mathrm F}=0.03\) chosen for this benchmark. Before the uniform mixture, their continuum densities on \((0,1)\) are
\[
\rho_{\mathrm{late}\text{-}p}(t)=\frac{1}{p}(1-t)^{1/p-1},
\qquad
\rho_{\mathrm{FlowTS}}(t)=\frac{1}{q_{\mathrm F}}t^{1/q_{\mathrm F}-1}.
\]
Reference grids use Eq.~(\ref{eq:grid-to-mass-app}), subject to the representation check in Appx~\ref{app:density-representation}.

\begin{table}[!htbp]
\centering
\caption{Solver and NFE semantics. In the paper, \(b\) is the realized number of frozen-field evaluations and \(K_s(b)\) is the macro-step count.}
\label{tab:solver-nfe-semantics}

\setlength{\tabcolsep}{4pt}
\begin{tabular}{@{}L{0.21\linewidth}L{0.18\linewidth}L{0.19\linewidth}L{0.34\linewidth}@{}}
\toprule
Solver & \(K_s(b)\) & Evaluations per macro-step & Startup / fixed rule \\
\midrule
Euler & \(b\) & 1 & Forward Euler. \\
Heun & \(b/2\), even \(b\) & 2 & Predictor--corrector. \\
Midpoint RK2 & \(b/2\), even \(b\) & 2 & Explicit midpoint. \\
Variable-step AB2 & \(b\) & 1 & First step Euler; subsequent two-step velocity update below. \\
\bottomrule
\end{tabular}
\end{table}

Reported NFE is the field-evaluation count \(b\); \(K_s(b)\) is recorded separately. For variable-step Adams--Bashforth two-step (AB2), \(k\ge1\),
\[
\widehat{\vx}_{\tau_{k+1}^\rho}^\rho
=
\widehat{\vx}_{\tau_k^\rho}^\rho+\Delta t_k^\rho
\left[
\left(1+\frac{r_k^\rho}{2}\right)\vv_k^\rho
-
\frac{r_k^\rho}{2}\vv_{k-1}^\rho
\right],
\qquad
r_k^\rho=\frac{\Delta t_k^\rho}{\Delta t_{k-1}^\rho},
\qquad
\vv_k^\rho:=\vv_\theta(\widehat{\vx}_{\tau_k^\rho}^\rho,\tau_k^\rho;\vc).
\]
Euler startup and one reused velocity per subsequent step give \(b=K\). COCO solvers and the frozen two-grid B\'{e}zierFlow composition are specified in Appx~\ref{app:t2i-protocol} and \ref{app:bezier-composition}.

\subsection{Matched cells and surrogate objective}
\label{app:surrogate-implementation}
A comparison group fixes context, backbone, solver, NFE, and measurement protocol. Collected candidates are paired with uniform using the same generation seeds, ensemble size, and reference data. The saved measurements remain fixed during learning. Repeats are averaged before nonlinear reward construction; batch metrics such as KID use complete feature blocks. Appx~\ref{app:rows-settings-candidates} defines the calibrated utility components.

The surrogate predicts this utility vector. Within group \(\xi\), let \(\mathcal P_\xi\) contain measured reference pairs with distinct scalar utilities and set \(\varsigma_{ij}=\operatorname{sign}(\widehat S_i-\widehat S_j)\). Ranking uses
\[
\gL_{\mathrm{rank}}=
\E_\xi\!\left[
\frac{1}{|\mathcal P_\xi|}\sum_{(i,j)\in\mathcal P_\xi}
\operatorname{softplus}\!\left(-\frac{\varsigma_{ij}\{\bar r_\omega(\rho_i,\xi)-\bar r_\omega(\rho_j,\xi)\}}{T_{\mathrm{rank}}}\right)
\right].
\]
An empty pair set contributes zero. Component-weighted Huber regression~\citep{huber1964robust} is averaged over measured references within each group; groups receive equal weight in both losses. Loss constants are in Tab.~\ref{tab:training-hyperparameters}.

\subsection{Policy anchors and refinement}
\label{app:policy-implementation}
The frozen surrogate scores the complete distinct reference pool at each context/setting, including unmeasured combinations. These predictions add no observed utilities. Eq.~(\ref{eq:policy-candidate-weights-main}) gives the weights and density centroid. For this fixed allocation target, cross entropy and forward KL have identical gradients:
\begin{equation}
\label{eq:policy-ce-app}
\gL_{\mathrm{CE}}=-\E_\xi\sum_j\bar p_{\xi,j}\log p_{\psi,j}(\xi)
=\E_\xi\KL(\bar\vp_\xi\|\vp_\psi(\xi))+\E_\xi H(\bar\vp_\xi).
\end{equation}
The stochastic anchor is the Gaussian-smoothed reference mixture in Appx~\ref{app:causal-doob-distillation}; it is fitted by continuous conditional likelihood. Both policies refine against the same frozen surrogate score:
\begin{equation}
\label{eq:policy-score-aux-app}
C_\omega(\vp,\xi)=\operatorname{clip}\!\left(
\frac{\bar r_\omega(\rho_{\vp},\xi)-\mu_\xi}{\sigma_\xi},-5,5\right).
\end{equation}
Here \(\mu_\xi\) and \(\sigma_\xi\) are the mean and population SD of surrogate predictions over the distinct references in that cell, frozen when targets are built; an SD below \(10^{-6}\) is replaced by one. This clipping and standardization apply only to auxiliary refinement, not to the reward labels or mixture weights. Deterministic refinement optimizes the predicted allocation; stochastic refinement averages predicted utility over reparameterized clock draws. In both cases gradients pass through density inputs to the fixed surrogate, not through completed solves. Appx~\ref{app:training-settings} specifies the coefficient schedule and sampling counts.
\subsection{Causal decoding and deployment}
\label{app:causal-decoder}
For guarded masses \(\vp\), encode the first \(L=B-1=63\) log ratios relative to the last bin as
\[
z_j=\frac{\log(p_j/p_{B-1})-\mu^{\mathrm z}_j}{\sigma^{\mathrm z}_j},\qquad j=0,\ldots,B-2.
\]
The coordinate means \(\mu^{\mathrm z}_j\) and population SDs \(\sigma^{\mathrm z}_j\) are fitted on distinct surrogate-training reference densities and then frozen; SDs below \(10^{-6}\) are replaced by one. The causal Transformer factorizes a continuous law into Gaussian conditionals
\[
p_\psi(\vz\mid\xi)=\prod_{j=0}^{L-1}
\mathcal N\!\left(z_j;\mu_{\psi,j}(\vz_{<j},\xi),
\sigma_{\psi,j}^2(\vz_{<j},\xi)\right),
\quad \sigma_{\psi,j}=0.05+1.95\operatorname{sigmoid}(h_{\psi,j}).
\]
Decode by softmax of \((\mu^{\mathrm z}_j+\sigma^{\mathrm z}_jz_j)_{j<B-1}\) concatenated with a zero, followed by \(G_\delta\). The uniform mixture is part of the deployed map, so encoding and decoding need not be exact inverses. Appx~\ref{app:causal-doob-distillation} defines the smoothed likelihood target.

A separate, replayable clock RNG supplies the 63 Gaussian innovations. One clock is sampled per generated image or trajectory before integration, independently of generation noise. Molecular policies condition on the initial observed history and reuse each member's clock throughout its rollout. Deployment performs no surrogate scoring, rejection, or reward-based clock selection.

\subsection{Method scope, supervision, and deployment}
\label{app:method-comparison}
Tab.~\ref{tab:method-comparison} summarizes published formulations and the clock-PG and GICO-TF variants evaluated here. Task-specific baseline adaptations are in Appx~\ref{app:t2i-baselines} and \ref{app:t2i-js}.

\begin{table}[H]
\centering
\caption{Sampling methods: optimized objects, fitting criteria, supervision, and deployment.}
\label{tab:method-comparison}

\setlength{\tabcolsep}{3pt}
\renewcommand{\arraystretch}{1.12}
\begin{tabular}{@{}L{0.14\linewidth}L{0.18\linewidth}L{0.25\linewidth}L{0.21\linewidth}L{0.15\linewidth}@{}}
\toprule
Method & Optimized object & Fitting / allocation criterion & Supervision & Deployment \\
\midrule
B\'{e}zierFlow
& Continuous B\'ezier scheduler and evaluation times
& Teacher-output matching; LPIPS for images
& Accurate solves of the same frozen field; LPIPS features
& Learned trajectory transform \\
\addlinespace
SharpEuler
& Euler density and grid
& Acceleration-based power-law density; square-root special case
& Field velocity differences along calibration trajectories
& Fixed grid after offline calibration \\
\addlinespace
LD3
& Step and decoupled evaluation times
& Soft teacher forcing; bounded training-noise adjustment; LPIPS for images
& High-accuracy generated targets; perceptual features
& Learned grid with ordinary generation noise \\
\addlinespace
JS-REINFORCE
& Prompt/noise-conditioned joint schedule
& Terminal reward via REINFORCE with a James--Stein baseline
& Scored generator rollouts
& Whole schedule constructed before integration \\
\addlinespace
Clock PG (this study)
& Conditional whole-clock policy
& PPO-style terminal-reward objective with KL and entropy terms
& Scored generator rollouts
& Whole clock selected before integration \\
\addlinespace
GICO-det. / GICO-stoch.
& Conditional density or whole-clock law
& Centroid KL or smoothed likelihood, plus predicted-utility refinement
& Saved utilities (offline); feature/scorer models as required by the utility
& Predict or causally sample a clock \\
\addlinespace
GICO-TF
& GICO clock allocation
& GICO objective with LPIPS target-fidelity utility
& Generated targets and LPIPS features
& Deploy the fitted clock \\
\bottomrule
\end{tabular}
\end{table}

Teacher-output matching supplies generated targets; GICO's utility surrogate predicts measured terminal improvements. GICO-TF introduces LPIPS target fidelity (Appx~\ref{app:teacher-fidelity-comparison}). Related methods retain distinct freedoms: S4S also learns solver coefficients, while RaSS and TPDM adapt to intermediate states rather than constructing an entire clock before integration~\citep{frankel2025s4s,ding2025rass,ye2025schedule}.

\section{Architectures and Training}
\label{app:hyperparameters}
Each task/backbone has separately fitted weights using the shared architecture below. The offline protocol fixes collected evidence before fitting: surrogate selection uses saved utilities, and policy selection uses frozen-surrogate predictions. Neither fitting nor checkpoint selection calls a generator or terminal scorer.

\subsection{Model architectures}
\label{app:model-architectures}
\begin{table}[H]
\centering
\caption{Shared GICO architecture.}
\label{tab:model-architecture}

\renewcommand{\arraystretch}{1.02}
\small
\begin{tabular}{@{}L{0.24\linewidth}L{0.70\linewidth}@{}}
\toprule
Component & Specification \\
\midrule
Shared blocks & Width 128; two pre-normalized Transformer layers; four attention heads; feed-forward width 256 with SiLU. RoPE at fixed bin centers and additive MLP conditioning~\citep{vaswani2017attention,su2024roformer}. \\
Utility surrogate & Tokens contain guarded log masses, bin centers, and bin widths. Unmasked bin attention and mean pooling predict the utility-component vector. \\
Deterministic policy & Bin-center/width query tokens and unmasked attention predict 64 logits; softmax followed by the common guard gives the deployed masses. \\
Causal policy & Shifted continuous log-ratio inputs and causal attention with RoPE predict 63 Gaussian conditionals (Appx~\ref{app:causal-decoder}). \\
\bottomrule
\end{tabular}
\end{table}

\begin{table}[H]
\centering
\caption{Native conditioning and task-specific fitting settings.}
\label{tab:gico-domain-exceptions}

\renewcommand{\arraystretch}{1.02}
\setlength{\tabcolsep}{3pt}
\small
\begin{tabular}{@{}L{0.24\linewidth}L{0.43\linewidth}cc@{}}
\toprule
Domain & Native context & Dropout & Final \(\eta_{\rm aux}\) \\
\midrule
Temporal / 3D & Pooled frozen history summary & 0.01 & 0.01 \\
Primary images & ImageNet class embedding; CIFAR zero vector & 0 & 0.01 \\
GICO-TF / frozen B\'{e}zierFlow & CIFAR global context & 0 & 0.01 \\
SANA / SD1.5 & Pooled frozen text embedding or global zero vector & 0.01 & 0.05 \\
\bottomrule
\end{tabular}
\end{table}

\subsection{Optimization and checkpoint selection}
\label{app:training-settings}
\begin{table}[H]
\centering
\caption{Common optimizer settings. Task-specific dropout and score coefficients are in Tab.~\ref{tab:gico-domain-exceptions}.}
\label{tab:training-hyperparameters}

\renewcommand{\arraystretch}{1.02}
\small
\begin{tabular}{@{}L{0.34\linewidth}L{0.60\linewidth}@{}}
\toprule
Setting & Value \\
\midrule
Optimizer & AdamW~\citep{loshchilov2019adamw}; learning rate \(10^{-3}\), weight decay \(10^{-4}\), gradient-norm clip 1. \\
Surrogate / policy updates & 2,000 each; up to 64 distinct surrogate groups / 512 policy context--settings per update; microbatches of 8. \\
Surrogate loss constants & Rank temperature 0.5; exact ties omitted; Huber threshold 1 and regression weight 1.0. \\
Temperature candidates & \(T_{\rm raw}\in\{0.05,0.1,0.5\}\), selected jointly with the surrogate checkpoint. \\
Auxiliary schedule & Zero for the first 60\% of policy updates, then a linear ramp to the final coefficient. \\
Stochastic training estimates & 32 smoothed anchor draws per context for likelihood; 4 fresh policy paths per context for auxiliary refinement. \\
Selection cadence & Surrogate / deterministic / stochastic: every 20 / 10 / 100 updates, respectively, and the final update. \\
\bottomrule
\end{tabular}
\end{table}

\textbf{Surrogate and temperature selection.}
Hold out 20\% of distinct nonuniform densities, rounding up, grouping equivalent aliases, and retaining uniform as the anchor. The collection fixes these identities and the context split. Surrogate fitting and calibration exclude both holdouts. For each measured group, let \(U_i=s_{\mathrm{cal}}\widehat S_i\) denote utility before scalar normalization and compute
\[
w_i(T_{\mathrm{raw}})=\operatorname{softmax}_i\!\left(s_{\mathrm{cal}}\bar r_\omega(\rho_i,\xi)/T_{\mathrm{raw}}\right),
\qquad
\operatorname{Regret}_\xi(T_{\mathrm{raw}})=\max_{i\in\mathcal O_\xi}U_i-
\sum_{i\in\mathcal O_\xi}w_i(T_{\mathrm{raw}})U_i,
\]
where \(\mathcal O_\xi\) contains the group's distinct measured references. Selection minimizes the equally weighted mean of context-holdout and density-holdout regrets. The latter uses held-out densities on fitting contexts with their paired uniform anchors. Ties prefer \(T_{\mathrm{raw}}=0.05\), then the earlier checkpoint, then the smaller temperature. Thus \(T_{\mathrm{tilt}}=T_{\mathrm{raw}}/s_{\mathrm{cal}}\) in Eq.~(\ref{eq:policy-candidate-weights-main}). The selected surrogate is frozen for both policies.

\textbf{Policy selection.}
Both policies use the context holdout and source NFEs only. Let \(D_j\) and \(V_j\) be the held-out anchor KL and calibrated surrogate utility of checkpoint \(j\). After the training horizon, retain checkpoints with positive auxiliary coefficient and
\[
D_j\le(1+\gamma)\min_{k:\,\eta_{\mathrm{aux}}^{(k)}>0}D_k,
\qquad
\gamma=0.15\ \text{(deterministic)},\quad
\gamma=0.20\ \text{(stochastic)}.
\]
Among them, maximize \(V_j\), preferring earlier exact ties. Deterministic selection uses \(\KL(\bar\vp_\xi\|\vp_{\psi^{(j)}}(\xi))\) and \(s_{\mathrm{cal}}\bar r_\omega(\rho_{\vp_{\psi^{(j)}}(\xi)},\xi)\), reusing one predicted density per group. Utilities and divergences are averaged equally across settings and contexts (classes for ImageNet); auxiliary clipping and standardization are not used for selection.

Stochastic selection uses the full smoothed reference law \(\widehat Q_{\xi,\epsilon}\) from Appx~\ref{app:causal-doob-distillation}. With 32 fixed draws per positive-weight reference component, its KL estimate is
\[
\widehat D_\xi^{(j)}=\sum_i\bar w_i\frac1{32}\sum_{r=1}^{32}
\bigl[\ell_{ir}^{(j)}+e^{-\ell_{ir}^{(j)}}-1\bigr],
\qquad
\ell_{ir}^{(j)}=\log\widehat q_{\xi,\epsilon}(\vz_{ir})-
\log p_{\psi^{(j)}}(\vz_{ir}\mid\xi).
\]
Both log densities are joint over all 63 coordinates; \(\widehat q_{\xi,\epsilon}\) is the complete mixture. The estimator is nonnegative samplewise and differs from the coordinate-averaged training NLL. Expected calibrated surrogate utility uses four fixed policy draws per group. Target perturbations and policy draws have separate RNG streams, fixed across checkpoints and independent of training and generation noise.

\subsection{Continuous NFE conditioning and exclusion}
\label{app:nfe-handling}
Conditioning concatenates the frozen native context, one-hot solver identity, and \(\log(1+b)\), \(\log(1+K_s(b))\). Context statistics use eligible surrogate-fitting rows; budget statistics use distinct fitting solver/NFE settings. Both are standardized once, replacing population SDs below \(10^{-6}\) by one. Global variants zero the standardized context without changing its width or solver/budget inputs. Initial generation noise is never a GICO input.

Held-out NFEs enter neither fitting, normalization, nor checkpoint selection. Deployment changes the continuous budget inputs and decoded node count while keeping networks and normalizers frozen. Tab.~\ref{tab:protocol-hyperparameters} lists the NFE splits; COCO transfer is in Appx~\ref{app:t2i-transfer}.

\section{Datasets and Evaluation}
\label{app:datasets}
This appendix specifies collection, utility calibration, and evaluation. COCO-specific settings and GICO-TF target preparation are in Appx~\ref{app:t2i-protocol} and \ref{app:teacher-fidelity-comparison}.

\subsection{Datasets and collection evidence}
\label{app:data-calibration}
For each temporal or molecular backbone, collection samples 256 contexts per NFE, shared across fitting NFEs and split into 204 fitting and 52 held-out contexts. One reference density is assigned to each context: ten contexts per named clock, with six seeded random extras. Each assignment has two generation repeats and a paired uniform anchor; ensemble sizes are in Tab.~\ref{tab:policy-supervision-use}. Molecular trajectories span 16 rollout steps. Repeats and anchors stay in one split, with disjoint physical seeds for ensemble members. The five frozen-field checkpoints give 1,280 context--checkpoint instances; Fig.~\ref{fig:contextwise-summary} separately varies the available evidence.

Low-resolution images use official RF++ and EDM-VE checkpoints~\citep{lee2024improving,karras2022edm}. EDM-VE\(\to\)RF denotes the frozen EDM field with the RF++-compatible time/velocity adapter. ImageNet-64 uses ILSVRC2012 center crops resized to \(64\times64\) by the EDM preparation pipeline, rather than the box-resized Downsampled ImageNet variant~\citep{chrabaszcz2017downsampled}.

\begin{table}[H]
\centering
\caption{Available data and collection per NFE. Image totals include both generation repeats.}
\label{tab:policy-supervision-use}

\renewcommand{\arraystretch}{1.02}
\small
\begin{tabular}{@{}L{0.26\linewidth}rL{0.47\linewidth}@{}}
\toprule
Dataset & Available units & Collection evidence \\
\midrule
Solar-energy-10m & 6,648,473 contexts & \multirow{3}{=}{256 contexts; five trajectories per repeat.} \\
Traffic-hourly & 14,399,710 contexts & \\
Weather-daily & 42,402,910 contexts & \\
\midrule
Molecule set 1 & 53,343 contexts & \multirow{3}{=}{256 contexts; 16 trajectories per repeat.} \\
Molecule set 2 & 117,285 contexts & \\
Molecule set 3 & 54,692 contexts & \\
\midrule
CIFAR-10, \(32\times32\) & 50,000 images & 10,000 images including uniform: 400 per density, split 8,000/2,000 over noise/reference panels. \\
ImageNet-64, \(64\times64\) & 1,281,167 images & 1,000 classes, 40 per density; 64 candidate images per class plus paired uniform; 800/200 class split. \\
\bottomrule
\end{tabular}
\end{table}

CIFAR-10 uses one zero context, with disjoint generation-noise and real-reference panels for fitting and validation. ImageNet assigns each class to one density; the 40 uniform-assigned classes reuse their outputs as anchors, giving \((1000+960)\times64=125{,}440\) images per NFE. Two repeats divide, rather than double, these image allowances. KID uses complete paired feature blocks, with class-matched blocks for ImageNet. Contextual collection counts \(2M(2C-C_0)\) trajectories for \(C\) contexts, \(C_0\) uniform assignments, and \(M\) ensemble members. The collection manifest fixes assignments, splits, seeds, exact grids, and completed-solve counts before fitting.

\begin{table}[H]
\centering
\caption{Statistics of the three continuous 3D molecule partitions. Order counts follow triangulene orders $2/3/4/5$; total frames count all XYZ frames; coordinate dimensionality is $3A$ for $A$ atoms.}
\label{tab:molecule_dataset_statistics}

\setlength{\tabcolsep}{3.2pt}
\renewcommand{\arraystretch}{1.02}
\small
\begin{tabular}{@{}lrrrrrr@{}}
\toprule
Dataset & \# strata & \# formulas & \shortstack{Order counts\\$2/3/4/5$} & \shortstack{Dynamic/\\direct} & \shortstack{Total\\frames} & \# families \\
\midrule
Set 1 & 43 & 37 & 13/11/7/12 & 41/2 & 81{,}474 & 17 \\
Set 2 & 43 & 33 & 7/11/13/12 & 42/1 & 176{,}278 & 16 \\
Set 3 & 42 & 35 & 12/10/12/8 & 42/0 & 83{,}243 & 17 \\
All & 128 & 72 & 32/32/32/32 & 125/3 & 340{,}995 & 18 \\
\bottomrule
\end{tabular}
\par\medskip
\begin{tabular}{@{}lrrr@{}}
\toprule
Dataset & \shortstack{Atoms\\mean $\pm$ std.} & \shortstack{Atoms median\\{}[min, max]} & \shortstack{Coord. dim.\\{}[min, max]} \\
\midrule
Set 1 & $93.8 \pm 34.0$ & 86 [44, 156] & [132, 468] \\
Set 2 & $101.5 \pm 31.4$ & 102 [46, 150] & [138, 450] \\
Set 3 & $93.6 \pm 30.4$ & 92 [48, 156] & [144, 468] \\
All & $96.3 \pm 32.2$ & 96 [44, 156] & [132, 468] \\
\bottomrule
\end{tabular}
\end{table}

A stratum is a molecular trajectory family. Formula and family totals are deduplicated across partitions; member sets are disjoint. All formulas are hydrocarbons, with \(x+y\) atoms for \(\mathrm C_x\mathrm H_y\).

\subsection{Empirical utilities and calibration}
\label{app:rows-settings-candidates}
Tab.~\ref{tab:gico-operational-specification} defines the paired components and fixed weights. Calibration uses only completed fitting observations outside both context and density holdouts. All required metric components are finite; equivalent reference densities share one identity and must have consistent paired measurements.

\begin{table}[H]
\centering
\caption{Paired utility components before scalar calibration.}
\label{tab:gico-operational-specification}

\renewcommand{\arraystretch}{1.02}
\small
\begin{tabular}{@{}L{0.23\linewidth}L{0.48\linewidth}L{0.23\linewidth}@{}}
\toprule
Study & Higher-is-better paired component \(v_\ell\) & Fixed component weights \\
\midrule
Temporal & CRPS~\citep{gneiting2007proper} and MASE~\citep{hyndman2006mase} log improvements & \(0.5,0.5\) \\
Molecular & Kabsch root-mean-square deviation (RMSD)~\citep{kabsch1976rotation}; ensemble and rollout velocity-norm and acceleration-norm W1 log improvements & \(0.40\) for Kabsch; \(0.15\) for each of four dynamics terms \\
Primary images; frozen B\'{e}zierFlow & Uniform-minus-candidate KID~\citep{binkowski2018demystifying} & 1 \\
GICO-TF & Uniform-minus-candidate LPIPS~\citep{zhang2018lpips} to frozen high-accuracy generated targets & 1 \\
COCO & Candidate-minus-uniform IR/VQA, divided by fitting-only component scales (Appx~\ref{app:t2i-reward}) & \(0.5,0.5\) \\
\bottomrule
\end{tabular}
\end{table}

For temporal/3D error component \(\ell\), use
\[
v_{i\ell}=\log(\widehat\mu_{\ell,\mathrm{unif}}+\epsilon_\ell)
-\log(\widehat\mu_{i\ell}+\epsilon_\ell),\qquad
\epsilon_\ell=10^{-6}\operatorname{median}_{\mathrm{calib}:\,\widehat\mu_{\ell,\mathrm{unif}}>0}
\widehat\mu_{\ell,\mathrm{unif}}.
\]
The floor uses positive uniform measurements from eligible fitting evidence and is then frozen. Error metrics are nonnegative; unbiased KID estimates retain their sign and are never logged. Molecular evaluation \(U_{\rm comp}\) uses the four dynamics terms and excludes Kabsch; the fitting reward uses all five components.

For each task/backbone/solver, \(s_{\mathrm{cal}}\) is the population SD of \(\sum_\ell\widetilde\alpha_{m,\ell} v_\ell\) over nonuniform fitting candidates, with equal total weight per training NFE and, for ImageNet, per class within NFE. Targets are \(\widehat u_\ell=v_\ell/s_{\mathrm{cal}}\). This scale stays fixed for validation, test reporting, and transfer; labels are neither mean-centered nor clipped, and uniform utility remains zero. Reference temperature and auxiliary-score normalization are defined separately in Appx~\ref{app:training-settings} and \ref{app:policy-implementation}.
\subsection{Evaluation metrics and NFE splits}
\label{app:evaluation-protocol}
Temporal/3D full tables use five evaluation seeds and 25 samples per solver. Primary image metrics use matched 50k-sample evaluations over five seeds, with ten IS splits. Appx~\ref{app:result-conventions} defines normalization, aggregation, and reference envelopes. Text-to-image experiments use H100 GPUs; the other studies use A100 GPUs.

KID fitting uses the official EDM Inception detector and its uint8 conversion, with the unbiased cubic-kernel estimator \(k(\vf,\vg)=(\vf^\top\vg/2048+1)^3\). Locked primary-image evaluation uses torch-fidelity 0.4.0~\citep{obukhov2020torchfidelity}, 2,048-dimensional Inception-compatible features, RGB uint8 inputs, bilinear resizing to \(299\times299\), and normalization \((x-128)/128\). FID~\citep{heusel2017fid}, IS~\citep{salimans2016improved}, and precision/recall~\citep{kynkaanniemi2019precision} are evaluation-only.

\begin{table}[H]
\centering
\caption{Reported NFE splits, in realized generator evaluations. The exclusion concerns GICO fitting and selection; it does not describe pretraining of a frozen backbone or sampler.}
\label{tab:protocol-hyperparameters}

\renewcommand{\arraystretch}{1.02}
\small
\begin{tabular}{@{}L{0.34\linewidth}ccL{0.28\linewidth}@{}}
\toprule
Study & Fitting NFEs & Held-out NFEs & Solver / scope \\
\midrule
Primary temporal/3D & \(4,8\) & \(6,10\) & Four solvers, Tab.~\ref{tab:solver-nfe-semantics}. \\
Primary low-resolution images & \(2,8\) & \(4\) & Euler; reported transfer protocol. \\
Frozen B\'{e}zierFlow & \(4,8,10\) & \(6\) & Frozen two-grid sampler (Appx~\ref{app:bezier-composition}). \\
Extended temporal/3D diagnostic & \(4,8,12,16\) & \(6,10,14,20\) & Figs.~\ref{fig:learned-policy-densities}, \ref{fig:maturity-nfe-robustness}, and \ref{fig:gico-matched-comparisons}. \\
\bottomrule
\end{tabular}
\end{table}

\section{Complete Quantitative Results}
\label{app:full-main-results}
\subsection{Reporting conventions and reference envelopes}
\label{app:result-conventions}
Temporal/3D errors are ratios to matched uniform, which has unit ratios and zero dynamics utility. Each family uses its best unrounded instance per solver/metric, including reversals and coordinate variants. Four-solver aggregates report \(\bar x=\tfrac14\sum_s x_s\) and \(\mathrm{SD}=\sqrt{\tfrac14\sum_s(x_s-\bar x)^2}\): solver spread, not seed uncertainty. The compact envelope selects a family after solver averaging (Tab.~\ref{tab:reference-envelope-families}); solver-wise family selection would be a stronger oracle. Uniform is omitted from normalized tables but retained in rankings, which use unrounded means.

Primary-image SDs summarize evaluation seeds; their metric-wise reference envelope excludes SharpEuler and stochastic GICO. COCO selects one fixed reference by calibration utility (Appx~\ref{app:t2i-absolute}); optimizer SDs and prompt intervals follow Appx~\ref{app:t2i-protocol}. The separate GICO-TF, frozen B\'{e}zierFlow, and additional JS tables report point estimates without these uncertainty conventions.

\begin{table}[H]
\centering
\caption{Reference families selected after solver aggregation for the compact main tables. Ranks use unrounded means, not a solver-wise oracle.}
\label{tab:reference-envelope-families}
\small
\begin{tabular}{@{}llcccc@{}}
\toprule
Dataset & Metric & NFE 4 & NFE 6 & NFE 8 & NFE 10 \\
\midrule
Solar & rCRPS & OTS & AYS & OTS & OTS \\
Solar & rMASE & Uniform & AYS & OTS & Late-$p$ \\
Traffic & rCRPS & OTS & Late-$p$ & Late-$p$ & Late-$p$ \\
Traffic & rMASE & Late-$p$ & Late-$p$ & GITS & GITS \\
Weather & rCRPS & Late-$p$ & GITS & GITS & GITS \\
Weather & rMASE & GITS & GITS & FlowTS & FlowTS \\
Set 1 & rKabsch & GITS & Late-$p$ & Late-$p$ & GITS \\
Set 1 & $U_{\rm comp}$ & OTS & OTS & Uniform & OTS \\
Set 2 & rKabsch & GITS & GITS & GITS & GITS \\
Set 2 & $U_{\rm comp}$ & OTS & OTS & Uniform & AYS \\
Set 3 & rKabsch & GITS & Late-$p$ & FlowTS & FlowTS \\
Set 3 & $U_{\rm comp}$ & OTS & OTS & AYS & AYS \\
\bottomrule
\end{tabular}
\end{table}

\subsection{Temporal sequences}
\label{app:full-temporal-results}
\begingroup
\setlength{\tabcolsep}{2.5pt}
\setlength{\LTcapwidth}{\linewidth}
\renewcommand{\arraystretch}{0.9}
\begin{longtable}{@{}>{\small}l>{\small}l>{\small}l>{\small}r>{\small}r>{\small}r>{\small}r@{}}
\caption{Temporal ratios to uniform: final 20k field, mean $\pm$ SD over four solvers. Bold/underline mark best/second-best aggregate means. Fitted NFEs: 4/8; transferred NFEs: 6/10.}\label{tab:full-temporal}\\
\toprule
Metric & Dataset & Clock & NFE 4 & NFE 6 & NFE 8 & NFE 10 \\
\midrule
\endfirsthead
\caption[]{Continued.}\\
\toprule
Metric & Dataset & Clock & NFE 4 & NFE 6 & NFE 8 & NFE 10 \\
\midrule
\endhead
\bottomrule
\endfoot
\bottomrule
\endlastfoot
\multicolumn{7}{c}{Normalized CRPS $\downarrow$ (mean $\pm$ solver SD)} \\*
\midrule
CRPS & Solar & AYS & $1.002 \pm 0.0042$ & $\underline{0.993 \pm 0.0113}$ & $\underline{0.990 \pm 0.0131}$ & $0.991 \pm 0.0098$ \\*
 &  & GITS & $1.066 \pm 0.0210$ & $1.068 \pm 0.0194$ & $1.051 \pm 0.0159$ & $1.037 \pm 0.0166$ \\*
 &  & OTS & $\underline{0.998 \pm 0.0276}$ & $0.998 \pm 0.0137$ & $\mathbf{0.987 \pm 0.0164}$ & $\mathbf{0.990 \pm 0.0090}$ \\*
 &  & Late-$p$ & $1.012 \pm 0.0458$ & $1.005 \pm 0.0228$ & $0.997 \pm 0.0198$ & $\underline{0.991 \pm 0.0104}$ \\*
 &  & FlowTS & $1.068 \pm 0.0239$ & $1.081 \pm 0.0244$ & $1.091 \pm 0.0382$ & $1.092 \pm 0.0435$ \\*
 &  & GICO & $\mathbf{0.961 \pm 0.0303}$ & $\mathbf{0.958 \pm 0.0298}$ & $1.004 \pm 0.0267$ & $1.007 \pm 0.0201$ \\
\midrule
CRPS & Traffic & AYS & $0.993 \pm 0.0045$ & $0.991 \pm 0.0058$ & $0.990 \pm 0.0048$ & $0.992 \pm 0.0040$ \\*
 &  & GITS & $1.053 \pm 0.0561$ & $1.030 \pm 0.0497$ & $0.993 \pm 0.0346$ & $0.975 \pm 0.0295$ \\*
 &  & OTS & $\underline{0.983 \pm 0.0091}$ & $0.979 \pm 0.0096$ & $0.987 \pm 0.0083$ & $0.990 \pm 0.0091$ \\*
 &  & Late-$p$ & $0.997 \pm 0.0205$ & $\underline{0.971 \pm 0.0113}$ & $\underline{0.968 \pm 0.0094}$ & $\underline{0.971 \pm 0.0096}$ \\*
 &  & FlowTS & $1.058 \pm 0.0526$ & $1.047 \pm 0.0471$ & $1.037 \pm 0.0459$ & $1.031 \pm 0.0421$ \\*
 &  & GICO & $\mathbf{0.980 \pm 0.0130}$ & $\mathbf{0.963 \pm 0.0124}$ & $\mathbf{0.958 \pm 0.0067}$ & $\mathbf{0.958 \pm 0.0073}$ \\
\midrule
CRPS & Weather & AYS & $0.994 \pm 0.0079$ & $0.994 \pm 0.0024$ & $0.990 \pm 0.0030$ & $0.995 \pm 0.0017$ \\*
 &  & GITS & $0.951 \pm 0.0568$ & $\underline{0.934 \pm 0.0550}$ & $\underline{0.929 \pm 0.0378}$ & $\underline{0.934 \pm 0.0232}$ \\*
 &  & OTS & $0.980 \pm 0.0097$ & $0.982 \pm 0.0074$ & $0.995 \pm 0.0023$ & $0.991 \pm 0.0022$ \\*
 &  & Late-$p$ & $\underline{0.950 \pm 0.0256}$ & $0.960 \pm 0.0139$ & $0.967 \pm 0.0125$ & $0.974 \pm 0.0115$ \\*
 &  & FlowTS & $0.958 \pm 0.0525$ & $0.948 \pm 0.0546$ & $0.942 \pm 0.0498$ & $0.940 \pm 0.0496$ \\*
 &  & GICO & $\mathbf{0.934 \pm 0.0393}$ & $\mathbf{0.925 \pm 0.0417}$ & $\mathbf{0.914 \pm 0.0428}$ & $\mathbf{0.914 \pm 0.0439}$ \\
\midrule
\multicolumn{7}{c}{Normalized MASE $\downarrow$ (mean $\pm$ solver SD)} \\*
\midrule
MASE & Solar & AYS & $1.001 \pm 0.0031$ & $\underline{0.997 \pm 0.0014}$ & $\underline{0.995 \pm 0.0019}$ & $0.993 \pm 0.0026$ \\*
 &  & GITS & $1.031 \pm 0.0244$ & $1.028 \pm 0.0286$ & $1.017 \pm 0.0321$ & $1.002 \pm 0.0287$ \\*
 &  & OTS & $1.004 \pm 0.0049$ & $0.997 \pm 0.0021$ & $\mathbf{0.993 \pm 0.0028}$ & $\underline{0.991 \pm 0.0021}$ \\*
 &  & Late-$p$ & $1.013 \pm 0.0141$ & $1.001 \pm 0.0090$ & $0.996 \pm 0.0109$ & $\mathbf{0.986 \pm 0.0075}$ \\*
 &  & FlowTS & $1.030 \pm 0.0265$ & $1.029 \pm 0.0301$ & $1.032 \pm 0.0402$ & $1.027 \pm 0.0402$ \\*
 &  & GICO & $\mathbf{0.989 \pm 0.0139}$ & $\mathbf{0.982 \pm 0.0140}$ & $1.005 \pm 0.0176$ & $1.002 \pm 0.0168$ \\
\midrule
MASE & Traffic & AYS & $0.986 \pm 0.0073$ & $0.985 \pm 0.0081$ & $0.985 \pm 0.0064$ & $0.987 \pm 0.0054$ \\*
 &  & GITS & $0.981 \pm 0.0563$ & $0.951 \pm 0.0473$ & $\underline{0.924 \pm 0.0348}$ & $\underline{0.914 \pm 0.0266}$ \\*
 &  & OTS & $0.968 \pm 0.0097$ & $0.964 \pm 0.0115$ & $0.980 \pm 0.0101$ & $0.983 \pm 0.0129$ \\*
 &  & Late-$p$ & $\underline{0.961 \pm 0.0315}$ & $\underline{0.940 \pm 0.0135}$ & $0.939 \pm 0.0122$ & $0.947 \pm 0.0145$ \\*
 &  & FlowTS & $0.990 \pm 0.0486$ & $0.969 \pm 0.0427$ & $0.950 \pm 0.0387$ & $0.942 \pm 0.0350$ \\*
 &  & GICO & $\mathbf{0.946 \pm 0.0223}$ & $\mathbf{0.928 \pm 0.0264}$ & $\mathbf{0.910 \pm 0.0246}$ & $\mathbf{0.908 \pm 0.0282}$ \\
\midrule
MASE & Weather & AYS & $0.994 \pm 0.0078$ & $0.994 \pm 0.0035$ & $0.990 \pm 0.0038$ & $0.993 \pm 0.0019$ \\*
 &  & GITS & $\underline{0.932 \pm 0.0504}$ & $\underline{0.919 \pm 0.0510}$ & $0.923 \pm 0.0356$ & $0.927 \pm 0.0213$ \\*
 &  & OTS & $0.982 \pm 0.0069$ & $0.982 \pm 0.0075$ & $0.994 \pm 0.0017$ & $0.990 \pm 0.0020$ \\*
 &  & Late-$p$ & $0.953 \pm 0.0232$ & $0.959 \pm 0.0138$ & $0.965 \pm 0.0117$ & $0.970 \pm 0.0103$ \\*
 &  & FlowTS & $0.942 \pm 0.0481$ & $0.932 \pm 0.0505$ & $\underline{0.921 \pm 0.0455}$ & $\underline{0.919 \pm 0.0466}$ \\*
 &  & GICO & $\mathbf{0.925 \pm 0.0469}$ & $\mathbf{0.917 \pm 0.0499}$ & $\mathbf{0.901 \pm 0.0482}$ & $\mathbf{0.900 \pm 0.0487}$ \\
\end{longtable}
\endgroup

\begingroup
\setlength{\tabcolsep}{2pt}
\setlength{\LTcapwidth}{\linewidth}
\renewcommand{\arraystretch}{0.9}
\begin{longtable}{@{}>{\small}l>{\small}l>{\small}r>{\small}r>{\small}r>{\small}r>{\small}r>{\small}r>{\small}r>{\small}r@{}}
\caption{Low-NFE temporal results for Euler at the final 20k checkpoint.}\label{tab:GICO-temporal-low-nfe-euler}\\
\toprule
 & & \multicolumn{2}{c}{\shortstack{NFE=4\\(seen)}} & \multicolumn{2}{c}{\shortstack{NFE=6\\(unseen)}} & \multicolumn{2}{c}{\shortstack{NFE=8\\(seen)}} & \multicolumn{2}{c}{\shortstack{NFE=10\\(unseen)}} \\
\cmidrule(lr){3-4}\cmidrule(lr){5-6}\cmidrule(lr){7-8}\cmidrule(lr){9-10}
Dataset & Clock & rCRPS$\downarrow$ & rMASE$\downarrow$ & rCRPS$\downarrow$ & rMASE$\downarrow$ & rCRPS$\downarrow$ & rMASE$\downarrow$ & rCRPS$\downarrow$ & rMASE$\downarrow$ \\
\midrule
\endfirsthead
\caption[]{Continued.}\\
\toprule
 & & \multicolumn{2}{c}{\shortstack{NFE=4\\(seen)}} & \multicolumn{2}{c}{\shortstack{NFE=6\\(unseen)}} & \multicolumn{2}{c}{\shortstack{NFE=8\\(seen)}} & \multicolumn{2}{c}{\shortstack{NFE=10\\(unseen)}} \\
\cmidrule(lr){3-4}\cmidrule(lr){5-6}\cmidrule(lr){7-8}\cmidrule(lr){9-10}
Dataset & Clock & rCRPS$\downarrow$ & rMASE$\downarrow$ & rCRPS$\downarrow$ & rMASE$\downarrow$ & rCRPS$\downarrow$ & rMASE$\downarrow$ & rCRPS$\downarrow$ & rMASE$\downarrow$ \\
\midrule
\endhead
\bottomrule
\endfoot
\bottomrule
\endlastfoot
Solar & AYS & $1.0072$ & $\underline{1.0046}$ & $1.0020$ & $\mathbf{0.9993}$ & $1.0005$ & $\underline{0.9980}$ & $\underline{0.9981}$ & $0.9950$ \\*
 & GITS & $1.0875$ & $1.0472$ & $1.0869$ & $1.0423$ & $1.0676$ & $1.0305$ & $1.0420$ & $1.0122$ \\*
 & OTS & $1.0155$ & $1.0094$ & $1.0090$ & $1.0008$ & $\mathbf{0.9994}$ & $\mathbf{0.9971}$ & $\mathbf{0.9969}$ & $\underline{0.9947}$ \\*
 & Late-$p$ & $1.0447$ & $1.0263$ & $1.0260$ & $1.0098$ & $1.0192$ & $1.0060$ & $1.0056$ & $\mathbf{0.9931}$ \\*
 & FlowTS & $1.0925$ & $1.0477$ & $1.0955$ & $1.0435$ & $1.1082$ & $1.0481$ & $1.1051$ & $1.0439$ \\*
 & GICO & $\underline{1.0003}$ & $1.0120$ & $\mathbf{0.9962}$ & $1.0060$ & $1.0313$ & $1.0249$ & $1.0297$ & $1.0225$ \\
\midrule
Traffic & AYS & $0.9989$ & $0.9894$ & $0.9955$ & $0.9882$ & $0.9940$ & $0.9873$ & $0.9942$ & $0.9891$ \\*
 & GITS & $1.0748$ & $0.9849$ & $1.0552$ & $0.9582$ & $1.0038$ & $\mathbf{0.9242}$ & $0.9805$ & $\mathbf{0.9138}$ \\*
 & OTS & $\mathbf{0.9978}$ & $0.9792$ & $0.9906$ & $0.9730$ & $0.9962$ & $0.9911$ & $0.9979$ & $0.9948$ \\*
 & Late-$p$ & $1.0161$ & $\mathbf{0.9684}$ & $\underline{0.9903}$ & $\mathbf{0.9518}$ & $\underline{0.9797}$ & $0.9459$ & $\underline{0.9773}$ & $0.9507$ \\*
 & FlowTS & $1.0819$ & $0.9860$ & $1.0680$ & $0.9605$ & $1.0558$ & $0.9393$ & $1.0489$ & $0.9301$ \\*
 & GICO & $\underline{0.9978}$ & $\underline{0.9690}$ & $\mathbf{0.9840}$ & $\underline{0.9557}$ & $\mathbf{0.9687}$ & $\underline{0.9262}$ & $\mathbf{0.9637}$ & $\underline{0.9187}$ \\
\midrule
Weather & AYS & $0.9931$ & $0.9935$ & $0.9966$ & $0.9958$ & $0.9907$ & $0.9898$ & $0.9951$ & $0.9940$ \\*
 & GITS & $\underline{0.9205}$ & $\underline{0.9059}$ & $\mathbf{0.9001}$ & $\underline{0.8886}$ & $0.9052$ & $0.9008$ & $0.9137$ & $0.9094$ \\*
 & OTS & $0.9864$ & $0.9868$ & $0.9839$ & $0.9831$ & $0.9966$ & $0.9966$ & $0.9917$ & $0.9905$ \\*
 & Late-$p$ & $0.9498$ & $0.9506$ & $0.9556$ & $0.9546$ & $0.9599$ & $0.9576$ & $0.9660$ & $0.9634$ \\*
 & FlowTS & $0.9248$ & $\mathbf{0.8994}$ & $\underline{0.9029}$ & $\mathbf{0.8783}$ & $\underline{0.8895}$ & $\mathbf{0.8637}$ & $\mathbf{0.8821}$ & $\mathbf{0.8568}$ \\*
 & GICO & $\mathbf{0.9187}$ & $0.9100$ & $0.9086$ & $0.9044$ & $\mathbf{0.8886}$ & $\underline{0.8798}$ & $\underline{0.8886}$ & $\underline{0.8810}$ \\
\end{longtable}
\endgroup

\begingroup
\setlength{\tabcolsep}{2pt}
\setlength{\LTcapwidth}{\linewidth}
\renewcommand{\arraystretch}{0.9}
\begin{longtable}{@{}>{\small}l>{\small}l>{\small}r>{\small}r>{\small}r>{\small}r>{\small}r>{\small}r>{\small}r>{\small}r@{}}
\caption{Low-NFE temporal results for Heun at the final 20k checkpoint.}\label{tab:GICO-temporal-low-nfe-heun}\\
\toprule
 & & \multicolumn{2}{c}{\shortstack{NFE=4\\(seen)}} & \multicolumn{2}{c}{\shortstack{NFE=6\\(unseen)}} & \multicolumn{2}{c}{\shortstack{NFE=8\\(seen)}} & \multicolumn{2}{c}{\shortstack{NFE=10\\(unseen)}} \\
\cmidrule(lr){3-4}\cmidrule(lr){5-6}\cmidrule(lr){7-8}\cmidrule(lr){9-10}
Dataset & Clock & rCRPS$\downarrow$ & rMASE$\downarrow$ & rCRPS$\downarrow$ & rMASE$\downarrow$ & rCRPS$\downarrow$ & rMASE$\downarrow$ & rCRPS$\downarrow$ & rMASE$\downarrow$ \\
\midrule
\endfirsthead
\caption[]{Continued.}\\
\toprule
 & & \multicolumn{2}{c}{\shortstack{NFE=4\\(seen)}} & \multicolumn{2}{c}{\shortstack{NFE=6\\(unseen)}} & \multicolumn{2}{c}{\shortstack{NFE=8\\(seen)}} & \multicolumn{2}{c}{\shortstack{NFE=10\\(unseen)}} \\
\cmidrule(lr){3-4}\cmidrule(lr){5-6}\cmidrule(lr){7-8}\cmidrule(lr){9-10}
Dataset & Clock & rCRPS$\downarrow$ & rMASE$\downarrow$ & rCRPS$\downarrow$ & rMASE$\downarrow$ & rCRPS$\downarrow$ & rMASE$\downarrow$ & rCRPS$\downarrow$ & rMASE$\downarrow$ \\
\midrule
\endhead
\bottomrule
\endfoot
\bottomrule
\endlastfoot
Solar & AYS & $0.9968$ & $1.0016$ & $0.9739$ & $0.9979$ & $0.9677$ & $\underline{0.9960}$ & $\underline{0.9743}$ & $\underline{0.9910}$ \\*
 & GITS & $1.0523$ & $1.0441$ & $1.0703$ & $1.0547$ & $1.0538$ & $1.0525$ & $1.0614$ & $1.0395$ \\*
 & OTS & $0.9500$ & $1.0022$ & $0.9743$ & $\underline{0.9960}$ & $\mathbf{0.9588}$ & $\mathbf{0.9934}$ & $\mathbf{0.9742}$ & $\mathbf{0.9900}$ \\*
 & Late-$p$ & $\underline{0.9332}$ & $1.0150$ & $\underline{0.9667}$ & $1.0074$ & $0.9659$ & $1.0036$ & $0.9767$ & $0.9923$ \\*
 & FlowTS & $1.0500$ & $1.0438$ & $1.1002$ & $1.0592$ & $1.1288$ & $1.0746$ & $1.1452$ & $1.0696$ \\*
 & GICO & $\mathbf{0.9155}$ & $\mathbf{0.9872}$ & $\mathbf{0.9133}$ & $\mathbf{0.9721}$ & $\underline{0.9658}$ & $1.0113$ & $0.9837$ & $1.0074$ \\
\midrule
Traffic & AYS & $0.9907$ & $0.9912$ & $0.9851$ & $0.9835$ & $0.9856$ & $0.9815$ & $0.9873$ & $0.9834$ \\*
 & GITS & $1.1206$ & $1.0709$ & $1.0882$ & $1.0257$ & $1.0446$ & $0.9796$ & $1.0204$ & $0.9555$ \\*
 & OTS & $\underline{0.9735}$ & $\underline{0.9746}$ & $0.9681$ & $0.9588$ & $0.9738$ & $0.9639$ & $0.9742$ & $0.9617$ \\*
 & Late-$p$ & $1.0167$ & $1.0095$ & $\underline{0.9672}$ & $\mathbf{0.9472}$ & $\mathbf{0.9587}$ & $\mathbf{0.9303}$ & $\mathbf{0.9587}$ & $\mathbf{0.9310}$ \\*
 & FlowTS & $1.1184$ & $1.0698$ & $1.1065$ & $1.0352$ & $1.0951$ & $1.0099$ & $1.0840$ & $0.9940$ \\*
 & GICO & $\mathbf{0.9679}$ & $\mathbf{0.9684}$ & $\mathbf{0.9598}$ & $\underline{0.9535}$ & $\underline{0.9589}$ & $\underline{0.9405}$ & $\underline{0.9659}$ & $\underline{0.9477}$ \\
\midrule
Weather & AYS & $0.9905$ & $0.9933$ & $0.9951$ & $0.9982$ & $0.9903$ & $0.9936$ & $0.9970$ & $0.9958$ \\*
 & GITS & $1.0221$ & $0.9821$ & $0.9963$ & $\underline{0.9693}$ & $\underline{0.9507}$ & $\underline{0.9461}$ & $\underline{0.9454}$ & $\underline{0.9402}$ \\*
 & OTS & $0.9701$ & $0.9797$ & $0.9800$ & $0.9856$ & $0.9910$ & $0.9917$ & $0.9877$ & $0.9861$ \\*
 & Late-$p$ & $\mathbf{0.9418}$ & $\underline{0.9579}$ & $\underline{0.9624}$ & $0.9698$ & $0.9660$ & $0.9694$ & $0.9681$ & $0.9677$ \\*
 & FlowTS & $1.0204$ & $0.9814$ & $1.0132$ & $0.9730$ & $1.0002$ & $0.9583$ & $0.9947$ & $0.9530$ \\*
 & GICO & $\underline{0.9530}$ & $\mathbf{0.9569}$ & $\mathbf{0.9552}$ & $\mathbf{0.9622}$ & $\mathbf{0.9399}$ & $\mathbf{0.9340}$ & $\mathbf{0.9393}$ & $\mathbf{0.9322}$ \\
\end{longtable}
\endgroup

\begingroup
\setlength{\tabcolsep}{2pt}
\setlength{\LTcapwidth}{\linewidth}
\renewcommand{\arraystretch}{0.9}
\begin{longtable}{@{}>{\small}l>{\small}l>{\small}r>{\small}r>{\small}r>{\small}r>{\small}r>{\small}r>{\small}r>{\small}r@{}}
\caption{Low-NFE temporal results for Midpoint RK2 at the final 20k checkpoint.}\label{tab:GICO-temporal-low-nfe-midpoint-rk2}\\
\toprule
 & & \multicolumn{2}{c}{\shortstack{NFE=4\\(seen)}} & \multicolumn{2}{c}{\shortstack{NFE=6\\(unseen)}} & \multicolumn{2}{c}{\shortstack{NFE=8\\(seen)}} & \multicolumn{2}{c}{\shortstack{NFE=10\\(unseen)}} \\
\cmidrule(lr){3-4}\cmidrule(lr){5-6}\cmidrule(lr){7-8}\cmidrule(lr){9-10}
Dataset & Clock & rCRPS$\downarrow$ & rMASE$\downarrow$ & rCRPS$\downarrow$ & rMASE$\downarrow$ & rCRPS$\downarrow$ & rMASE$\downarrow$ & rCRPS$\downarrow$ & rMASE$\downarrow$ \\
\midrule
\endfirsthead
\caption[]{Continued.}\\
\toprule
 & & \multicolumn{2}{c}{\shortstack{NFE=4\\(seen)}} & \multicolumn{2}{c}{\shortstack{NFE=6\\(unseen)}} & \multicolumn{2}{c}{\shortstack{NFE=8\\(seen)}} & \multicolumn{2}{c}{\shortstack{NFE=10\\(unseen)}} \\
\cmidrule(lr){3-4}\cmidrule(lr){5-6}\cmidrule(lr){7-8}\cmidrule(lr){9-10}
Dataset & Clock & rCRPS$\downarrow$ & rMASE$\downarrow$ & rCRPS$\downarrow$ & rMASE$\downarrow$ & rCRPS$\downarrow$ & rMASE$\downarrow$ & rCRPS$\downarrow$ & rMASE$\downarrow$ \\
\midrule
\endhead
\bottomrule
\endfoot
\bottomrule
\endlastfoot
Solar & AYS & $\underline{0.9994}$ & $0.9963$ & $\underline{0.9989}$ & $0.9962$ & $0.9952$ & $0.9931$ & $0.9975$ & $0.9966$ \\*
 & GITS & $1.0393$ & $0.9887$ & $1.0361$ & $0.9798$ & $1.0245$ & $\mathbf{0.9654}$ & $1.0172$ & $\mathbf{0.9604}$ \\*
 & OTS & $1.0114$ & $0.9974$ & $1.0035$ & $0.9973$ & $\underline{0.9931}$ & $0.9893$ & $0.9941$ & $0.9902$ \\*
 & Late-$p$ & $1.0296$ & $0.9896$ & $1.0124$ & $0.9867$ & $0.9945$ & $0.9782$ & $\mathbf{0.9874}$ & $0.9755$ \\*
 & FlowTS & $1.0392$ & $\underline{0.9840}$ & $1.0391$ & $\underline{0.9793}$ & $1.0275$ & $\underline{0.9660}$ & $1.0244$ & $\underline{0.9613}$ \\*
 & GICO & $\mathbf{0.9594}$ & $\mathbf{0.9788}$ & $\mathbf{0.9567}$ & $\mathbf{0.9738}$ & $\mathbf{0.9927}$ & $0.9768$ & $\underline{0.9902}$ & $0.9761$ \\
\midrule
Traffic & AYS & $0.9948$ & $0.9913$ & $0.9974$ & $0.9956$ & $0.9963$ & $0.9938$ & $0.9968$ & $0.9949$ \\*
 & GITS & $\mathbf{0.9663}$ & $\underline{0.9247}$ & $\mathbf{0.9536}$ & $\underline{0.9068}$ & $\underline{0.9534}$ & $\underline{0.9047}$ & $\underline{0.9512}$ & $\underline{0.9048}$ \\*
 & OTS & $0.9801$ & $0.9649$ & $0.9862$ & $0.9765$ & $0.9905$ & $0.9846$ & $0.9944$ & $0.9909$ \\*
 & Late-$p$ & $0.9686$ & $0.9379$ & $0.9681$ & $0.9443$ & $0.9748$ & $0.9547$ & $0.9823$ & $0.9694$ \\*
 & FlowTS & $0.9753$ & $0.9586$ & $0.9778$ & $0.9643$ & $0.9689$ & $0.9474$ & $0.9684$ & $0.9479$ \\*
 & GICO & $\underline{0.9666}$ & $\mathbf{0.9247}$ & $\underline{0.9554}$ & $\mathbf{0.9065}$ & $\mathbf{0.9510}$ & $\mathbf{0.8976}$ & $\mathbf{0.9498}$ & $\mathbf{0.8957}$ \\
\midrule
Weather & AYS & $1.0060$ & $1.0064$ & $0.9939$ & $0.9933$ & $0.9946$ & $0.9938$ & $0.9938$ & $0.9936$ \\*
 & GITS & $\underline{0.9850}$ & $\underline{0.9776}$ & $\underline{0.9775}$ & $\underline{0.9673}$ & $\underline{0.9788}$ & $\underline{0.9671}$ & $\mathbf{0.9656}$ & $\mathbf{0.9543}$ \\*
 & OTS & $0.9929$ & $0.9895$ & $0.9914$ & $0.9884$ & $0.9965$ & $0.9944$ & $0.9931$ & $0.9909$ \\*
 & Late-$p$ & $0.9896$ & $0.9849$ & $0.9796$ & $0.9728$ & $0.9879$ & $0.9816$ & $0.9937$ & $0.9880$ \\*
 & FlowTS & $0.9971$ & $0.9977$ & $0.9903$ & $0.9916$ & $0.9817$ & $0.9715$ & $0.9827$ & $0.9730$ \\*
 & GICO & $\mathbf{0.9847}$ & $\mathbf{0.9771}$ & $\mathbf{0.9707}$ & $\mathbf{0.9607}$ & $\mathbf{0.9694}$ & $\mathbf{0.9566}$ & $\underline{0.9703}$ & $\underline{0.9566}$ \\
\end{longtable}
\endgroup

\begingroup
\setlength{\tabcolsep}{2pt}
\setlength{\LTcapwidth}{\linewidth}
\renewcommand{\arraystretch}{0.9}
\begin{longtable}{@{}>{\small}l>{\small}l>{\small}r>{\small}r>{\small}r>{\small}r>{\small}r>{\small}r>{\small}r>{\small}r@{}}
\caption{Low-NFE temporal results for variable-step AB2 at the final 20k checkpoint.}\label{tab:GICO-temporal-low-nfe-ab2}\\
\toprule
 & & \multicolumn{2}{c}{\shortstack{NFE=4\\(seen)}} & \multicolumn{2}{c}{\shortstack{NFE=6\\(unseen)}} & \multicolumn{2}{c}{\shortstack{NFE=8\\(seen)}} & \multicolumn{2}{c}{\shortstack{NFE=10\\(unseen)}} \\
\cmidrule(lr){3-4}\cmidrule(lr){5-6}\cmidrule(lr){7-8}\cmidrule(lr){9-10}
Dataset & Clock & rCRPS$\downarrow$ & rMASE$\downarrow$ & rCRPS$\downarrow$ & rMASE$\downarrow$ & rCRPS$\downarrow$ & rMASE$\downarrow$ & rCRPS$\downarrow$ & rMASE$\downarrow$ \\
\midrule
\endfirsthead
\caption[]{Continued.}\\
\toprule
 & & \multicolumn{2}{c}{\shortstack{NFE=4\\(seen)}} & \multicolumn{2}{c}{\shortstack{NFE=6\\(unseen)}} & \multicolumn{2}{c}{\shortstack{NFE=8\\(seen)}} & \multicolumn{2}{c}{\shortstack{NFE=10\\(unseen)}} \\
\cmidrule(lr){3-4}\cmidrule(lr){5-6}\cmidrule(lr){7-8}\cmidrule(lr){9-10}
Dataset & Clock & rCRPS$\downarrow$ & rMASE$\downarrow$ & rCRPS$\downarrow$ & rMASE$\downarrow$ & rCRPS$\downarrow$ & rMASE$\downarrow$ & rCRPS$\downarrow$ & rMASE$\downarrow$ \\
\midrule
\endhead
\bottomrule
\endfoot
\bottomrule
\endlastfoot
Solar & AYS & $1.0052$ & $1.0029$ & $\underline{0.9987}$ & $0.9958$ & $\underline{0.9969}$ & $\underline{0.9937}$ & $0.9940$ & $0.9904$ \\*
 & GITS & $1.0859$ & $1.0434$ & $1.0794$ & $1.0334$ & $1.0561$ & $1.0191$ & $1.0277$ & $0.9943$ \\*
 & OTS & $1.0143$ & $1.0087$ & $1.0042$ & $\underline{0.9953}$ & $\mathbf{0.9963}$ & $\mathbf{0.9925}$ & $\underline{0.9932}$ & $\underline{0.9895}$ \\*
 & Late-$p$ & $1.0405$ & $1.0210$ & $1.0158$ & $0.9996$ & $1.0072$ & $0.9949$ & $\mathbf{0.9930}$ & $\mathbf{0.9811}$ \\*
 & FlowTS & $1.0909$ & $1.0437$ & $1.0879$ & $1.0343$ & $1.0997$ & $1.0388$ & $1.0947$ & $1.0331$ \\*
 & GICO & $\mathbf{0.9691}$ & $\mathbf{0.9772}$ & $\mathbf{0.9673}$ & $\mathbf{0.9751}$ & $1.0267$ & $1.0073$ & $1.0236$ & $1.0039$ \\
\midrule
Traffic & AYS & $0.9870$ & $0.9738$ & $0.9846$ & $0.9734$ & $0.9858$ & $0.9766$ & $0.9880$ & $0.9810$ \\*
 & GITS & $1.0507$ & $0.9433$ & $1.0246$ & $\underline{0.9140}$ & $0.9718$ & $\underline{0.8870}$ & $\mathbf{0.9462}$ & $\underline{0.8820}$ \\*
 & OTS & $\mathbf{0.9792}$ & $0.9540$ & $0.9711$ & $0.9476$ & $0.9890$ & $0.9809$ & $0.9917$ & $0.9856$ \\*
 & Late-$p$ & $\underline{0.9857}$ & $\underline{0.9289}$ & $\underline{0.9602}$ & $0.9173$ & $\underline{0.9588}$ & $0.9239$ & $0.9639$ & $0.9383$ \\*
 & FlowTS & $1.0579$ & $0.9442$ & $1.0373$ & $0.9159$ & $1.0294$ & $0.9023$ & $1.0244$ & $0.8970$ \\*
 & GICO & $0.9857$ & $\mathbf{0.9235}$ & $\mathbf{0.9527}$ & $\mathbf{0.8979}$ & $\mathbf{0.9542}$ & $\mathbf{0.8772}$ & $\underline{0.9506}$ & $\mathbf{0.8713}$ \\
\midrule
Weather & AYS & $0.9844$ & $0.9845$ & $0.9901$ & $0.9887$ & $0.9861$ & $0.9844$ & $0.9924$ & $0.9904$ \\*
 & GITS & $\mathbf{0.8751}$ & $\underline{0.8622}$ & $\mathbf{0.8620}$ & $\underline{0.8512}$ & $\underline{0.8821}$ & $\underline{0.8772}$ & $0.9094$ & $0.9028$ \\*
 & OTS & $0.9716$ & $0.9717$ & $0.9709$ & $0.9690$ & $0.9948$ & $0.9943$ & $0.9928$ & $0.9905$ \\*
 & Late-$p$ & $0.9185$ & $0.9198$ & $0.9408$ & $0.9382$ & $0.9554$ & $0.9508$ & $0.9672$ & $0.9626$ \\*
 & FlowTS & $0.8908$ & $0.8891$ & $0.8858$ & $0.8862$ & $0.8951$ & $0.8887$ & $\underline{0.8989}$ & $\underline{0.8918}$ \\*
 & GICO & $\underline{0.8792}$ & $\mathbf{0.8555}$ & $\underline{0.8643}$ & $\mathbf{0.8404}$ & $\mathbf{0.8596}$ & $\mathbf{0.8326}$ & $\mathbf{0.8569}$ & $\mathbf{0.8300}$ \\
\end{longtable}
\endgroup

\subsection{Molecular coordinates}
\label{app:full-molecular-results}
\begingroup
\setlength{\tabcolsep}{2.3pt}
\setlength{\LTcapwidth}{\linewidth}
\renewcommand{\arraystretch}{0.9}
\begin{longtable}{@{}>{\small}l>{\small}l>{\small}l>{\small}r>{\small}r>{\small}r>{\small}r@{}}
\caption{3D results: final 20k field, mean $\pm$ SD over four solvers. $U_{\mathrm{comp}}$ excludes Kabsch; bold/underline mark best/second-best. Fitted NFEs: 4/8; transferred NFEs: 6/10.}\label{tab:full-3d}\\
\toprule
Metric & Dataset & Clock & NFE 4 & NFE 6 & NFE 8 & NFE 10 \\
\midrule
\endfirsthead
\caption[]{Continued.}\\
\toprule
Metric & Dataset & Clock & NFE 4 & NFE 6 & NFE 8 & NFE 10 \\
\midrule
\endhead
\bottomrule
\endfoot
\bottomrule
\endlastfoot
\multicolumn{7}{c}{Normalized Kabsch RMSD $\downarrow$ (mean $\pm$ solver SD)} \\*
\midrule
Kabsch & Set 1 & AYS & $0.998 \pm 0.0044$ & $0.997 \pm 0.0038$ & $0.998 \pm 0.0018$ & $0.998 \pm 0.0020$ \\*
 &  & GITS & $\underline{0.991 \pm 0.0999}$ & $0.991 \pm 0.1181$ & $0.994 \pm 0.0961$ & $\underline{0.991 \pm 0.0792}$ \\*
 &  & OTS & $0.994 \pm 0.0091$ & $0.993 \pm 0.0071$ & $0.999 \pm 0.0018$ & $0.997 \pm 0.0019$ \\*
 &  & Late-$p$ & $1.000 \pm 0.0446$ & $\underline{0.989 \pm 0.0175}$ & $\underline{0.989 \pm 0.0111}$ & $0.991 \pm 0.0075$ \\*
 &  & FlowTS & $1.002 \pm 0.0905$ & $1.011 \pm 0.1054$ & $0.995 \pm 0.1233$ & $0.996 \pm 0.1230$ \\*
 &  & GICO & $\mathbf{0.945 \pm 0.0408}$ & $\mathbf{0.935 \pm 0.0505}$ & $\mathbf{0.926 \pm 0.0575}$ & $\mathbf{0.923 \pm 0.0602}$ \\
\midrule
Kabsch & Set 2 & AYS & $0.996 \pm 0.0044$ & $0.997 \pm 0.0040$ & $0.997 \pm 0.0027$ & $0.998 \pm 0.0020$ \\*
 &  & GITS & $\underline{0.984 \pm 0.0927}$ & $\underline{0.983 \pm 0.1078}$ & $\underline{0.986 \pm 0.0876}$ & $\underline{0.985 \pm 0.0727}$ \\*
 &  & OTS & $0.992 \pm 0.0081$ & $0.992 \pm 0.0076$ & $0.997 \pm 0.0025$ & $0.997 \pm 0.0011$ \\*
 &  & Late-$p$ & $0.996 \pm 0.0430$ & $0.986 \pm 0.0163$ & $0.987 \pm 0.0105$ & $0.988 \pm 0.0077$ \\*
 &  & FlowTS & $1.007 \pm 0.0753$ & $1.012 \pm 0.0880$ & $0.998 \pm 0.1009$ & $1.000 \pm 0.1002$ \\*
 &  & GICO & $\mathbf{0.946 \pm 0.0423}$ & $\mathbf{0.937 \pm 0.0511}$ & $\mathbf{0.929 \pm 0.0568}$ & $\mathbf{0.927 \pm 0.0605}$ \\
\midrule
Kabsch & Set 3 & AYS & $0.997 \pm 0.0047$ & $0.997 \pm 0.0043$ & $0.997 \pm 0.0028$ & $0.997 \pm 0.0030$ \\*
 &  & GITS & $\underline{0.991 \pm 0.0990}$ & $0.990 \pm 0.1171$ & $0.987 \pm 0.0921$ & $0.984 \pm 0.0748$ \\*
 &  & OTS & $0.991 \pm 0.0095$ & $0.991 \pm 0.0088$ & $0.996 \pm 0.0026$ & $0.996 \pm 0.0032$ \\*
 &  & Late-$p$ & $0.998 \pm 0.0450$ & $\underline{0.986 \pm 0.0178}$ & $0.983 \pm 0.0090$ & $0.987 \pm 0.0066$ \\*
 &  & FlowTS & $1.001 \pm 0.0911$ & $1.009 \pm 0.1041$ & $\underline{0.983 \pm 0.1234}$ & $\underline{0.981 \pm 0.1236}$ \\*
 &  & GICO & $\mathbf{0.946 \pm 0.0413}$ & $\mathbf{0.936 \pm 0.0512}$ & $\mathbf{0.923 \pm 0.0521}$ & $\mathbf{0.921 \pm 0.0552}$ \\
\midrule
\multicolumn{7}{c}{Dynamics utility $U_{\rm comp}\uparrow$ (mean $\pm$ solver SD)} \\*
\midrule
$U_{\rm comp}$ & Set 1 & AYS & $-0.001 \pm 0.0106$ & $+0.001 \pm 0.0097$ & $-0.002 \pm 0.0050$ & $-0.001 \pm 0.0034$ \\*
 &  & GITS & $-0.035 \pm 0.1745$ & $-0.045 \pm 0.2024$ & $-0.050 \pm 0.1578$ & $-0.037 \pm 0.1259$ \\*
 &  & OTS & $\underline{+0.002 \pm 0.0227}$ & $\underline{+0.001 \pm 0.0151}$ & $-0.002 \pm 0.0038$ & $\underline{+0.000 \pm 0.0037}$ \\*
 &  & Late-$p$ & $-0.030 \pm 0.0520$ & $-0.008 \pm 0.0128$ & $-0.004 \pm 0.0067$ & $-0.003 \pm 0.0035$ \\*
 &  & FlowTS & $-0.048 \pm 0.1642$ & $-0.067 \pm 0.1970$ & $-0.051 \pm 0.2246$ & $-0.052 \pm 0.2252$ \\*
 &  & GICO & $\mathbf{+0.064 \pm 0.0466}$ & $\mathbf{+0.078 \pm 0.0574}$ & $\mathbf{+0.089 \pm 0.0661}$ & $\mathbf{+0.093 \pm 0.0690}$ \\
\midrule
$U_{\rm comp}$ & Set 2 & AYS & $+0.001 \pm 0.0101$ & $+0.001 \pm 0.0091$ & $-0.000 \pm 0.0057$ & $\underline{+0.001 \pm 0.0032}$ \\*
 &  & GITS & $-0.033 \pm 0.1661$ & $-0.042 \pm 0.1934$ & $-0.046 \pm 0.1480$ & $-0.033 \pm 0.1200$ \\*
 &  & OTS & $\underline{+0.003 \pm 0.0208}$ & $\underline{+0.003 \pm 0.0145}$ & $-0.001 \pm 0.0040$ & $+0.000 \pm 0.0028$ \\*
 &  & Late-$p$ & $-0.027 \pm 0.0506$ & $-0.006 \pm 0.0126$ & $-0.003 \pm 0.0062$ & $-0.001 \pm 0.0040$ \\*
 &  & FlowTS & $-0.054 \pm 0.1511$ & $-0.067 \pm 0.1841$ & $-0.059 \pm 0.2047$ & $-0.061 \pm 0.2056$ \\*
 &  & GICO & $\mathbf{+0.057 \pm 0.0435}$ & $\mathbf{+0.069 \pm 0.0557}$ & $\mathbf{+0.079 \pm 0.0619}$ & $\mathbf{+0.082 \pm 0.0666}$ \\
\midrule
$U_{\rm comp}$ & Set 3 & AYS & $-0.000 \pm 0.0113$ & $+0.000 \pm 0.0099$ & $\underline{+0.000 \pm 0.0056}$ & $\underline{+0.001 \pm 0.0036}$ \\*
 &  & GITS & $-0.043 \pm 0.1848$ & $-0.054 \pm 0.2166$ & $-0.058 \pm 0.1672$ & $-0.043 \pm 0.1347$ \\*
 &  & OTS & $\underline{+0.003 \pm 0.0245}$ & $\underline{+0.001 \pm 0.0155}$ & $-0.001 \pm 0.0039$ & $+0.000 \pm 0.0034$ \\*
 &  & Late-$p$ & $-0.034 \pm 0.0575$ & $-0.008 \pm 0.0126$ & $-0.003 \pm 0.0069$ & $-0.002 \pm 0.0046$ \\*
 &  & FlowTS & $-0.052 \pm 0.1777$ & $-0.072 \pm 0.2133$ & $-0.057 \pm 0.2400$ & $-0.056 \pm 0.2434$ \\*
 &  & GICO & $\mathbf{+0.067 \pm 0.0446}$ & $\mathbf{+0.079 \pm 0.0568}$ & $\mathbf{+0.087 \pm 0.0600}$ & $\mathbf{+0.090 \pm 0.0643}$ \\
\end{longtable}
\endgroup

\begingroup
\setlength{\tabcolsep}{2pt}
\setlength{\LTcapwidth}{\linewidth}
\renewcommand{\arraystretch}{0.9}
\begin{longtable}{@{}>{\small}l>{\small}l>{\small}r>{\small}r>{\small}r>{\small}r>{\small}r>{\small}r>{\small}r>{\small}r@{}}
\caption{Low-NFE continuous 3D results for Euler at the final 20k checkpoint.}\label{tab:GICO-3d-low-nfe-euler}\\
\toprule
 & & \multicolumn{2}{c}{\shortstack{NFE=4\\(seen)}} & \multicolumn{2}{c}{\shortstack{NFE=6\\(unseen)}} & \multicolumn{2}{c}{\shortstack{NFE=8\\(seen)}} & \multicolumn{2}{c}{\shortstack{NFE=10\\(unseen)}} \\
\cmidrule(lr){3-4}\cmidrule(lr){5-6}\cmidrule(lr){7-8}\cmidrule(lr){9-10}
Dataset & Clock & rKabsch$\downarrow$ & $U_{\rm comp}\uparrow$ & rKabsch$\downarrow$ & $U_{\rm comp}\uparrow$ & rKabsch$\downarrow$ & $U_{\rm comp}\uparrow$ & rKabsch$\downarrow$ & $U_{\rm comp}\uparrow$ \\
\midrule
\endfirsthead
\caption[]{Continued.}\\
\toprule
 & & \multicolumn{2}{c}{\shortstack{NFE=4\\(seen)}} & \multicolumn{2}{c}{\shortstack{NFE=6\\(unseen)}} & \multicolumn{2}{c}{\shortstack{NFE=8\\(seen)}} & \multicolumn{2}{c}{\shortstack{NFE=10\\(unseen)}} \\
\cmidrule(lr){3-4}\cmidrule(lr){5-6}\cmidrule(lr){7-8}\cmidrule(lr){9-10}
Dataset & Clock & rKabsch$\downarrow$ & $U_{\rm comp}\uparrow$ & rKabsch$\downarrow$ & $U_{\rm comp}\uparrow$ & rKabsch$\downarrow$ & $U_{\rm comp}\uparrow$ & rKabsch$\downarrow$ & $U_{\rm comp}\uparrow$ \\
\midrule
\endhead
\bottomrule
\endfoot
\bottomrule
\endlastfoot
Set 1 & AYS & $1.0022$ & $-0.01063$ & $1.0008$ & $-0.00728$ & $1.0004$ & $-0.00686$ & $0.9984$ & $-0.00321$ \\*
 & GITS & $\underline{0.9345}$ & $\underline{+0.06831}$ & $\underline{0.9185}$ & $\underline{+0.07924}$ & $0.9311$ & $+0.04632$ & $0.9318$ & $+0.04750$ \\*
 & OTS & $0.9988$ & $-0.01121$ & $0.9986$ & $-0.00992$ & $0.9994$ & $-0.00543$ & $0.9971$ & $-0.00196$ \\*
 & Late-$p$ & $0.9769$ & $-0.00042$ & $0.9803$ & $-0.00231$ & $0.9817$ & $-0.00363$ & $0.9854$ & $-0.00374$ \\*
 & FlowTS & $0.9436$ & $+0.05839$ & $0.9327$ & $+0.07300$ & $\underline{0.9051}$ & $\underline{+0.09644}$ & $\underline{0.8985}$ & $\underline{+0.10016}$ \\*
 & GICO & $\mathbf{0.9297}$ & $\mathbf{+0.08015}$ & $\mathbf{0.9065}$ & $\mathbf{+0.10971}$ & $\mathbf{0.8898}$ & $\mathbf{+0.12894}$ & $\mathbf{0.8815}$ & $\mathbf{+0.13902}$ \\
\midrule
Set 2 & AYS & $1.0004$ & $-0.00893$ & $1.0004$ & $-0.00694$ & $0.9991$ & $-0.00503$ & $0.9982$ & $-0.00205$ \\*
 & GITS & $\underline{0.9345}$ & $\underline{+0.06200}$ & $\underline{0.9184}$ & $\underline{+0.07390}$ & $0.9303$ & $+0.04589$ & $0.9317$ & $+0.04837$ \\*
 & OTS & $0.9969$ & $-0.01022$ & $0.9974$ & $-0.00831$ & $0.9985$ & $-0.00374$ & $0.9976$ & $-0.00271$ \\*
 & Late-$p$ & $0.9754$ & $-0.00079$ & $0.9782$ & $-0.00153$ & $0.9820$ & $-0.00207$ & $0.9839$ & $-0.00109$ \\*
 & FlowTS & $0.9567$ & $+0.04073$ & $0.9452$ & $+0.05991$ & $\underline{0.9248}$ & $\underline{+0.08073}$ & $\underline{0.9245}$ & $\underline{+0.08057}$ \\*
 & GICO & $\mathbf{0.9305}$ & $\mathbf{+0.07061}$ & $\mathbf{0.9079}$ & $\mathbf{+0.09859}$ & $\mathbf{0.8893}$ & $\mathbf{+0.12120}$ & $\mathbf{0.8810}$ & $\mathbf{+0.13079}$ \\
\midrule
Set 3 & AYS & $1.0007$ & $-0.01030$ & $1.0004$ & $-0.00951$ & $0.9987$ & $-0.00512$ & $0.9977$ & $-0.00162$ \\*
 & GITS & $\underline{0.9379}$ & $\underline{+0.06505}$ & $\underline{0.9208}$ & $\underline{+0.07614}$ & $0.9331$ & $+0.04247$ & $0.9328$ & $+0.04581$ \\*
 & OTS & $0.9970$ & $-0.01361$ & $0.9967$ & $-0.01189$ & $0.9990$ & $-0.00459$ & $0.9978$ & $-0.00183$ \\*
 & Late-$p$ & $0.9774$ & $-0.00432$ & $0.9780$ & $-0.00402$ & $0.9803$ & $-0.00270$ & $0.9838$ & $-0.00264$ \\*
 & FlowTS & $0.9529$ & $+0.05297$ & $0.9381$ & $+0.07149$ & $\underline{0.9126}$ & $\underline{+0.08294}$ & $\underline{0.9055}$ & $\underline{+0.09057}$ \\*
 & GICO & $\mathbf{0.9336}$ & $\mathbf{+0.08227}$ & $\mathbf{0.9094}$ & $\mathbf{+0.11080}$ & $\mathbf{0.8962}$ & $\mathbf{+0.12066}$ & $\mathbf{0.8882}$ & $\mathbf{+0.12982}$ \\
\end{longtable}
\endgroup

\begingroup
\setlength{\tabcolsep}{2pt}
\setlength{\LTcapwidth}{\linewidth}
\renewcommand{\arraystretch}{0.9}
\begin{longtable}{@{}>{\small}l>{\small}l>{\small}r>{\small}r>{\small}r>{\small}r>{\small}r>{\small}r>{\small}r>{\small}r@{}}
\caption{Low-NFE continuous 3D results for Heun at the final 20k checkpoint.}\label{tab:GICO-3d-low-nfe-heun}\\
\toprule
 & & \multicolumn{2}{c}{\shortstack{NFE=4\\(seen)}} & \multicolumn{2}{c}{\shortstack{NFE=6\\(unseen)}} & \multicolumn{2}{c}{\shortstack{NFE=8\\(seen)}} & \multicolumn{2}{c}{\shortstack{NFE=10\\(unseen)}} \\
\cmidrule(lr){3-4}\cmidrule(lr){5-6}\cmidrule(lr){7-8}\cmidrule(lr){9-10}
Dataset & Clock & rKabsch$\downarrow$ & $U_{\rm comp}\uparrow$ & rKabsch$\downarrow$ & $U_{\rm comp}\uparrow$ & rKabsch$\downarrow$ & $U_{\rm comp}\uparrow$ & rKabsch$\downarrow$ & $U_{\rm comp}\uparrow$ \\
\midrule
\endfirsthead
\caption[]{Continued.}\\
\toprule
 & & \multicolumn{2}{c}{\shortstack{NFE=4\\(seen)}} & \multicolumn{2}{c}{\shortstack{NFE=6\\(unseen)}} & \multicolumn{2}{c}{\shortstack{NFE=8\\(seen)}} & \multicolumn{2}{c}{\shortstack{NFE=10\\(unseen)}} \\
\cmidrule(lr){3-4}\cmidrule(lr){5-6}\cmidrule(lr){7-8}\cmidrule(lr){9-10}
Dataset & Clock & rKabsch$\downarrow$ & $U_{\rm comp}\uparrow$ & rKabsch$\downarrow$ & $U_{\rm comp}\uparrow$ & rKabsch$\downarrow$ & $U_{\rm comp}\uparrow$ & rKabsch$\downarrow$ & $U_{\rm comp}\uparrow$ \\
\midrule
\endhead
\bottomrule
\endfoot
\bottomrule
\endlastfoot
Set 1 & AYS & $0.9920$ & $\underline{+0.01698}$ & $0.9924$ & $\underline{+0.01733}$ & $\mathbf{0.9969}$ & $\mathbf{+0.00661}$ & $\underline{0.9975}$ & $+0.00478$ \\*
 & GITS & $1.1542$ & $-0.32906$ & $1.1864$ & $-0.38894$ & $1.1535$ & $-0.32088$ & $1.1229$ & $-0.25324$ \\*
 & OTS & $\mathbf{0.9838}$ & $\mathbf{+0.04008}$ & $\mathbf{0.9851}$ & $\mathbf{+0.02702}$ & $\underline{0.9975}$ & $\underline{+0.00393}$ & $\mathbf{0.9962}$ & $\mathbf{+0.00603}$ \\*
 & Late-$p$ & $1.0707$ & $-0.11688$ & $1.0112$ & $-0.02615$ & $1.0011$ & $-0.01284$ & $0.9988$ & $-0.00593$ \\*
 & FlowTS & $1.1548$ & $-0.32960$ & $1.1919$ & $-0.40612$ & $1.2031$ & $-0.43541$ & $1.2033$ & $-0.43756$ \\*
 & GICO & $\underline{0.9888}$ & $+0.01185$ & $\underline{0.9910}$ & $+0.01310$ & $1.0025$ & $+0.00311$ & $1.0020$ & $\underline{+0.00536}$ \\
\midrule
Set 2 & AYS & $\underline{0.9916}$ & $\underline{+0.01751}$ & $\underline{0.9911}$ & $\underline{+0.01678}$ & $\underline{0.9943}$ & $\mathbf{+0.00917}$ & $0.9972$ & $\mathbf{+0.00559}$ \\*
 & GITS & $1.1355$ & $-0.31412$ & $1.1603$ & $-0.37110$ & $1.1312$ & $-0.30016$ & $1.1049$ & $-0.23869$ \\*
 & OTS & $\mathbf{0.9852}$ & $\mathbf{+0.03783}$ & $\mathbf{0.9827}$ & $\mathbf{+0.02702}$ & $0.9950$ & $\underline{+0.00549}$ & $0.9951$ & $\underline{+0.00470}$ \\*
 & Late-$p$ & $1.0644$ & $-0.11217$ & $1.0056$ & $-0.02325$ & $0.9964$ & $-0.00922$ & $\underline{0.9937}$ & $-0.00422$ \\*
 & FlowTS & $1.1360$ & $-0.31468$ & $1.1637$ & $-0.38501$ & $1.1704$ & $-0.41150$ & $1.1715$ & $-0.41552$ \\*
 & GICO & $0.9955$ & $+0.01049$ & $0.9946$ & $+0.01151$ & $\mathbf{0.9892}$ & $+0.00294$ & $\mathbf{0.9893}$ & $+0.00291$ \\
\midrule
Set 3 & AYS & $0.9915$ & $+0.01899$ & $0.9909$ & $+0.01684$ & $0.9937$ & $\mathbf{+0.00940}$ & $0.9945$ & $\underline{+0.00609}$ \\*
 & GITS & $1.1518$ & $-0.35523$ & $1.1830$ & $-0.42367$ & $1.1403$ & $-0.34558$ & $1.1089$ & $-0.27442$ \\*
 & OTS & $\underline{0.9818}$ & $\mathbf{+0.04441}$ & $\mathbf{0.9815}$ & $\mathbf{+0.02737}$ & $0.9927$ & $+0.00536$ & $0.9913$ & $+0.00514$ \\*
 & Late-$p$ & $1.0691$ & $-0.13134$ & $1.0063$ & $-0.02687$ & $\underline{0.9920}$ & $-0.01319$ & $\underline{0.9894}$ & $-0.00698$ \\*
 & FlowTS & $1.1524$ & $-0.35594$ & $1.1869$ & $-0.43977$ & $1.1887$ & $-0.46830$ & $1.1879$ & $-0.47199$ \\*
 & GICO & $\mathbf{0.9814}$ & $\underline{+0.02421}$ & $\underline{0.9826}$ & $\underline{+0.02306}$ & $\mathbf{0.9827}$ & $\underline{+0.00924}$ & $\mathbf{0.9835}$ & $\mathbf{+0.00774}$ \\
\end{longtable}
\endgroup

\begingroup
\setlength{\tabcolsep}{2pt}
\setlength{\LTcapwidth}{\linewidth}
\renewcommand{\arraystretch}{0.9}
\begin{longtable}{@{}>{\small}l>{\small}l>{\small}r>{\small}r>{\small}r>{\small}r>{\small}r>{\small}r>{\small}r>{\small}r@{}}
\caption{Low-NFE continuous 3D results for Midpoint RK2 at the final 20k checkpoint.}\label{tab:GICO-3d-low-nfe-midpoint-rk2}\\
\toprule
 & & \multicolumn{2}{c}{\shortstack{NFE=4\\(seen)}} & \multicolumn{2}{c}{\shortstack{NFE=6\\(unseen)}} & \multicolumn{2}{c}{\shortstack{NFE=8\\(seen)}} & \multicolumn{2}{c}{\shortstack{NFE=10\\(unseen)}} \\
\cmidrule(lr){3-4}\cmidrule(lr){5-6}\cmidrule(lr){7-8}\cmidrule(lr){9-10}
Dataset & Clock & rKabsch$\downarrow$ & $U_{\rm comp}\uparrow$ & rKabsch$\downarrow$ & $U_{\rm comp}\uparrow$ & rKabsch$\downarrow$ & $U_{\rm comp}\uparrow$ & rKabsch$\downarrow$ & $U_{\rm comp}\uparrow$ \\
\midrule
\endfirsthead
\caption[]{Continued.}\\
\toprule
 & & \multicolumn{2}{c}{\shortstack{NFE=4\\(seen)}} & \multicolumn{2}{c}{\shortstack{NFE=6\\(unseen)}} & \multicolumn{2}{c}{\shortstack{NFE=8\\(seen)}} & \multicolumn{2}{c}{\shortstack{NFE=10\\(unseen)}} \\
\cmidrule(lr){3-4}\cmidrule(lr){5-6}\cmidrule(lr){7-8}\cmidrule(lr){9-10}
Dataset & Clock & rKabsch$\downarrow$ & $U_{\rm comp}\uparrow$ & rKabsch$\downarrow$ & $U_{\rm comp}\uparrow$ & rKabsch$\downarrow$ & $U_{\rm comp}\uparrow$ & rKabsch$\downarrow$ & $U_{\rm comp}\uparrow$ \\
\midrule
\endhead
\bottomrule
\endfoot
\bottomrule
\endlastfoot
Set 1 & AYS & $1.0020$ & $-0.00532$ & $1.0011$ & $-0.00427$ & $1.0002$ & $-0.00314$ & $1.0012$ & $-0.00371$ \\*
 & GITS & $0.9842$ & $+0.00589$ & $0.9784$ & $+0.00981$ & $0.9811$ & $+0.00664$ & $0.9819$ & $+0.00549$ \\*
 & OTS & $1.0057$ & $-0.01853$ & $1.0019$ & $-0.00931$ & $1.0011$ & $-0.00535$ & $1.0006$ & $-0.00386$ \\*
 & Late-$p$ & $1.0001$ & $-0.01930$ & $0.9994$ & $-0.01165$ & $0.9982$ & $-0.00679$ & $0.9991$ & $-0.00466$ \\*
 & FlowTS & $\underline{0.9833}$ & $\underline{+0.00742}$ & $\mathbf{0.9758}$ & $\underline{+0.01581}$ & $\underline{0.9715}$ & $\underline{+0.02434}$ & $\underline{0.9712}$ & $\underline{+0.02475}$ \\*
 & GICO & $\mathbf{0.9762}$ & $\mathbf{+0.03165}$ & $\underline{0.9761}$ & $\mathbf{+0.03365}$ & $\mathbf{0.9576}$ & $\mathbf{+0.04967}$ & $\mathbf{0.9593}$ & $\mathbf{+0.04858}$ \\
\midrule
Set 2 & AYS & $1.0012$ & $-0.00370$ & $1.0002$ & $-0.00294$ & $1.0001$ & $-0.00437$ & $1.0005$ & $-0.00240$ \\*
 & GITS & $\underline{0.9783}$ & $\underline{+0.01074}$ & $\underline{0.9722}$ & $+0.01321$ & $\underline{0.9765}$ & $+0.00756$ & $\underline{0.9793}$ & $+0.00519$ \\*
 & OTS & $1.0033$ & $-0.01513$ & $1.0015$ & $-0.00848$ & $1.0009$ & $-0.00494$ & $0.9977$ & $-0.00117$ \\*
 & Late-$p$ & $0.9949$ & $-0.01435$ & $0.9959$ & $-0.00931$ & $0.9968$ & $-0.00637$ & $0.9977$ & $-0.00339$ \\*
 & FlowTS & $0.9788$ & $+0.01011$ & $\mathbf{0.9701}$ & $\underline{+0.01808}$ & $\mathbf{0.9681}$ & $\underline{+0.02182}$ & $\mathbf{0.9670}$ & $\underline{+0.02411}$ \\*
 & GICO & $\mathbf{0.9739}$ & $\mathbf{+0.02543}$ & $0.9758$ & $\mathbf{+0.02101}$ & $0.9798$ & $\mathbf{+0.03544}$ & $0.9837$ & $\mathbf{+0.03049}$ \\
\midrule
Set 3 & AYS & $1.0019$ & $-0.00533$ & $1.0012$ & $-0.00323$ & $0.9998$ & $-0.00292$ & $1.0014$ & $-0.00326$ \\*
 & GITS & $\underline{0.9855}$ & $+0.00331$ & $\mathbf{0.9781}$ & $+0.01225$ & $0.9711$ & $+0.00885$ & $0.9753$ & $+0.00505$ \\*
 & OTS & $1.0040$ & $-0.01707$ & $1.0031$ & $-0.00840$ & $0.9986$ & $-0.00381$ & $0.9999$ & $-0.00392$ \\*
 & Late-$p$ & $1.0000$ & $-0.01923$ & $0.9987$ & $-0.01002$ & $0.9908$ & $-0.00253$ & $0.9959$ & $-0.00448$ \\*
 & FlowTS & $\mathbf{0.9844}$ & $\underline{+0.00511}$ & $\underline{0.9787}$ & $\underline{+0.01428}$ & $\underline{0.9613}$ & $\underline{+0.02724}$ & $\mathbf{0.9620}$ & $\underline{+0.02626}$ \\*
 & GICO & $0.9864$ & $\mathbf{+0.02814}$ & $0.9874$ & $\mathbf{+0.02524}$ & $\mathbf{0.9612}$ & $\mathbf{+0.05214}$ & $\underline{0.9634}$ & $\mathbf{+0.05095}$ \\
\end{longtable}
\endgroup

\begingroup
\setlength{\tabcolsep}{2pt}
\setlength{\LTcapwidth}{\linewidth}
\renewcommand{\arraystretch}{0.9}
\begin{longtable}{@{}>{\small}l>{\small}l>{\small}r>{\small}r>{\small}r>{\small}r>{\small}r>{\small}r>{\small}r>{\small}r@{}}
\caption{Low-NFE continuous 3D results for variable-step AB2 at the final 20k checkpoint.}\label{tab:GICO-3d-low-nfe-ab2}\\
\toprule
 & & \multicolumn{2}{c}{\shortstack{NFE=4\\(seen)}} & \multicolumn{2}{c}{\shortstack{NFE=6\\(unseen)}} & \multicolumn{2}{c}{\shortstack{NFE=8\\(seen)}} & \multicolumn{2}{c}{\shortstack{NFE=10\\(unseen)}} \\
\cmidrule(lr){3-4}\cmidrule(lr){5-6}\cmidrule(lr){7-8}\cmidrule(lr){9-10}
Dataset & Clock & rKabsch$\downarrow$ & $U_{\rm comp}\uparrow$ & rKabsch$\downarrow$ & $U_{\rm comp}\uparrow$ & rKabsch$\downarrow$ & $U_{\rm comp}\uparrow$ & rKabsch$\downarrow$ & $U_{\rm comp}\uparrow$ \\
\midrule
\endfirsthead
\caption[]{Continued.}\\
\toprule
 & & \multicolumn{2}{c}{\shortstack{NFE=4\\(seen)}} & \multicolumn{2}{c}{\shortstack{NFE=6\\(unseen)}} & \multicolumn{2}{c}{\shortstack{NFE=8\\(seen)}} & \multicolumn{2}{c}{\shortstack{NFE=10\\(unseen)}} \\
\cmidrule(lr){3-4}\cmidrule(lr){5-6}\cmidrule(lr){7-8}\cmidrule(lr){9-10}
Dataset & Clock & rKabsch$\downarrow$ & $U_{\rm comp}\uparrow$ & rKabsch$\downarrow$ & $U_{\rm comp}\uparrow$ & rKabsch$\downarrow$ & $U_{\rm comp}\uparrow$ & rKabsch$\downarrow$ & $U_{\rm comp}\uparrow$ \\
\midrule
\endhead
\bottomrule
\endfoot
\bottomrule
\endlastfoot
Set 1 & AYS & $0.9949$ & $-0.00519$ & $0.9945$ & $-0.00267$ & $0.9964$ & $-0.00269$ & $0.9958$ & $+0.00001$ \\*
 & GITS & $\underline{0.8909}$ & $\underline{+0.11678}$ & $\underline{0.8805}$ & $\underline{+0.11991}$ & $0.9083$ & $+0.06716$ & $0.9269$ & $+0.05090$ \\*
 & OTS & $0.9859$ & $-0.00216$ & $0.9876$ & $-0.00255$ & $0.9965$ & $-0.00135$ & $0.9959$ & $+0.00063$ \\*
 & Late-$p$ & $0.9508$ & $+0.01782$ & $0.9657$ & $+0.00875$ & $0.9745$ & $+0.00558$ & $0.9826$ & $+0.00302$ \\*
 & FlowTS & $0.9270$ & $+0.07074$ & $0.9448$ & $+0.05013$ & $\underline{0.9007}$ & $\underline{+0.11235}$ & $\underline{0.9099}$ & $\underline{+0.10634}$ \\*
 & GICO & $\mathbf{0.8857}$ & $\mathbf{+0.13216}$ & $\mathbf{0.8675}$ & $\mathbf{+0.15542}$ & $\mathbf{0.8548}$ & $\mathbf{+0.17250}$ & $\mathbf{0.8509}$ & $\mathbf{+0.17833}$ \\
\midrule
Set 2 & AYS & $0.9927$ & $-0.00261$ & $0.9944$ & $-0.00147$ & $0.9942$ & $-0.00137$ & $0.9949$ & $+0.00107$ \\*
 & GITS & $\underline{0.8896}$ & $\underline{+0.10977}$ & $\underline{0.8794}$ & $\underline{+0.11549}$ & $\underline{0.9057}$ & $+0.06221$ & $\underline{0.9228}$ & $+0.05169$ \\*
 & OTS & $0.9838$ & $-0.00029$ & $0.9867$ & $+0.00006$ & $0.9950$ & $-0.00103$ & $0.9962$ & $-0.00064$ \\*
 & Late-$p$ & $0.9483$ & $+0.01908$ & $0.9631$ & $+0.01157$ & $0.9718$ & $+0.00714$ & $0.9782$ & $+0.00590$ \\*
 & FlowTS & $0.9551$ & $+0.04716$ & $0.9703$ & $+0.03855$ & $0.9290$ & $\underline{+0.07259}$ & $0.9371$ & $\underline{+0.06621}$ \\*
 & GICO & $\mathbf{0.8854}$ & $\mathbf{+0.12189}$ & $\mathbf{0.8680}$ & $\mathbf{+0.14612}$ & $\mathbf{0.8575}$ & $\mathbf{+0.15569}$ & $\mathbf{0.8533}$ & $\mathbf{+0.16241}$ \\
\midrule
Set 3 & AYS & $0.9924$ & $-0.00355$ & $0.9939$ & $-0.00266$ & $0.9938$ & $-0.00105$ & $0.9939$ & $+0.00246$ \\*
 & GITS & $\underline{0.8887}$ & $\underline{+0.11614}$ & $\underline{0.8774}$ & $\underline{+0.11816}$ & $0.9017$ & $+0.06270$ & $0.9199$ & $+0.05115$ \\*
 & OTS & $0.9824$ & $-0.00074$ & $0.9845$ & $-0.00179$ & $0.9954$ & $-0.00066$ & $0.9953$ & $+0.00117$ \\*
 & Late-$p$ & $0.9467$ & $+0.01741$ & $0.9609$ & $+0.00825$ & $0.9697$ & $+0.00638$ & $0.9780$ & $+0.00528$ \\*
 & FlowTS & $0.9134$ & $+0.08822$ & $0.9331$ & $+0.06480$ & $\underline{0.8684}$ & $\underline{+0.12907}$ & $\underline{0.8702}$ & $\underline{+0.13270}$ \\*
 & GICO & $\mathbf{0.8845}$ & $\mathbf{+0.13312}$ & $\mathbf{0.8655}$ & $\mathbf{+0.15553}$ & $\mathbf{0.8514}$ & $\mathbf{+0.16459}$ & $\mathbf{0.8475}$ & $\mathbf{+0.17154}$ \\
\end{longtable}
\endgroup

\subsection{Primary low-resolution image results}
\label{app:full-image-results}
Tab.~\ref{tab:full-images} expands the primary KID-supervised image comparison in Sec.~\ref{sec:low-nfe-performance}. SharpEuler and stochastic GICO are shown separately from the fixed-reference envelope.
\begingroup
\setlength{\LTcapwidth}{\linewidth}
\setlength{\tabcolsep}{4pt}
\renewcommand{\arraystretch}{0.9}
\begin{longtable}{@{}>{\small}l>{\small}l>{\small}r>{\small}r>{\small}r>{\small}r@{}}
\caption{Image metrics (50k samples, Euler, five seeds): reference/SharpEuler and deterministic/stochastic GICO. Bold/underline mark best/second-best; ties share ranks.}\label{tab:full-images}\\
\toprule
NFE & Clock & FID50k$\downarrow$ & IS mean$\uparrow$ & Precision$\uparrow$ & Recall$\uparrow$ \\
\midrule
\endfirsthead
\caption[]{Continued.}\\
\toprule
NFE & Clock & FID50k$\downarrow$ & IS mean$\uparrow$ & Precision$\uparrow$ & Recall$\uparrow$ \\
\midrule
\endhead
\bottomrule
\endfoot
\bottomrule
\endlastfoot
\midrule\multicolumn{6}{@{}l}{\textbf{CIFAR-10 RF++}}\\*
2 (seen) & Best reference & 2.466 & $\underline{9.639}$ & $\underline{0.677}$ & $\underline{0.602}$ \\*
 & SharpEuler & $\underline{2.438}$ & 9.584 & $\underline{0.677}$ & $\underline{0.602}$ \\*
 & GICO (deterministic) & $\mathbf{2.402}$ & $\mathbf{9.888}$ & 0.675 & $\mathbf{0.606}$ \\*
 & GICO (stochastic) & 2.478 & 9.594 & $\mathbf{0.680}$ & 0.601 \\
4 (unseen) & Best reference & 2.290 & 9.667 & $\mathbf{0.679}$ & 0.603 \\*
 & SharpEuler & $\underline{2.225}$ & $\mathbf{9.688}$ & 0.676 & $\mathbf{0.607}$ \\*
 & GICO (deterministic) & $\mathbf{2.218}$ & 9.670 & 0.674 & $\underline{0.606}$ \\*
 & GICO (stochastic) & 2.266 & $\underline{9.676}$ & $\underline{0.678}$ & $\underline{0.606}$ \\
8 (seen) & Best reference & 2.215 & 9.711 & $\underline{0.675}$ & $\underline{0.609}$ \\*
 & SharpEuler & $\underline{2.187}$ & $\underline{9.748}$ & $\mathbf{0.678}$ & 0.608 \\*
 & GICO (deterministic) & 2.210 & $\mathbf{9.909}$ & 0.674 & $\mathbf{0.619}$ \\*
 & GICO (stochastic) & $\mathbf{2.002}$ & 9.736 & $\mathbf{0.678}$ & 0.607 \\
\midrule\multicolumn{6}{@{}l}{\textbf{CIFAR-10 EDM-VE$\to$RF}}\\*
2 (seen) & Best reference & 128.943 & 3.368 & $\mathbf{0.365}$ & 0.121 \\*
 & SharpEuler & $\underline{124.802}$ & $\underline{3.819}$ & 0.322 & $\mathbf{0.128}$ \\*
 & GICO (deterministic) & $\mathbf{121.247}$ & $\mathbf{3.837}$ & $\underline{0.337}$ & $\mathbf{0.128}$ \\*
 & GICO (stochastic) & 130.765 & 3.584 & 0.311 & $\underline{0.124}$ \\
4 (unseen) & Best reference & 41.955 & 6.883 & 0.492 & $\underline{0.324}$ \\*
 & SharpEuler & $\underline{39.913}$ & $\mathbf{6.984}$ & $\mathbf{0.501}$ & $\underline{0.324}$ \\*
 & GICO (deterministic) & $\mathbf{39.542}$ & $\underline{6.950}$ & $\underline{0.500}$ & $\mathbf{0.328}$ \\*
 & GICO (stochastic) & 49.015 & 6.473 & 0.471 & 0.308 \\
8 (seen) & Best reference & 15.450 & 8.323 & 0.593 & 0.480 \\*
 & SharpEuler & $\underline{14.568}$ & $\underline{8.355}$ & $\underline{0.602}$ & $\mathbf{0.490}$ \\*
 & GICO (deterministic) & $\mathbf{14.244}$ & $\mathbf{8.359}$ & $\mathbf{0.606}$ & $\underline{0.489}$ \\*
 & GICO (stochastic) & 18.303 & 8.161 & 0.581 & 0.478 \\
\midrule\multicolumn{6}{@{}l}{\textbf{ImageNet-64 RF++}}\\*
2 (seen) & Best reference & $\underline{3.655}$ & 42.905 & $\underline{0.665}$ & $\underline{0.630}$ \\*
 & SharpEuler & 4.531 & 42.382 & 0.664 & 0.628 \\*
 & GICO (deterministic) & $\mathbf{3.334}$ & $\mathbf{43.623}$ & 0.663 & $\mathbf{0.631}$ \\*
 & GICO (stochastic) & 3.661 & $\underline{43.233}$ & $\mathbf{0.668}$ & 0.625 \\
4 (unseen) & Best reference & 3.324 & 43.233 & 0.668 & $\mathbf{0.633}$ \\*
 & SharpEuler & 4.187 & 42.381 & $\underline{0.671}$ & $\underline{0.631}$ \\*
 & GICO (deterministic) & $\underline{3.061}$ & $\mathbf{44.047}$ & $\mathbf{0.678}$ & $\underline{0.631}$ \\*
 & GICO (stochastic) & $\mathbf{2.986}$ & $\underline{44.024}$ & 0.670 & $\underline{0.631}$ \\
8 (seen) & Best reference & 3.200 & 43.731 & 0.671 & $\underline{0.634}$ \\*
 & SharpEuler & 4.070 & 42.333 & $\underline{0.673}$ & 0.631 \\*
 & GICO (deterministic) & $\mathbf{2.930}$ & $\mathbf{45.881}$ & $\mathbf{0.690}$ & $\mathbf{0.642}$ \\*
 & GICO (stochastic) & $\underline{3.192}$ & $\underline{44.199}$ & 0.670 & 0.631 \\
\midrule\multicolumn{6}{@{}l}{\textbf{ImageNet-64 EDM-VE$\to$RF}}\\*
2 (seen) & Best reference & 174.098 & $\underline{4.299}$ & $\mathbf{0.257}$ & $\underline{0.068}$ \\*
 & SharpEuler & 186.759 & 3.620 & 0.129 & 0.036 \\*
 & GICO (deterministic) & $\mathbf{152.510}$ & $\mathbf{5.794}$ & $\underline{0.255}$ & $\mathbf{0.099}$ \\*
 & GICO (stochastic) & $\underline{172.350}$ & 4.060 & 0.202 & 0.044 \\
4 (unseen) & Best reference & $\underline{59.235}$ & $\underline{15.191}$ & 0.246 & 0.341 \\*
 & SharpEuler & 89.421 & 9.967 & $\underline{0.262}$ & 0.246 \\*
 & GICO (deterministic) & $\mathbf{43.718}$ & $\mathbf{17.326}$ & $\mathbf{0.280}$ & $\underline{0.353}$ \\*
 & GICO (stochastic) & 74.732 & 11.956 & $\underline{0.262}$ & $\mathbf{0.373}$ \\
8 (seen) & Best reference & 21.820 & 28.146 & 0.452 & 0.497 \\*
 & SharpEuler & 23.047 & $\underline{28.160}$ & $\underline{0.481}$ & $\underline{0.523}$ \\*
 & GICO (deterministic) & $\mathbf{15.077}$ & $\mathbf{32.449}$ & $\mathbf{0.531}$ & $\mathbf{0.539}$ \\*
 & GICO (stochastic) & $\underline{21.507}$ & 24.545 & 0.430 & 0.519 \\
\end{longtable}
\endgroup

\subsection{Additional teacher-fidelity comparison}
\label{app:teacher-fidelity-comparison}
GICO-TF uses uniform-minus-candidate VGG-LPIPS to high-accuracy outputs of the same frozen generator with matched noise/class pairs. Targets and feature models are fixed across clocks; target pairs and noise panels are split-disjoint. LPIPS is measured on decoded float32 tensors without resizing, clamping, or uint8 conversion. Tab.~\ref{tab:bezierflow_gico_tf} evaluates FID$_{50\mathrm{k}}$ using the shared GICO fitting procedure.

\begin{table}[H]
\centering
\caption{Additional CIFAR-10 teacher-fidelity comparison: FID$_{50\mathrm{k}}$ (lower is better). GICO-TF uses LPIPS supervision and fixes the original field and Euler (RK1) solver; B\'{e}zierFlow is a broader trajectory-optimization reference.}
\label{tab:bezierflow_gico_tf}

\setlength{\tabcolsep}{6pt}
\small
\begin{tabular}{ccccc}
\toprule
NFE
& Base RK1
& LD3 adaptation
& B\'{e}zierFlow
& GICO-TF \\
\midrule
4  & 55.50 & 53.79 & \textbf{23.20} & \underline{48.574} \\
6  & 28.23 & 32.24 & \textbf{14.36} & \underline{23.153} \\
8  & 19.46 & 28.71 & \textbf{10.53} & \underline{16.068} \\
10 & 15.30 & 22.24 & \textbf{8.49}  & \underline{12.324} \\
\bottomrule
\end{tabular}
\end{table}
GICO-TF improves FID over native RK1 and the LD3 adaptation at every evaluated NFE. B\'{e}zierFlow, which also changes the trajectory transformation, achieves the lowest absolute FID.

\subsection{KID-supervised clock optimization on frozen B\'{e}zierFlow}
\label{app:bezier-composition}

This experiment fits KID-supervised GICO at NFEs 4/8/10 and evaluates transfer to NFE 6. The holdout applies to GICO, not B\'{e}zierFlow pretraining. Its independently evaluated baselines are kept separate from the LPIPS comparison in Appx~\ref{app:teacher-fidelity-comparison}.

The Reflow1 EMA field, B\'{e}zierFlow transformation, and its two learned grids are frozen. GICO uses global context and warps both grids by interpolation over normalized node index at its inverse-CDF clock nodes. Uniform recovers the original two-grid sampler. Endpoints, Euler update rule, and realized field-evaluation count stay fixed; only the placement along the frozen grids changes.

\begin{table}[H]
\centering
\caption{
Clock optimization on frozen B\'{e}zierFlow.
GICO uses KID supervision at NFEs 4/8/10 and transfers to the
GICO-held-out NFE 6. Relative change is
$100(\mathrm{FID}_{+\mathrm{GICO}}/
\mathrm{FID}_{\mathrm{frozen}}-1)$;
negative values indicate improvement.
Bold marks the lower FID within each row.
}
\label{tab:bezier-composition}

\setlength{\tabcolsep}{4pt}
\small
\begin{tabular}{clrrr}
\toprule
NFE & GICO budget status
& Frozen B\'{e}zierFlow
& Frozen B\'{e}zierFlow + GICO
& Relative change \\
\midrule
4  & Fitted
& 20.92 & \textbf{16.65} & $-20.4\%$ \\
6  & Transfer
& 12.10 & \textbf{11.01} & $-9.0\%$ \\
8  & Fitted
& 8.33 & \textbf{7.45} & $-10.6\%$ \\
10 & Fitted
& \textbf{6.26} & 7.26 & $+16.0\%$ \\
\bottomrule
\end{tabular}
\end{table}

FID decreases by 9.0--20.4\% at NFEs 4/6/8, including the held-out NFE, but increases by 16.0\% at NFE 10. Composition therefore gives budget-dependent gains rather than a uniform improvement over the frozen sampler.

\section{Diagnostics and Examples}
\label{app:empirical-diagnostics}
The following diagnostics use the NFE splits in Tab.~\ref{tab:protocol-hyperparameters}.

\subsection{Robustness across vector-field maturity and NFE}
\label{app:robustness-maturity-nfe}
\begin{figure}[H]
\centering
\includegraphics[width=\linewidth]{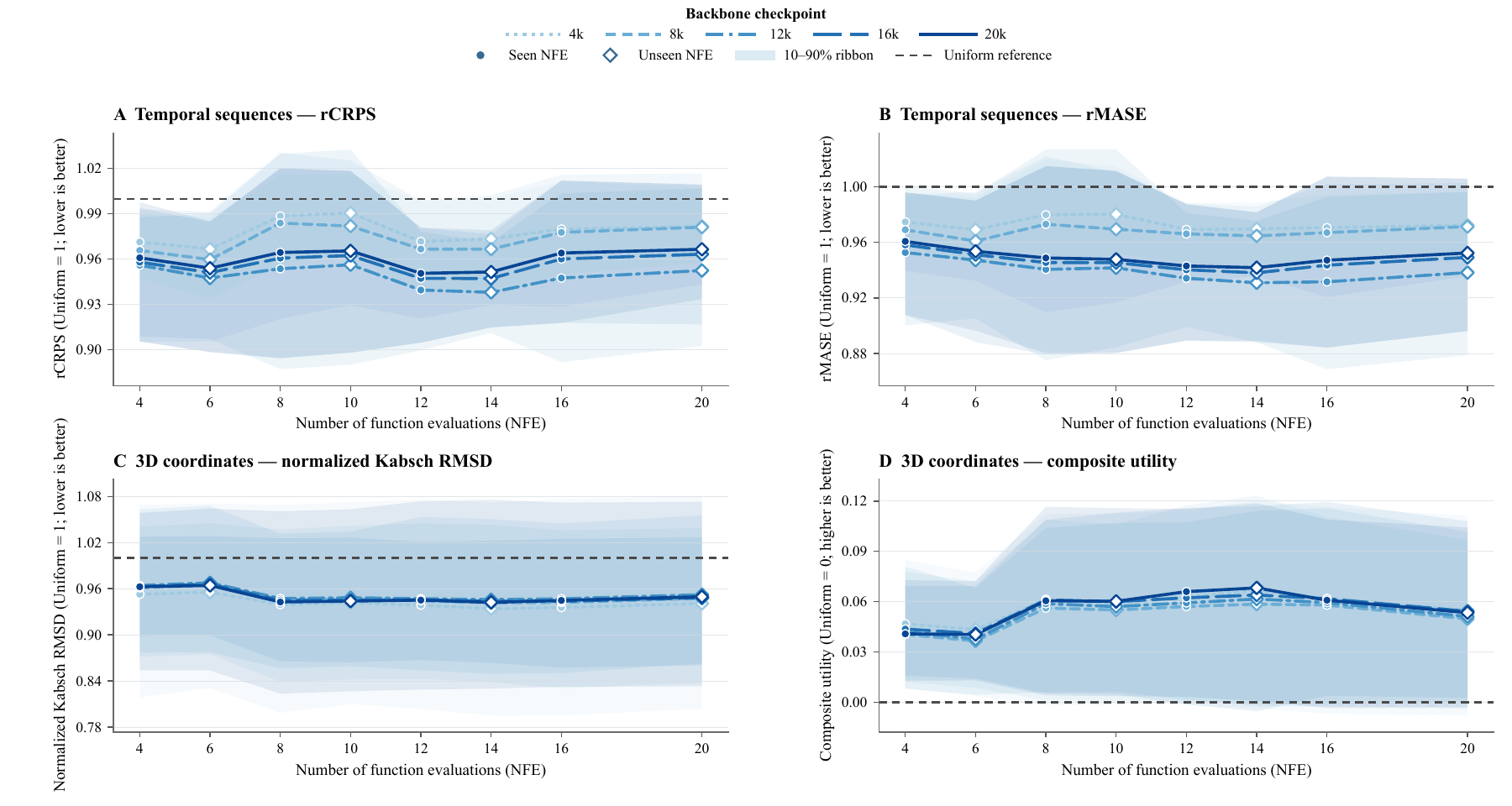}
\caption{Robustness to vector-field maturity and NFE. Curves aggregate matched temporal and continuous 3D cells; the uniform clock is the dashed reference.}
\label{fig:maturity-nfe-robustness}
\end{figure}

Fig.~\ref{fig:maturity-nfe-robustness} compares frozen temporal/3D checkpoints from 4k to 20k steps using the extended NFE split in Tab.~\ref{tab:protocol-hyperparameters}. Circles and diamonds mark seen and held-out NFEs; bands show the 10th--90th percentiles over matched dataset--solver cells. Aggregate effects remain favorable but vary non-monotonically with checkpoint maturity and NFE.

\subsection{Contextwise benefit distributions}
\label{app:contextwise-benefits}
The distributions below show that aggregate improvements coexist with context-level regressions. Solid and dashed curves correspond to the full 256-context panel and the 20\% training-context subset, respectively.

\begin{figure}[H]
\centering
\includegraphics[width=\linewidth]{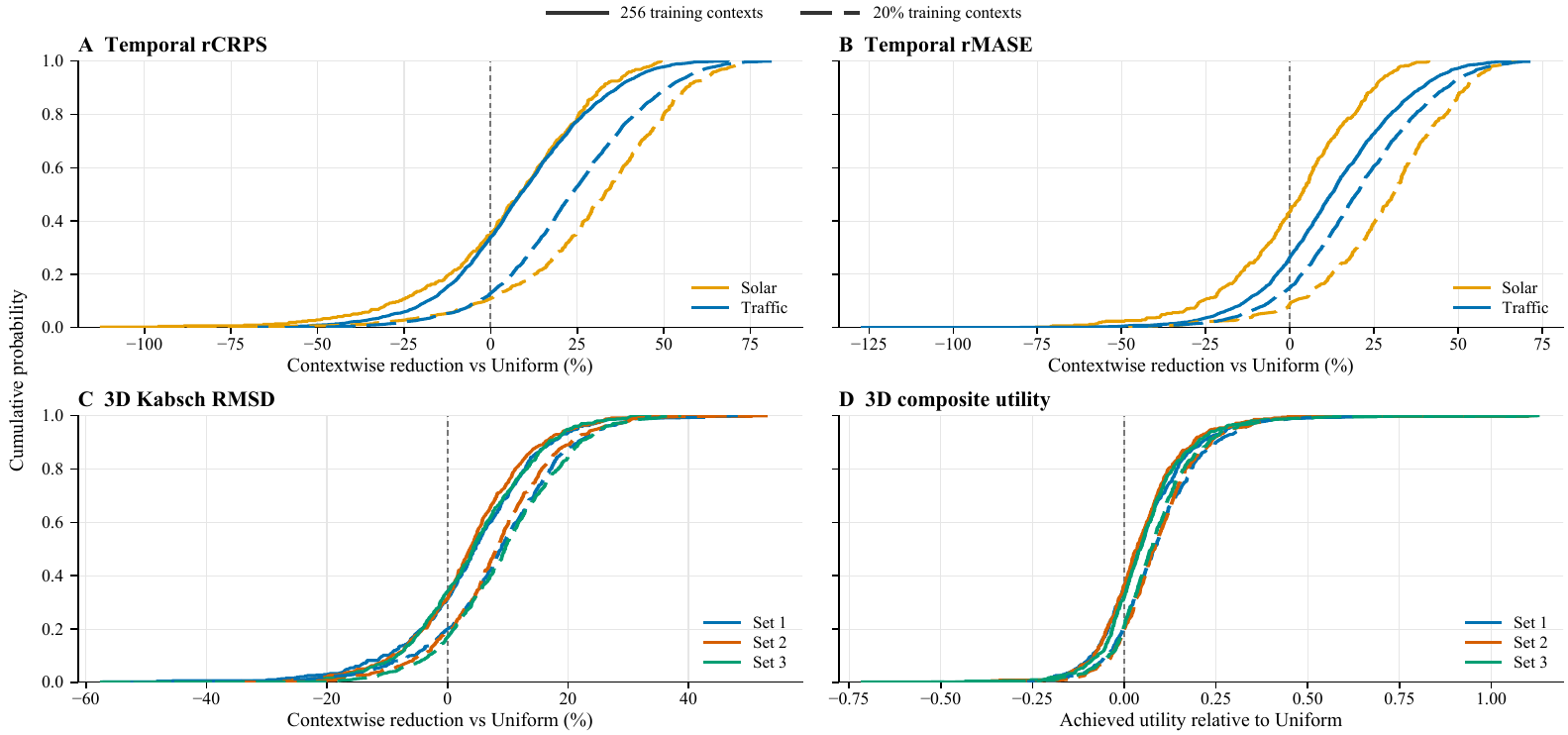}
\caption{Context-wise improvement over uniform with the stochastic policy. Positive values are favorable; negative tails show individual regressions.}
\label{fig:contextwise-summary-appendix}
\end{figure}

\subsection{Density representation and context conditioning}
\label{app:representation-context-ablation}
We ablate density/inverse-CDF placement and context conditioning. \textbf{Direct-grid} predicts padded macro-step nodes, regularizes monotonicity, and projects to pinned, strictly ordered endpoints. \textbf{Context-free} removes temporal/molecular histories and ImageNet classes but retains the shared solver/NFE inputs; CIFAR-10 is already context-free. All variants share supervision, optimization budgets, selection, and locked cells. Ratios to GICO average temporal CRPS/MASE, 3D Kabsch RMSD, and image FID50k.

\begin{table}[H]
\centering

\setlength{\tabcolsep}{3pt}
\caption{Density and context ablations. Ratios to GICO; larger is worse.}
\label{tab:gico-representation-context-ablation}
\small
\begin{tabular}{@{}L{0.25\linewidth}L{0.2\linewidth}L{0.2\linewidth}L{0.29\linewidth}@{}}
\toprule
Ablation mode & Context conditioning & Density representation & Relative metric ratio $\downarrow$ \\
\midrule
GICO & \checkmark & \checkmark & \textbf{1.000} \\
Direct-grid & \checkmark & \ding{56} & 1.300 \\
Context-free & \ding{56} & \checkmark & 1.187\\
Direct-grid + context-free & \ding{56} & \ding{56} & 1.364 \\
\bottomrule
\end{tabular}
\end{table}

\subsection{Deterministic and stochastic causal image policies}
\label{app:image-policy-diagnostics}
\begin{figure}[H]
\centering
\includegraphics[width=0.95\linewidth]{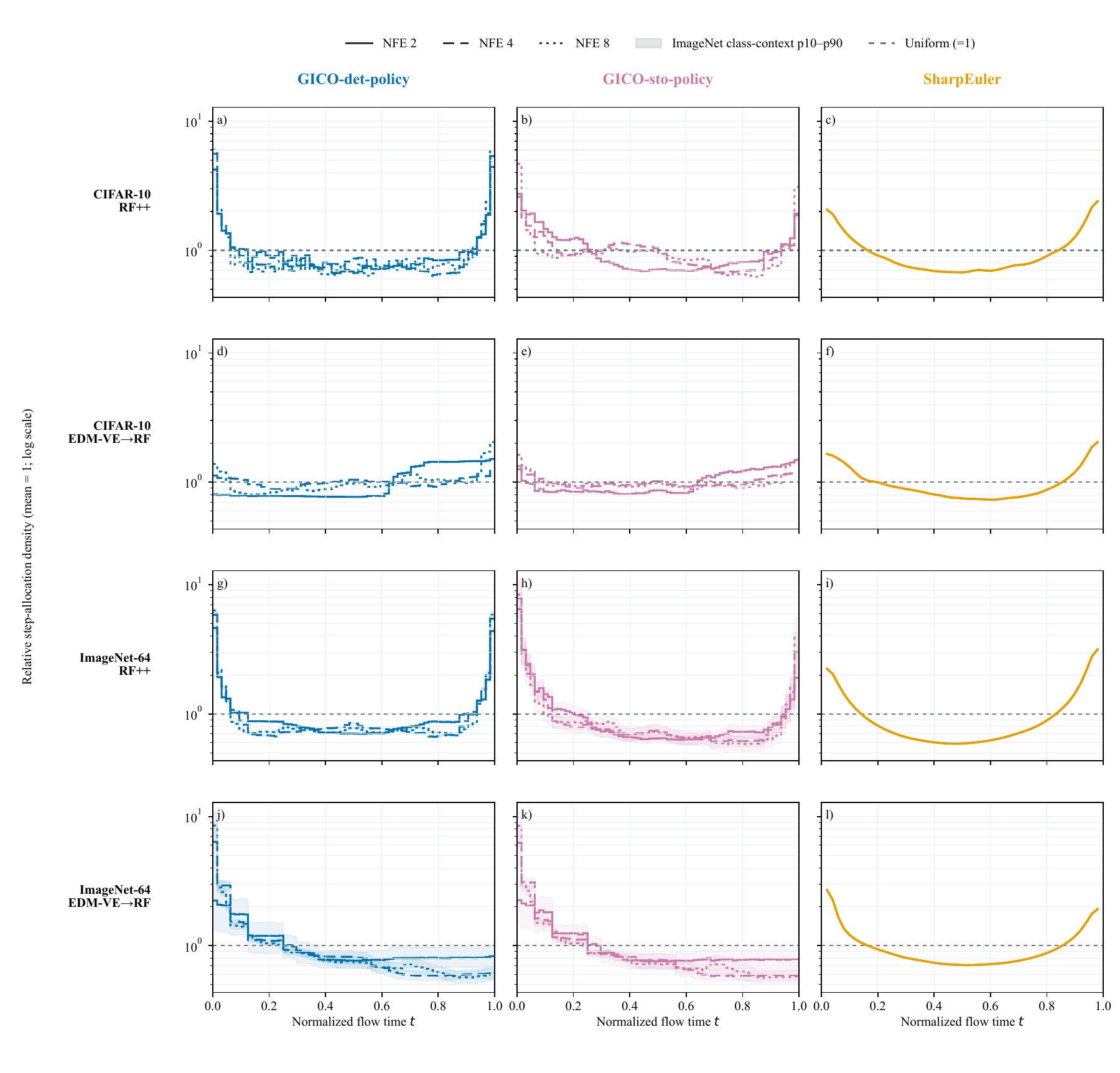}
\caption{Relative step-allocation densities for deterministic GICO, stochastic GICO, and SharpEuler (mean one; log scale). Line style denotes NFE; ImageNet bands show class-context p10--p90 range.}
\label{fig:gico-image-policy-densities}
\end{figure}

Tab.~\ref{tab:gico-policy-distances} compares mean densities and stochastic diversity; most ImageNet variation occurs within classes. Fig.~\ref{fig:gico-image-policy-densities} also shows SharpEuler. Mean-density proximity does not imply identical numerical outputs (Appx~\ref{app:causal-doob-distillation}).

\begingroup
\setlength{\tabcolsep}{2pt}
\setlength{\LTcapwidth}{\linewidth}
\renewcommand{\arraystretch}{0.9}
\begin{longtable}{@{}>{\small}L{91pt}>{\small}r>{\small}r>{\small}r>{\small}r>{\small}r>{\small}r>{\small}r@{}}
\caption{Mean-density proximity and stochastic diversity}\label{tab:gico-policy-distances}\\
\toprule
Dataset / backbone & NFE & TV & Unique & \shortstack{Class\\median} & \shortstack{Mode\\share} & \shortstack{Class\\share} & \shortstack{Block\\share} \\
\midrule
\endfirsthead
\caption[]{Continued.}\\
\toprule
Dataset / backbone & NFE & TV & Unique & \shortstack{Class\\median} & \shortstack{Mode\\share} & \shortstack{Class\\share} & \shortstack{Block\\share} \\
\midrule
\endhead
\bottomrule
\endfoot
\bottomrule
\endlastfoot
\multirow{3}{91pt}{CIFAR-10 / RF++} & 2 & 0.0974539 & 49,999 & -- & 0.004\% & -- & $8.21687 \times 10^{-4}$ \\*
 & 4 & 0.139138  & 50,000 & -- & 0.002\% & -- & $9.24657 \times 10^{-4}$ \\*
 & 8 & 0.125722  & 50,000 & -- & 0.002\% & -- & $1.01372 \times 10^{-3}$ \\
\midrule
\multirow{3}{91pt}{CIFAR-10 / EDM-VE$\to$RF} & 2 & 0.0505711 & 50,000 & -- & 0.002\% & -- & $9.77336 \times 10^{-4}$ \\*
 & 4 & 0.0183775 & 50,000 & -- & 0.002\% & -- & $1.07867 \times 10^{-3}$ \\*
 & 8 & 0.0500309 & 49,999 & -- & 0.004\% & -- & $1.12816 \times 10^{-3}$ \\
\midrule
\multirow{3}{91pt}{ImageNet-64 / RF++} & 2 & 0.122496  & 50,000 & 50 & 0.002\% & 0.0227742 & $7.52392 \times 10^{-4}$ \\*
 & 4 & 0.114418  & 50,000 & 50 & 0.002\% & 0.0232749 & $1.08367 \times 10^{-3}$ \\*
 & 8 & 0.0990331 & 50,000 & 50 & 0.002\% & 0.0238508 & $9.69067 \times 10^{-4}$ \\
\midrule
\multirow{3}{91pt}{ImageNet-64 / EDM-VE$\to$RF} & 2 & 0.013232  & 50,000 & 50 & 0.002\% & 0.160475  & $8.53779 \times 10^{-4}$ \\*
 & 4 & 0.0158727 & 50,000 & 50 & 0.002\% & 0.0761643 & $9.28779 \times 10^{-4}$ \\*
 & 8 & 0.0112978 & 50,000 & 50 & 0.002\% & 0.0611737 & $9.00911 \times 10^{-4}$ \\
\end{longtable}
\par
{\small \begin{minipage}{\linewidth}

TV (total variation) compares cell-mean masses. Unique counts describe 50,000 stochastic mean-one density rows per cell, using nearest-even quantization at $10^{-6}$; all counts are unchanged at $10^{-5}$ and $10^{-7}$. ImageNet class medians are out of 50 draws per class. Class and block shares are separate marginal fractions of variance and are not additive. These statistics describe clock diversity, not image quality.
\end{minipage}\par}
\endgroup

\subsection{Policy latency}
\label{app:policy-latency}
Tabs.~\ref{tab:GICO-policy-latency-temporal-a100}--\ref{tab:gico-policy-latency-t2i-h100} measure policy overhead separately from field latency (Tab.~\ref{tab:backbone-field-latency}). ``Policy'' measures the predictor; ``Complete'' also includes input and context embedding processing and density-to-grid conversion. Stochastic timings include the 63-coordinate causal decoder.

\begingroup
\setlength{\tabcolsep}{2pt}
\setlength{\LTcapwidth}{\linewidth}
\renewcommand{\arraystretch}{0.85}
\begin{longtable}{@{}>{\small}l>{\small}r>{\small}r>{\small}r>{\small}r>{\small}r>{\small}r@{}}
\caption{Temporal/3D deterministic policy latency on NVIDIA A100.}\label{tab:GICO-policy-latency-temporal-a100}\label{tab:GICO-policy-latency-3d-a100}\\
\toprule
\shortstack{Temporal dataset\\/ 3D set} & NFE & \shortstack{Batch 1 (ms)\\Policy} & \shortstack{Batch 1 (ms)\\Complete} & \shortstack{Batch 64 (ms)\\Policy} & \shortstack{Batch 64 (ms)\\Complete} & \shortstack{Batch 64\\samples/s} \\
\midrule
\endfirsthead
\caption[]{Continued.}\\
\toprule
\shortstack{Temporal dataset\\/ 3D set} & NFE & \shortstack{Batch 1 (ms)\\Policy} & \shortstack{Batch 1 (ms)\\Complete} & \shortstack{Batch 64 (ms)\\Policy} & \shortstack{Batch 64 (ms)\\Complete} & \shortstack{Batch 64\\samples/s} \\
\midrule
\endhead
\bottomrule
\endfoot
\bottomrule
\endlastfoot
\multicolumn{7}{c}{Temporal sequences} \\*
\midrule
Solar & 4 & 0.204 & 2.301 & 0.205 & 2.360 & 27,115 \\
Solar & 8 & 0.203 & 2.288 & 0.209 & 2.357 & 27,150 \\
Solar & 12 & 0.204 & 2.299 & 0.209 & 2.337 & 27,388 \\
Solar & 16 & 0.203 & 2.327 & 0.208 & 2.355 & 27,174 \\
Traffic & 4 & 0.202 & 2.320 & 0.207 & 2.348 & 27,257 \\
Traffic & 8 & 0.202 & 2.331 & 0.206 & 2.361 & 27,109 \\
Traffic & 12 & 0.205 & 2.306 & 0.206 & 2.375 & 26,951 \\
Traffic & 16 & 0.206 & 2.285 & 0.207 & 2.342 & 27,328 \\
Weather & 4 & 0.204 & 2.280 & 0.206 & 2.347 & 27,269 \\
Weather & 8 & 0.205 & 2.310 & 0.209 & 2.332 & 27,448 \\
Weather & 12 & 0.204 & 2.312 & 0.208 & 2.349 & 27,245 \\
Weather & 16 & 0.204 & 2.330 & 0.207 & 2.358 & 27,139 \\
\midrule
\multicolumn{7}{c}{Continuous 3D coordinates} \\*
\midrule
Set 1 & 4 & 0.201 & 2.323 & 0.206 & 2.348 & 27,257 \\
Set 1 & 8 & 0.203 & 2.309 & 0.206 & 2.354 & 27,186 \\
Set 1 & 12 & 0.204 & 2.294 & 0.207 & 2.356 & 27,162 \\
Set 1 & 16 & 0.205 & 2.300 & 0.206 & 2.335 & 27,412 \\
Set 2 & 4 & 0.204 & 2.298 & 0.207 & 2.347 & 27,269 \\
Set 2 & 8 & 0.203 & 2.297 & 0.207 & 2.345 & 27,293 \\
Set 2 & 12 & 0.204 & 2.306 & 0.207 & 2.345 & 27,293 \\
Set 2 & 16 & 0.204 & 2.314 & 0.207 & 2.350 & 27,233 \\
Set 3 & 4 & 0.201 & 2.331 & 0.207 & 2.333 & 27,436 \\
Set 3 & 8 & 0.203 & 2.301 & 0.206 & 2.367 & 27,033 \\
Set 3 & 12 & 0.202 & 2.302 & 0.206 & 2.355 & 27,174 \\
Set 3 & 16 & 0.204 & 2.300 & 0.205 & 2.344 & 27,305 \\
\end{longtable}
\endgroup

\begingroup
\setlength{\tabcolsep}{2pt}
\setlength{\LTcapwidth}{\linewidth}
\renewcommand{\arraystretch}{0.85}
\begin{longtable}{>{\small}l>{\small}l>{\small}r>{\small}r>{\small}r>{\small}r>{\small}r}
\caption{Image deterministic policy latency on NVIDIA A100.}\label{tab:GICO-policy-latency-image-a100}\\
\toprule
    & & \multicolumn{2}{c}{Batch 1 latency (ms)}
      & \multicolumn{2}{c}{Batch 64 latency (ms)}
      & \multicolumn{1}{c}{Batch 64} \\
    \cmidrule(lr){3-4}\cmidrule(lr){5-6}
    Dataset / backbone & NFE & Policy & Complete & Policy & Complete & samples/s \\
    \midrule
\endfirsthead
\caption[]{Continued.}\\
\toprule
    & & \multicolumn{2}{c}{Batch 1 latency (ms)}
      & \multicolumn{2}{c}{Batch 64 latency (ms)}
      & \multicolumn{1}{c}{Batch 64} \\
    \cmidrule(lr){3-4}\cmidrule(lr){5-6}
    Dataset / backbone & NFE & Policy & Complete & Policy & Complete & samples/s \\
    \midrule
\endhead
\bottomrule
\endfoot
\bottomrule
\endlastfoot
CIFAR-10 RF++    & 2 & 0.231 & 0.451 & 0.231 & 0.454 & 141,084 \\
    CIFAR-10 RF++    & 4 & 0.232 & 0.457 & 0.230 & 0.468 & 136,761 \\
    CIFAR-10 RF++    & 8 & 0.234 & 0.457 & 0.234 & 0.466 & 137,363 \\
    \addlinespace[1pt]
    CIFAR-10 EDM-VE$\to$RF    & 2 & 0.230 & 0.445 & 0.232 & 0.454 & 141,084 \\
    CIFAR-10 EDM-VE$\to$RF    & 4 & 0.230 & 0.463 & 0.233 & 0.466 & 137,363 \\
    CIFAR-10 EDM-VE$\to$RF    & 8 & 0.240 & 0.449 & 0.236 & 0.466 & 137,363 \\
    \addlinespace[1pt]
    ImageNet-64 RF++ & 2 & 1.083 & 2.495 & 1.097 & 2.521 & 25,386 \\
    ImageNet-64 RF++ & 4 & 1.081 & 2.487 & 1.094 & 2.561 & 24,990 \\
    ImageNet-64 RF++ & 8 & 1.071 & 2.490 & 1.092 & 2.522 & 25,376 \\
    \addlinespace[1pt]
    ImageNet-64 EDM-VE$\to$RF & 2 & 1.114 & 2.607 & 1.132 & 2.619 & 24,433 \\
    ImageNet-64 EDM-VE$\to$RF & 4 & 1.123 & 2.583 & 1.156 & 2.630 & 24,338 \\
    ImageNet-64 EDM-VE$\to$RF & 8 & 1.127 & 2.586 & 1.146 & 2.648 & 24,169 \\
\end{longtable}
\endgroup
\begingroup
\setlength{\tabcolsep}{2pt}
\setlength{\LTcapwidth}{\linewidth}
\renewcommand{\arraystretch}{0.85}
\begin{longtable}{>{\small}l>{\small}l>{\small}r>{\small}r>{\small}r>{\small}r>{\small}r}
\caption{Text-to-image policy latency on NVIDIA H100, averaged over NFEs 4/6/8.}\label{tab:gico-policy-latency-t2i-h100}\\
\toprule
    & & \multicolumn{2}{c}{Batch 1 latency (ms)}
      & \multicolumn{2}{c}{Batch 64 latency (ms)}
      & \multicolumn{1}{c}{Batch 64} \\
    \cmidrule(lr){3-4}\cmidrule(lr){5-6}
    Backbone & Policy & Policy & Complete
      & Policy & Complete & clocks/s \\
    \midrule
\endfirsthead
\caption[]{Continued.}\\
\toprule
    & & \multicolumn{2}{c}{Batch 1 latency (ms)}
      & \multicolumn{2}{c}{Batch 64 latency (ms)}
      & \multicolumn{1}{c}{Batch 64} \\
    \cmidrule(lr){3-4}\cmidrule(lr){5-6}
    Backbone & Policy & Policy & Complete
      & Policy & Complete & clocks/s \\
    \midrule
\endhead
\bottomrule
\endfoot
\bottomrule
\endlastfoot
SANA  & Deterministic & 0.90  & 1.28
          & 0.92  & 13.56 & 4,721 \\
    SANA  & Stochastic    & 75.69 & 76.49
          & 78.01 & 90.37 & 708 \\
    \addlinespace[1pt]
    SD1.5 & Deterministic & 0.90  & 1.27
          & 0.92  & 13.39 & 4,781 \\
    SD1.5 & Stochastic    & 75.75 & 76.30
          & 78.05 & 90.82 & 705 \\
\end{longtable}
\endgroup

\begingroup
\setlength{\tabcolsep}{2pt}
\setlength{\LTcapwidth}{\linewidth}
\renewcommand{\arraystretch}{0.9}
\begin{longtable}{@{}>{\small}l>{\small}r>{\small}r>{\small}r>{\small}r@{}}
\caption{Frozen-field latency on NVIDIA A100; 3D means use 43/43/42 members.}\label{tab:backbone-field-latency}\label{tab:temporal-backbone-field-latency}\label{tab:molecule-backbone-field-latency}\\
\toprule
Dataset & NFE & Batch 1 (ms) & Batch 64 (ms) & Batch 64 samples/s \\
\midrule
\endfirsthead
\caption[]{Continued.}\\
\toprule
Dataset & NFE & Batch 1 (ms) & Batch 64 (ms) & Batch 64 samples/s \\
\midrule
\endhead
\bottomrule
\endfoot
\bottomrule
\endlastfoot
\multicolumn{5}{c}{\textbf{(a) Temporal sequences}} \\
\midrule

Solar   & 4  & 15.645 & 241.369 & 265.2 \\
Solar   & 8  & 31.289 & 482.738 & 132.6 \\
Solar   & 12 & 46.934 & 724.107 & 88.4 \\
Solar   & 16 & 62.579 & 965.476 & 66.3 \\
\addlinespace[1pt]
Traffic & 4  & 15.821 & 31.644  & 2{,}022.5 \\
Traffic & 8  & 31.642 & 63.287  & 1{,}011.3 \\
Traffic & 12 & 47.462 & 94.931  & 674.2 \\
Traffic & 16 & 63.283 & 126.575 & 505.6 \\
\addlinespace[1pt]
Weather & 4  & 15.641 & 16.476 & 3{,}884.4 \\
Weather & 8  & 31.281 & 32.952 & 1{,}942.2 \\
Weather & 12 & 46.922 & 49.428 & 1{,}294.8 \\
Weather & 16 & 62.562 & 65.905 & 971.1 \\

\midrule
\multicolumn{5}{c}{\textbf{(b) Continuous 3D coordinates}} \\
\midrule

Set 1 & 4  & 15.632 & 17.363 & 3{,}686.1 \\
Set 1 & 8  & 31.265 & 34.725 & 1{,}843.0 \\
Set 1 & 12 & 46.897 & 52.088 & 1{,}228.7 \\
Set 1 & 16 & 62.530 & 69.450 & 921.5 \\
\addlinespace[1pt]
Set 2 & 4  & 15.685 & 17.403 & 3{,}677.6 \\
Set 2 & 8  & 31.370 & 34.805 & 1{,}838.8 \\
Set 2 & 12 & 47.055 & 52.208 & 1{,}225.9 \\
Set 2 & 16 & 62.740 & 69.610 & 919.4 \\
\addlinespace[1pt]
Set 3 & 4  & 15.624 & 17.199 & 3{,}721.1 \\
Set 3 & 8  & 31.249 & 34.398 & 1{,}860.6 \\
Set 3 & 12 & 46.873 & 51.597 & 1{,}240.4 \\
Set 3 & 16 & 62.497 & 68.796 & 930.3 \\
\end{longtable}
\endgroup

\subsection{Matched qualitative examples}
\label{app:matched-comparisons}
\begin{figure}[p]
\centering
\includegraphics[width=0.94\linewidth]{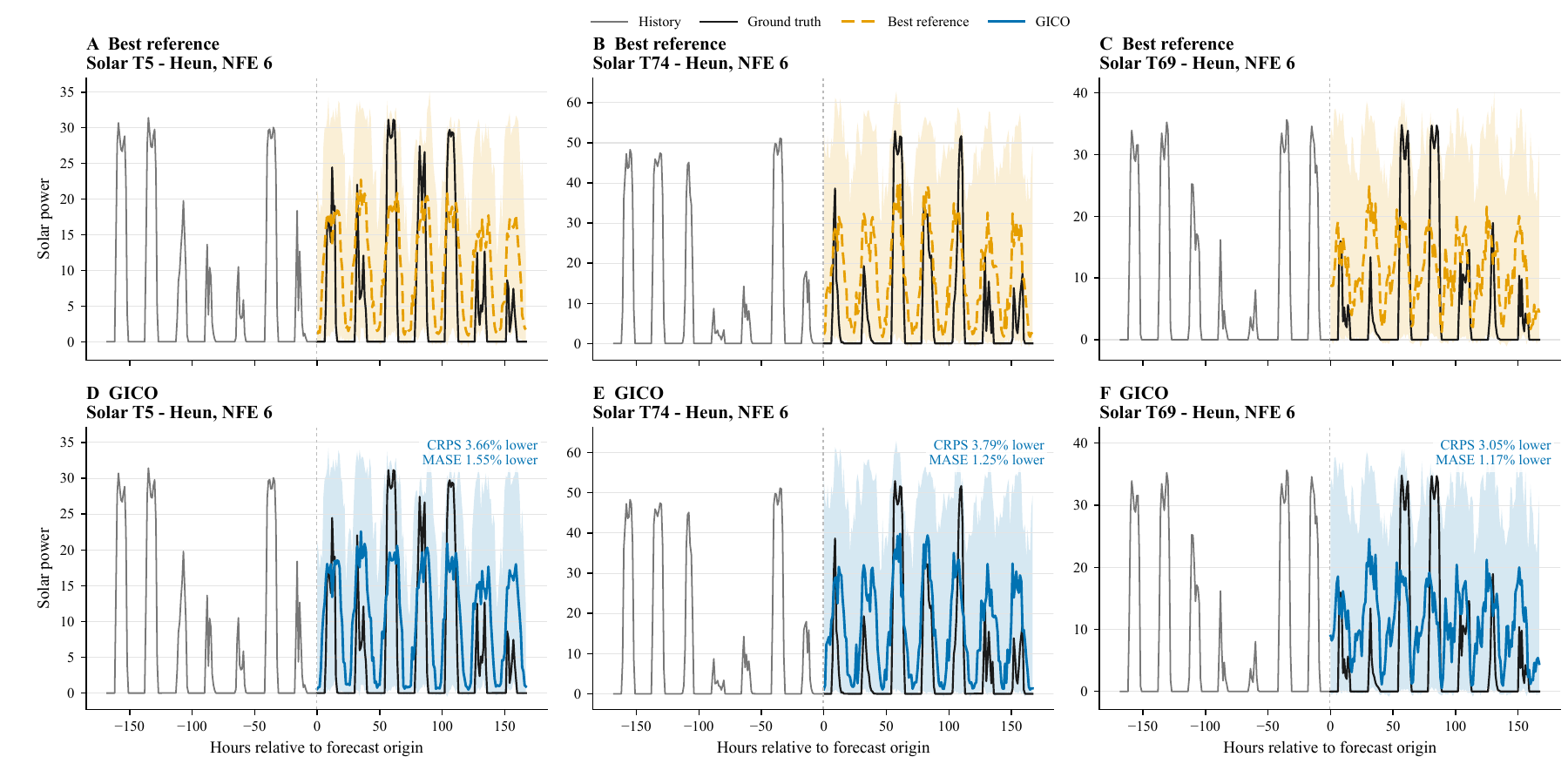}\\
\includegraphics[width=0.94\linewidth]{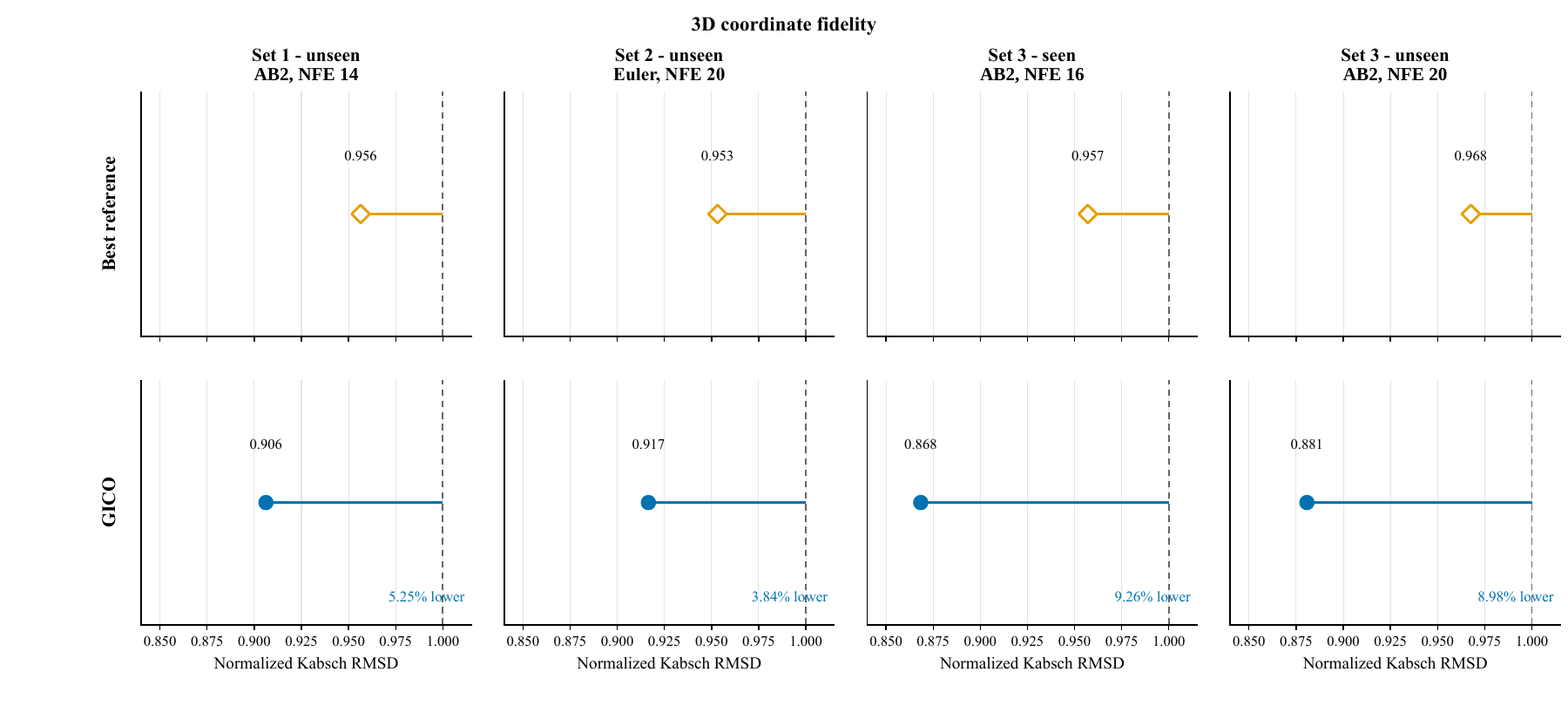}\\
\includegraphics[width=0.94\linewidth]{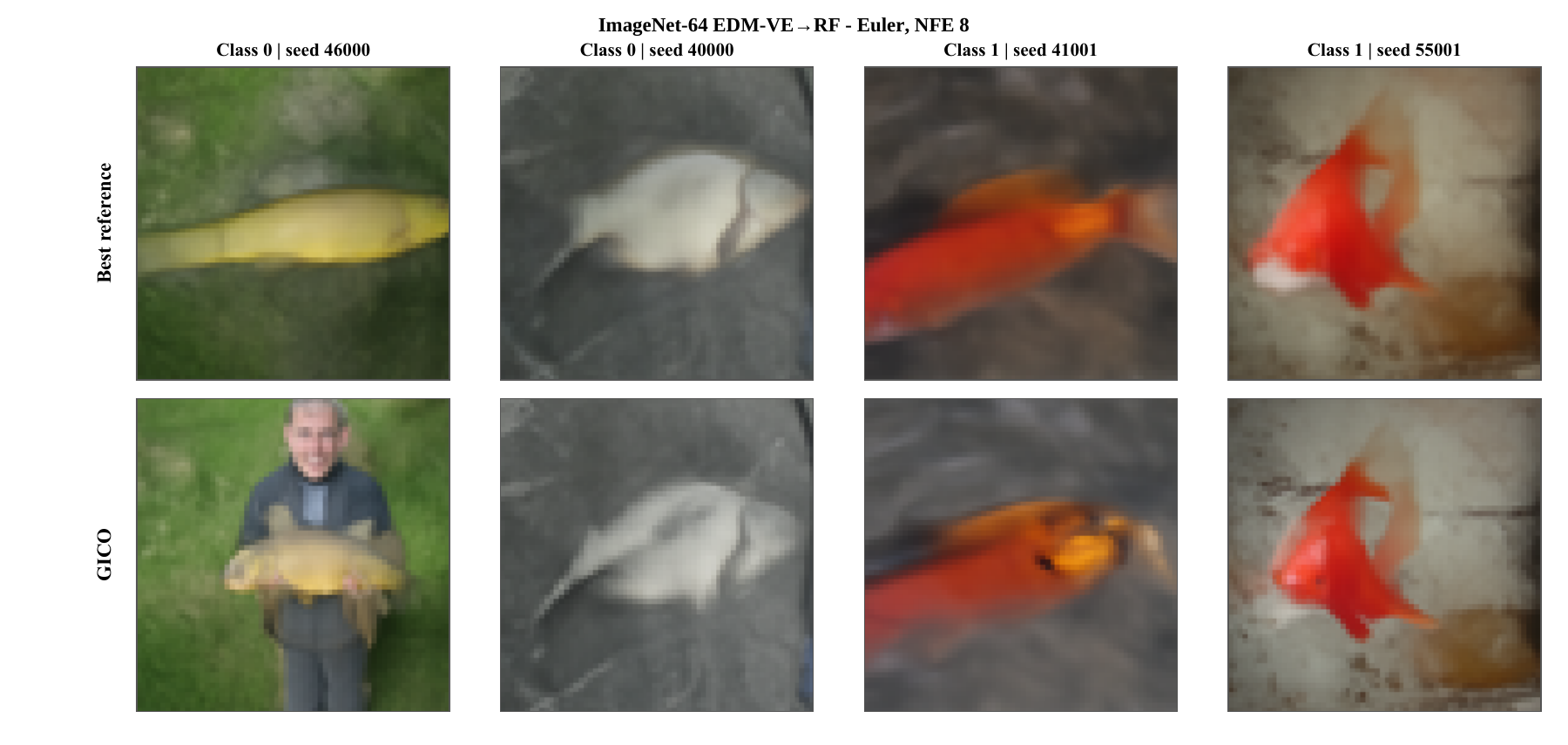}
\caption{Matched comparisons: solar forecasts (Heun NFE 6), 3D coordinates (normalized Kabsch RMSD), and ImageNet-64 EDM-VE$\to$RF (Euler NFE 8). Contexts and source seeds are matched; image columns share the class and noise seed.}
\label{fig:gico-matched-comparisons}
\label{fig:gico-temporal-comparison}
\label{fig:gico-3d-comparison}
\label{fig:gico-imagenet64-comparison}
\end{figure}

Fig.~\ref{fig:gico-matched-comparisons} shows matched examples; the corresponding complete numerical results are in Appx~\ref{app:full-temporal-results}, \ref{app:full-molecular-results}, and \ref{app:full-image-results}. The molecular examples include extended NFEs from Tab.~\ref{tab:protocol-hyperparameters}.

\section{Text-to-Image Experiments}
\label{app:latent-t2i}
The COCO study compares deterministic GICO-global and GICO-prompt using the shared fitting and selection procedure (Appx~\ref{app:hyperparameters}). ImageReward-v1.0 (IR)~\citep{xu2023imagereward} and CLIP-FlanT5-XXL VQAScore (VQA)~\citep{lin2024vqascore} supply fitting rewards and test metrics on disjoint prompts. VQA is a raw score, not benchmark accuracy.

\subsection{Backbones, data, and evaluation protocol}
\label{app:t2i-protocol}
Prompts come from COCO captions~\citep{lin2014coco,chen2015cococaptions}. A seeded caption is selected per source image before context sampling; image IDs define split groups, preventing related captions from crossing fitting, validation, and test boundaries.

\begin{table}[H]
\centering

\setlength{\tabcolsep}{4pt}
\renewcommand{\arraystretch}{1.02}
\caption{Text-to-image backbones and evaluation protocol.}
\label{tab:t2i-protocol}
\small
\begin{tabular}{@{}L{0.20\linewidth}L{0.36\linewidth}L{0.36\linewidth}@{}}
\toprule
Item & SANA experiment & SD1.5 experiment \\
\midrule
Frozen backbone & SANA-600M-512px~\citep{xie2025sana} & SD1.5 EMA~\citep{rombach2022latent} \\
Output & \multicolumn{2}{l}{$512\times512$ pixels.} \\
Solver & Native FlowEuler & Official LD3 iPNDM, order 2 \\
Guidance & CFG~\citep{ho2022cfg} 4.5; PAG disabled & CFG 7.5 \\
Main NFE & \multicolumn{2}{l}{4, 6, 8.} \\
Main methods & Uniform; native; selected fixed; GICO-global; GICO-prompt; BO; clock PG & Uniform; native; selected fixed; GICO-global; GICO-prompt; LD3 \\
Transfer & \multicolumn{2}{l}{GICO fitted at 4/8, evaluated at 6.} \\
Controls & Utility weighting, nested 6/12/25 support, and surrogate top-1 at NFE 6 & same \\
\midrule
Prompt pools & \multicolumn{2}{L{0.74\linewidth}}{Collection: 256 distinct source images, one caption each, split 204/52 for fitting/validation. Locked test: 512 disjoint prompts. Duplicate captions are excluded; observation allowances are in Tab.~\ref{tab:t2i-budget}.} \\
Replication & \multicolumn{2}{L{0.74\linewidth}}{Two matched generation seeds (17011, 94153); three optimizer seeds (3109, 6833, 104729).} \\
Completed test & \multicolumn{2}{L{0.74\linewidth}}{252 runs; 104 distinct method/NFE/budget settings; 258,048 scored images.} \\
\bottomrule
\end{tabular}
\par\smallskip
\begin{minipage}{\linewidth}
Generator, text encoder, VAE, and reward weights stay frozen. NFE counts generator field evaluations, not scorer calls or total time. SD1.5 native and uniform coincide under this iPNDM convention; SANA native uses a shifted schedule.
\end{minipage}
\end{table}

\textbf{Reporting and uncertainty.}
Learned methods report the mean and sample SD of optimizer-run means; fixed clocks have no optimizer SD. Paired effects are raw score differences. Pointwise 95\% intervals use 10,000 prompt-bootstrap resamples (seed 23119) after averaging generation and optimizer seeds. They condition on the fitted runs, do not resample optimizer seeds, and are unadjusted for multiplicity.

\subsection{Reward definition and observation budgets}
\label{app:t2i-reward}
For \(\ell\in\{\mathrm{IR},\mathrm{VQA}\}\), let \(R_\ell\) and \(R_{\ell,\mathrm{uniform}}\) be paired scores averaged over generation repeats. Define
\[
v_\ell=\frac{R_\ell-R_{\ell,\mathrm{uniform}}}{\sigma_\ell},
\qquad \widehat S=\frac{v_{\mathrm{IR}}+v_{\mathrm{VQA}}}{2s_{\mathrm{cal}}}.
\]
Each \(\sigma_\ell\) is the population SD of nonuniform-minus-uniform score differences in eligible fitting evidence, balancing source NFEs. The scalar scale \(s_{\mathrm{cal}}\) follows Appx~\ref{app:rows-settings-candidates}. Both are frozen before fitting and reused for validation and test; tables report raw IR/VQA.

\begin{table}[H]
\centering

\caption{Observation allowances per optimizer run. Transfer combines the allowances at source NFEs 4 and 8.}
\label{tab:t2i-budget}
\small
\begin{tabular}{@{}crr@{}}
\toprule
Budget & Single-NFE allowance & 4/8 transfer allowance \\
\midrule
25\% & 1,600 & 3,200 \\
50\% & 3,200 & 6,400 \\
100\% & 6,400 & 12,800 \\
\bottomrule
\end{tabular}
\end{table}

GICO collects candidate--uniform pairs before optimization using the sparse assignments in Appx~\ref{app:data-calibration}. The collection manifest records the completed solves and context-disjoint fitting/validation split within each allowance. The 20\% holdout reserves collected contexts and evidence, not new checkpoint solves. Uniform anchors count toward collection; surrogate predictions over the full reference pool are not additional observations. Each budget is fitted independently.

\subsection{Baseline supervision and policy fitting}
\label{app:t2i-baselines}
Tab.~\ref{tab:t2i-supervision} contrasts offline fitting of fixed GICO evidence with adaptive utility collection by BO and clock PG. The comparison evaluates complete procedures, not update rules on identical observations. Clock PG uses KL coefficient 0.01 and entropy coefficient 0.001; Appx~\ref{app:t2i-js} separately evaluates JS-REINFORCE.

\begin{table}[H]
\centering

\setlength{\tabcolsep}{4pt}
\renewcommand{\arraystretch}{1.02}
\caption{Baseline objectives and calibration access.}
\label{tab:t2i-supervision}
\small
\begin{tabular}{@{}L{0.16\linewidth}L{0.39\linewidth}L{0.37\linewidth}@{}}
\toprule
Method & Supervision / data access & Objective and learned object \\
\midrule
Uniform / native & No calibration labels needed to define the prescribed schedule. & No optimization; prescribed clock. \\
Selected fixed & 25 reference clocks evaluated on each calibration prompt with both noise seeds. & Select one reference maximizing mean $\widehat S$. \\
GICO-global & Collected candidate--uniform pairs; source-image-disjoint validation; zero prompt context. & Fit utility by ranking and Huber regression; optimize a 64-bin anchored policy, selected by held-out KL and surrogate utility. \\
GICO-prompt & Same collection and validation procedure; pooled frozen text embedding. & Same objectives and selection; prompt-conditioned deterministic density. \\
BO & 25 full prompt-panel observations: uniform, Sobol initialization, adaptive proposals. & Maximize mean $\widehat S$ using SingleTaskGP, Mat\'ern-5/2, qLogNEI~\citep{balandat2020botorch,ament2023logei}; select one global clock. \\
Clock PG & Uniform plus 24 prompt rounds; one sampled clock per prompt, scored with two noise seeds. Same representation as GICO-prompt. & Maximize terminal $\widehat S$ with a PPO-style loss~\citep{schulman2017ppo}, KL penalty and entropy bonus; learn a logistic-normal clock policy. \\
LD3 & 100 teacher trajectories / fit: 50 calibration prompts $\times$ two seeds; 25 training and 25 holdout prompts. Teacher uses official GITS with one more field evaluation than the student. & Minimize LPIPS~\citep{zhang2018lpips} to generated teacher images; learn discretization parameters with separate integration/evaluation times and official additional freedoms. \\
\bottomrule
\end{tabular}
\par\smallskip
\begin{minipage}{\linewidth}
Observation allowances do not equate fitting compute or supervision. Clock PG applies DDPO-inspired updates~\citep{black2024ddpo} to whole clocks. LD3 matches inference NFE only; its generated LPIPS targets, fitting budget, and discretization freedoms differ.
\end{minipage}
\end{table}

\subsection{Absolute results and calibration-selected references}
\label{app:t2i-absolute}
\begin{figure}[H]

\centering

\includegraphics[width=0.95\linewidth]{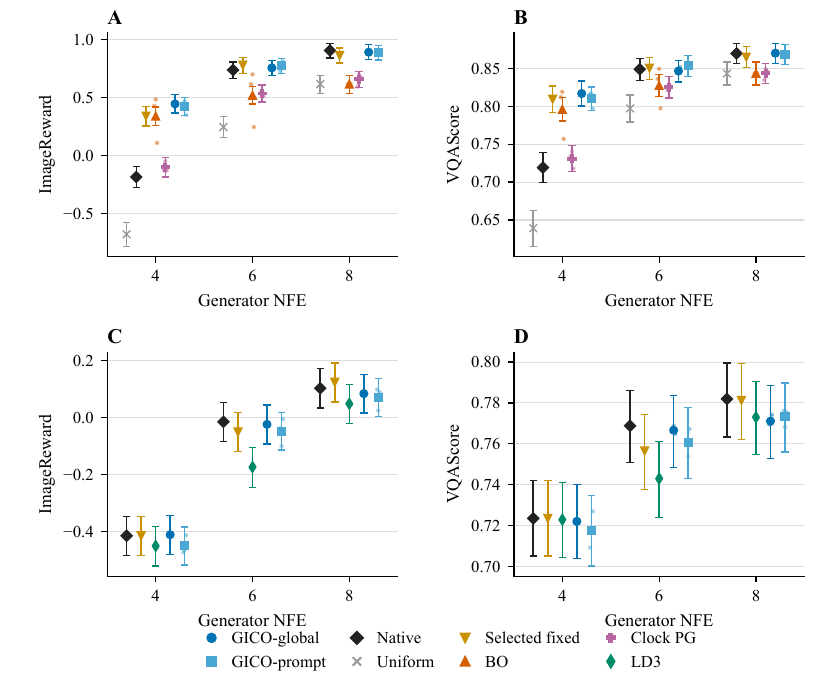}

\caption{Full-budget text-to-image scores. \textbf{A/B}: SANA IR/VQA; \textbf{C/D}: SD1.5 IR/VQA. Large points average optimizer runs; small dots show individual run means. Bars follow Appx~\ref{app:t2i-protocol}.}

\label{fig:t2i-overall}

\end{figure}

Tabs.~\ref{tab:t2i-sana-100} and \ref{tab:t2i-sd15-100} report the independent observation budgets. SANA BO selects uniform at NFE 8 in every run after all 25 panels, explaining its zero SD. Fixed references maximize calibration \(\widehat S\), never test metrics (Tab.~\ref{tab:t2i-fixed-identities}). Fig.~\ref{fig:t2i-overall} shows optimizer-run means and prompt uncertainty.

\begin{table}[H]
\centering

\setlength{\tabcolsep}{5pt}
\renewcommand{\arraystretch}{1.02}
\caption{Calibration-selected fixed clocks. Late-\(p\) abbreviates its exponent; R denotes grid reversal. AYS and OTS are transferred references: ``native'' denotes their source coordinate, not the target backbone's prescribed clock.}
\label{tab:t2i-fixed-identities}
\small
\begin{tabular}{@{}lclll@{}}
\toprule
Backbone & NFE & 25\% & 50\% & 100\% \\
\midrule
SANA & 4 & Late-2 (R) & Late-2 (R) & Late-1.5 (R) \\
SANA & 6 & Late-2 (R) & Late-2 (R) & Late-1.5 (R) \\
SANA & 8 & Late-3 (R) & Late-1.5 (R) & Late-3 (R) \\
\midrule
SD1.5 & 4 & AYS native (R) & Uniform & Uniform \\
SD1.5 & 6 & OTS native (R) & Late-1.5 (R) & Late-1.5 (R) \\
SD1.5 & 8 & Late-1.5 (R) & Late-1.5 (R) & OTS native \\
\bottomrule
\end{tabular}
\end{table}

\begingroup
\setlength{\tabcolsep}{3pt}
\setlength{\LTcapwidth}{\linewidth}
\renewcommand{\arraystretch}{0.9}
\begin{longtable}{@{}>{\small}c>{\small}l>{\small}c>{\small}c>{\small}c@{}}
\caption{SANA absolute results across observation budgets. Budget cells list IR above VQA (both higher-is-better); fitted methods include optimizer SDs. Fixed IR / VQA pairs are shown once per NFE. All fitted rows target $\widehat S$ with method-specific objectives.}\label{tab:t2i-sana-100}\\
\toprule
NFE & Method & 25\% & 50\% & 100\% \\
\midrule
\endfirsthead
\caption[]{Continued.}\\
\toprule
NFE & Method & 25\% & 50\% & 100\% \\
\midrule
\endhead
\bottomrule
\endfoot
\bottomrule
\endlastfoot
4 & Uniform & \multicolumn{3}{c}{$-0.6799$ / $0.6391$\quad (all budgets)} \\
4 & Native & \multicolumn{3}{c}{$-0.1864$ / $0.7191$\quad (all budgets)} \\
4 & Selected fixed & \shortstack{$0.3759$\\$0.8062$} & \shortstack{$0.3759$\\$0.8062$} & \shortstack{$0.3384$\\$0.8092$} \\
4 & GICO-global & \shortstack{$0.4743\,\pm\,0.0006$\\$0.8157\,\pm\,0.0016$} & \shortstack{$0.4786\,\pm\,0.0019$\\$0.8158\,\pm\,0.0009$} & \shortstack{$0.4429\,\pm\,0.0069$\\$0.8167\,\pm\,0.0011$} \\
4 & GICO-prompt & \shortstack{$0.2843\,\pm\,0.0229$\\$0.7848\,\pm\,0.0049$} & \shortstack{$0.3286\,\pm\,0.0352$\\$0.7958\,\pm\,0.0018$} & \shortstack{$0.4236\,\pm\,0.0644$\\$0.8099\,\pm\,0.0111$} \\
4 & BO & \shortstack{$0.4475\,\pm\,0.0818$\\$0.8158\,\pm\,0.0093$} & \shortstack{$0.3579\,\pm\,0.1615$\\$0.8070\,\pm\,0.0188$} & \shortstack{$0.3382\,\pm\,0.2016$\\$0.7960\,\pm\,0.0340$} \\
4 & Clock PG & \shortstack{$-0.2786\,\pm\,0.1111$\\$0.6973\,\pm\,0.0250$} & \shortstack{$-0.1684\,\pm\,0.0552$\\$0.7187\,\pm\,0.0064$} & \shortstack{$-0.1028\,\pm\,0.0458$\\$0.7310\,\pm\,0.0116$} \\
\midrule
6 & Uniform & \multicolumn{3}{c}{$0.2441$ / $0.7972$\quad (all budgets)} \\
6 & Native & \multicolumn{3}{c}{$0.7347$ / $0.8488$\quad (all budgets)} \\
6 & Selected fixed & \shortstack{$0.8120$\\$0.8583$} & \shortstack{$0.8120$\\$0.8583$} & \shortstack{$0.7760$\\$0.8502$} \\
6 & GICO-global & \shortstack{$0.7847\,\pm\,0.0178$\\$0.8547\,\pm\,0.0026$} & \shortstack{$0.7610\,\pm\,0.0174$\\$0.8479\,\pm\,0.0036$} & \shortstack{$0.7531\,\pm\,0.0130$\\$0.8464\,\pm\,0.0045$} \\
6 & GICO-prompt & \shortstack{$0.6883\,\pm\,0.0224$\\$0.8439\,\pm\,0.0051$} & \shortstack{$0.7202\,\pm\,0.1344$\\$0.8466\,\pm\,0.0117$} & \shortstack{$0.7700\,\pm\,0.0421$\\$0.8534\,\pm\,0.0029$} \\
6 & BO & \shortstack{$0.6078\,\pm\,0.1203$\\$0.8394\,\pm\,0.0091$} & \shortstack{$0.5239\,\pm\,0.2424$\\$0.8216\,\pm\,0.0211$} & \shortstack{$0.5174\,\pm\,0.2405$\\$0.8275\,\pm\,0.0271$} \\
6 & Clock PG & \shortstack{$0.3568\,\pm\,0.0189$\\$0.8021\,\pm\,0.0037$} & \shortstack{$0.4293\,\pm\,0.0315$\\$0.8107\,\pm\,0.0062$} & \shortstack{$0.5328\,\pm\,0.0205$\\$0.8250\,\pm\,0.0036$} \\
\midrule
8 & Uniform & \multicolumn{3}{c}{$0.6140$ / $0.8432$\quad (all budgets)} \\
8 & Native & \multicolumn{3}{c}{$0.8830$ / $0.8696$\quad (all budgets)} \\
8 & Selected fixed & \shortstack{$0.8603$\\$0.8648$} & \shortstack{$0.8625$\\$0.8613$} & \shortstack{$0.8603$\\$0.8648$} \\
8 & GICO-global & \shortstack{$0.8910\,\pm\,0.0037$\\$0.8718\,\pm\,0.0010$} & \shortstack{$0.8905\,\pm\,0.0005$\\$0.8678\,\pm\,0.0006$} & \shortstack{$0.8883\,\pm\,0.0077$\\$0.8699\,\pm\,0.0020$} \\
8 & GICO-prompt & \shortstack{$0.8231\,\pm\,0.0229$\\$0.8603\,\pm\,0.0029$} & \shortstack{$0.8397\,\pm\,0.0454$\\$0.8618\,\pm\,0.0050$} & \shortstack{$0.8831\,\pm\,0.0058$\\$0.8682\,\pm\,0.0013$} \\
8 & BO & \shortstack{$0.6140\,\pm\,0.0000$\\$0.8432\,\pm\,0.0000$} & \shortstack{$0.6140\,\pm\,0.0000$\\$0.8432\,\pm\,0.0000$} & \shortstack{$0.6140\,\pm\,0.0000$\\$0.8432\,\pm\,0.0000$} \\
8 & Clock PG & \shortstack{$0.5964\,\pm\,0.0206$\\$0.8345\,\pm\,0.0030$} & \shortstack{$0.6787\,\pm\,0.0584$\\$0.8447\,\pm\,0.0085$} & \shortstack{$0.6546\,\pm\,0.0550$\\$0.8434\,\pm\,0.0077$} \\
\end{longtable}
\endgroup

\begingroup
\setlength{\tabcolsep}{3pt}
\setlength{\LTcapwidth}{\linewidth}
\renewcommand{\arraystretch}{0.9}
\begin{longtable}{@{}>{\small}c>{\small}l>{\small}c>{\small}c>{\small}c@{}}
\caption{SD1.5 absolute results across observation budgets. Budget cells list IR above VQA (both higher-is-better); fitted methods include optimizer SDs. Fixed IR / VQA pairs are shown once per NFE. LD3 uses its separate fitting budget, not a 25/50/100\% allowance.}\label{tab:t2i-sd15-100}\\
\toprule
NFE & Method & 25\% & 50\% & 100\% \\
\midrule
\endfirsthead
\caption[]{Continued.}\\
\toprule
NFE & Method & 25\% & 50\% & 100\% \\
\midrule
\endhead
\bottomrule
\endfoot
\bottomrule
\endlastfoot
4 & Native / uniform & \multicolumn{3}{c}{$-0.4155$ / $0.7235$\quad (all budgets)} \\
4 & Selected fixed & \shortstack{$-0.4998$\\$0.7023$} & \shortstack{$-0.4155$\\$0.7235$} & \shortstack{$-0.4155$\\$0.7235$} \\
4 & GICO-global & \shortstack{$-0.4202\,\pm\,0.0053$\\$0.7218\,\pm\,0.0008$} & \shortstack{$-0.4182\,\pm\,0.0056$\\$0.7216\,\pm\,0.0003$} & \shortstack{$-0.4117\,\pm\,0.0017$\\$0.7220\,\pm\,0.0011$} \\
4 & GICO-prompt & \shortstack{$-0.4517\,\pm\,0.0227$\\$0.7193\,\pm\,0.0060$} & \shortstack{$-0.4727\,\pm\,0.0209$\\$0.7176\,\pm\,0.0048$} & \shortstack{$-0.4212\,\pm\,0.0323$\\$0.7175\,\pm\,0.0089$} \\
4 & LD3 & \multicolumn{3}{c}{$-0.4513\,\pm\,0.0022$ / $0.7228\,\pm\,0.0004$\quad (LPIPS fit)} \\
\midrule
6 & Native / uniform & \multicolumn{3}{c}{$-0.0153$ / $0.7688$\quad (all budgets)} \\
6 & Selected fixed & \shortstack{$-0.1026$\\$0.7459$} & \shortstack{$-0.0510$\\$0.7565$} & \shortstack{$-0.0510$\\$0.7565$} \\
6 & GICO-global & \shortstack{$-0.0298\,\pm\,0.0101$\\$0.7684\,\pm\,0.0009$} & \shortstack{$-0.0367\,\pm\,0.0113$\\$0.7682\,\pm\,0.0003$} & \shortstack{$-0.0243\,\pm\,0.0024$\\$0.7666\,\pm\,0.0019$} \\
6 & GICO-prompt & \shortstack{$-0.1246\,\pm\,0.1028$\\$0.7572\,\pm\,0.0105$} & \shortstack{$-0.0472\,\pm\,0.0370$\\$0.7627\,\pm\,0.0082$} & \shortstack{$-0.0478\,\pm\,0.0478$\\$0.7606\,\pm\,0.0067$} \\
6 & LD3 & \multicolumn{3}{c}{$-0.1741\,\pm\,0.0038$ / $0.7429\,\pm\,0.0008$\quad (LPIPS fit)} \\
\midrule
8 & Native / uniform & \multicolumn{3}{c}{$0.1028$ / $0.7819$\quad (all budgets)} \\
8 & Selected fixed & \shortstack{$0.0237$\\$0.7570$} & \shortstack{$0.0237$\\$0.7570$} & \shortstack{$0.1238$\\$0.7812$} \\
8 & GICO-global & \shortstack{$0.1011\,\pm\,0.0077$\\$0.7770\,\pm\,0.0019$} & \shortstack{$0.0809\,\pm\,0.0084$\\$0.7701\,\pm\,0.0037$} & \shortstack{$0.1837\,\pm\,0.0011$\\$0.7711\,\pm\,0.0027$} \\
8 & GICO-prompt & \shortstack{$0.0818\,\pm\,0.0059$\\$0.7782\,\pm\,0.0004$} & \shortstack{$0.0454\,\pm\,0.0417$\\$0.7729\,\pm\,0.0051$} & \shortstack{$0.1705\,\pm\,0.0400$\\$0.7732\,\pm\,0.0044$} \\
8 & LD3 & \multicolumn{3}{c}{$0.0481\,\pm\,0.0032$ / $0.7730\,\pm\,0.0006$\quad (LPIPS fit)} \\
\end{longtable}
\endgroup

\subsection{Paired comparisons}
\label{app:t2i-paired}

\begin{figure}[H]

\centering

\includegraphics[width=\linewidth]{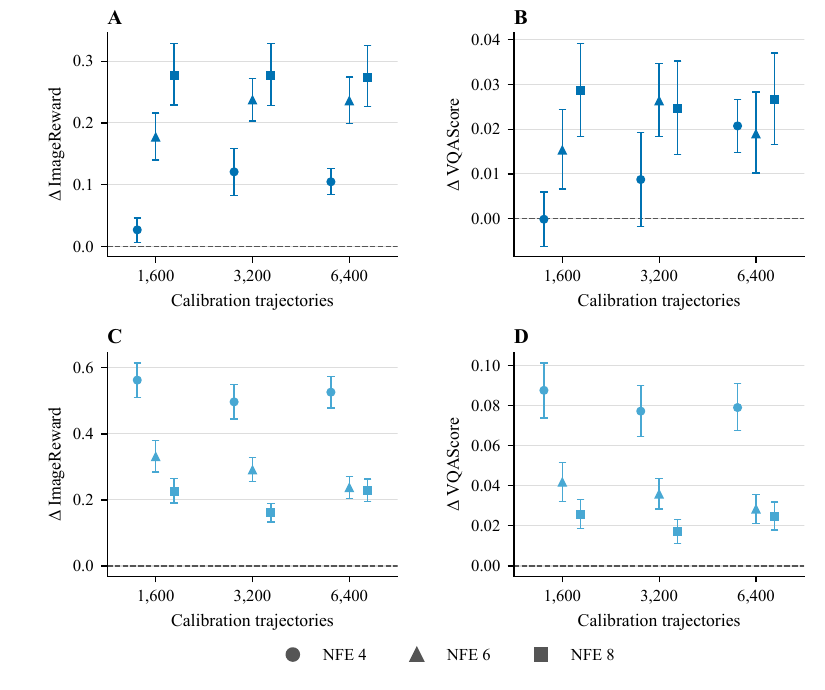}

\caption{SANA observation-budget comparisons. \textbf{A/B}: global GICO minus BO, IR/VQA; \textbf{C/D}: prompt GICO minus clock PG, IR/VQA. Positive favors GICO. Independent observation allowances include GICO selection; supervision and compute differ.}

\label{fig:t2i-budget}

\end{figure}

Tabs.~\ref{tab:t2i-sana-paired}--\ref{tab:t2i-sd15-paired} give the paired contrasts discussed in Sec.~\ref{sec:low-nfe-performance}, using the interval convention in Appx~\ref{app:t2i-protocol}. Fig.~\ref{fig:t2i-budget} extends the BO/PG comparison across observation budgets; baseline matching is specified in Tab.~\ref{tab:t2i-supervision}.

\begingroup
\setlength{\tabcolsep}{2pt}
\setlength{\LTcapwidth}{\linewidth}
\renewcommand{\arraystretch}{0.9}
\begin{longtable}{@{}>{\small}c>{\small}l>{\small}r>{\small}r@{}}
\caption{SANA paired differences at full budget: mean [95\% prompt interval].}\label{tab:t2i-sana-paired}\\
\toprule
NFE & Candidate minus baseline & $\Delta$ IR & $\Delta$ VQA \\
\midrule
\endfirsthead
\caption[]{Continued.}\\
\toprule
NFE & Candidate minus baseline & $\Delta$ IR & $\Delta$ VQA \\
\midrule
\endhead
\bottomrule
\endfoot
\bottomrule
\endlastfoot
4 & GICO-global $-$ Native & $+0.6292\;[+0.5747,\,+0.6842]$ & $+0.0976\;[+0.0823,\,+0.1130]$ \\
4 & GICO-global $-$ Selected fixed & $+0.1044\;[+0.0711,\,+0.1386]$ & $+0.0075\;[-0.0019,\,+0.0174]$ \\
4 & GICO-prompt $-$ Selected fixed & $+0.0851\;[+0.0424,\,+0.1298]$ & $+0.0007\;[-0.0104,\,+0.0124]$ \\
4 & BO $-$ GICO-global & $-0.1046\;[-0.1258,\,-0.0836]$ & $-0.0207\;[-0.0267,\,-0.0147]$ \\
4 & Clock PG $-$ GICO-prompt & $-0.5264\;[-0.5746,\,-0.4782]$ & $-0.0789\;[-0.0910,\,-0.0676]$ \\
6 & GICO-global $-$ Native & $+0.0184\;[-0.0140,\,+0.0510]$ & $-0.0024\;[-0.0111,\,+0.0063]$ \\
6 & GICO-global $-$ Selected fixed & $-0.0230\;[-0.0515,\,+0.0056]$ & $-0.0038\;[-0.0114,\,+0.0038]$ \\
6 & GICO-prompt $-$ Selected fixed & $-0.0060\;[-0.0334,\,+0.0221]$ & $+0.0031\;[-0.0038,\,+0.0103]$ \\
6 & BO $-$ GICO-global & $-0.2357\;[-0.2741,\,-0.1987]$ & $-0.0190\;[-0.0283,\,-0.0102]$ \\
6 & Clock PG $-$ GICO-prompt & $-0.2372\;[-0.2719,\,-0.2041]$ & $-0.0284\;[-0.0357,\,-0.0212]$ \\
8 & GICO-global $-$ Native & $+0.0053\;[-0.0156,\,+0.0256]$ & $+0.0003\;[-0.0059,\,+0.0064]$ \\
8 & GICO-global $-$ Selected fixed & $+0.0280\;[+0.0154,\,+0.0410]$ & $+0.0051\;[+0.0010,\,+0.0092]$ \\
8 & GICO-prompt $-$ Selected fixed & $+0.0228\;[+0.0054,\,+0.0405]$ & $+0.0034\;[-0.0020,\,+0.0086]$ \\
8 & BO $-$ GICO-global & $-0.2743\;[-0.3255,\,-0.2260]$ & $-0.0267\;[-0.0370,\,-0.0165]$ \\*
8 & Clock PG $-$ GICO-prompt & $-0.2285\;[-0.2632,\,-0.1950]$ & $-0.0249\;[-0.0318,\,-0.0179]$ \\
\end{longtable}
\endgroup

\begingroup
\setlength{\tabcolsep}{2pt}
\setlength{\LTcapwidth}{\linewidth}
\renewcommand{\arraystretch}{0.9}
\begin{longtable}{@{}>{\small}c>{\small}l>{\small}r>{\small}r@{}}
\caption{SD1.5 paired differences at full budget: mean [95\% prompt interval].}\label{tab:t2i-sd15-paired}\\
\toprule
NFE & Candidate minus baseline & $\Delta$ IR & $\Delta$ VQA \\
\midrule
\endfirsthead
\caption[]{Continued.}\\
\toprule
NFE & Candidate minus baseline & $\Delta$ IR & $\Delta$ VQA \\
\midrule
\endhead
\bottomrule
\endfoot
\bottomrule
\endlastfoot
4 & GICO-global $-$ Native & $+0.0038\;[-0.0082,\,+0.0156]$ & $-0.0015\;[-0.0064,\,+0.0036]$ \\
4 & GICO-prompt $-$ Native & $-0.0057\;[-0.0385,\,+0.0267]$ & $-0.0059\;[-0.0159,\,+0.0040]$ \\
4 & LD3 $-$ Native & $-0.0358\;[-0.0632,\,-0.0074]$ & $-0.0006\;[-0.0104,\,+0.0094]$ \\
4 & GICO-global $-$ LD3$^{*}$ & $+0.0396\;[+0.0121,\,+0.0671]$ & $-0.0008\;[-0.0104,\,+0.0087]$ \\
6 & GICO-global $-$ Native & $-0.0090\;[-0.0337,\,+0.0154]$ & $-0.0022\;[-0.0096,\,+0.0054]$ \\
6 & GICO-prompt $-$ Native & $-0.0325\;[-0.0579,\,-0.0062]$ & $-0.0082\;[-0.0159,\,-0.0005]$ \\
6 & LD3 $-$ Native & $-0.1588\;[-0.1933,\,-0.1251]$ & $-0.0259\;[-0.0360,\,-0.0156]$ \\
6 & GICO-global $-$ LD3$^{*}$ & $+0.1498\;[+0.1162,\,+0.1839]$ & $+0.0237\;[+0.0142,\,+0.0327]$ \\
8 & GICO-global $-$ Native & $+0.0809\;[+0.0482,\,+0.1132]$ & $-0.0109\;[-0.0195,\,-0.0023]$ \\
8 & GICO-prompt $-$ Native & $+0.0677\;[+0.0435,\,+0.0918]$ & $-0.0087\;[-0.0154,\,-0.0021]$ \\
8 & LD3 $-$ Native & $-0.0547\;[-0.0888,\,-0.0211]$ & $-0.0089\;[-0.0189,\,+0.0012]$ \\
8 & GICO-global $-$ LD3$^{*}$ & $+0.1356\;[+0.0997,\,+0.1713]$ & $-0.0019\;[-0.0117,\,+0.0078]$ \\
\end{longtable}
\par
{\small \par\smallskip
\begin{minipage}{\linewidth}
$^{*}$Additional post hoc contrasts of already-frozen outputs. LD3 uses LPIPS and intervals follow Appx~\ref{app:t2i-protocol}.
\end{minipage}\par}
\endgroup

\subsection{Held-out-NFE transfer}
\label{app:t2i-transfer}
\begin{figure}[H]

\centering

\includegraphics[width=\linewidth]{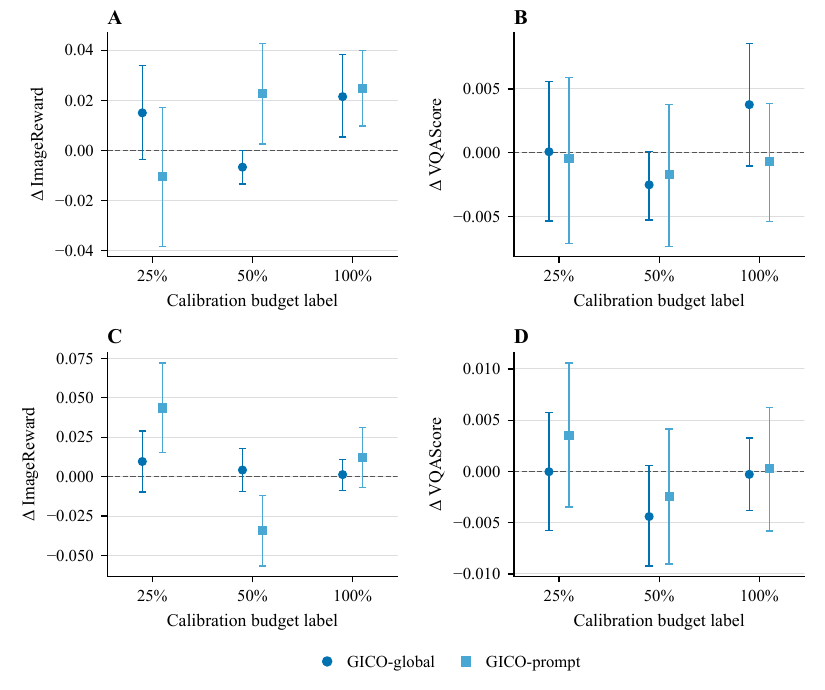}

\caption{Transfer minus direct fitting at NFE 6. \textbf{A/B}: SANA IR/VQA; \textbf{C/D}: SD1.5 IR/VQA. Transfer fits at 4/8 with twice the total observations.}

\label{fig:t2i-transfer}

\end{figure}

Transfer deploys zero-shot at NFE 6 after fitting at 4/8; NFE 6 is excluded from fitting, normalization, and selection. Allowances apply per source NFE (Tab.~\ref{tab:t2i-budget}): full transfer has 12,800 observations, versus 6,400 for direct fitting. Tabs.~\ref{tab:t2i-transfer}--\ref{tab:t2i-transfer-paired} report scores and post hoc contrasts; Fig.~\ref{fig:t2i-transfer} includes reduced budgets.

\begingroup
\setlength{\tabcolsep}{2pt}
\setlength{\LTcapwidth}{\linewidth}
\renewcommand{\arraystretch}{0.9}
\begin{longtable}{@{}>{\small}l>{\small}c>{\small}l>{\small}c>{\small}r>{\small}r@{}}
\caption{Held-out NFE 6 after fitting at NFEs 4/8; mean $\pm$ optimizer SD.}\label{tab:t2i-transfer}\\
\toprule
Backbone & Budget & Method & Fit reward & IR $\uparrow$ & VQA $\uparrow$ \\
\midrule
\endfirsthead
\caption[]{Continued.}\\
\toprule
Backbone & Budget & Method & Fit reward & IR $\uparrow$ & VQA $\uparrow$ \\
\midrule
\endhead
\bottomrule
\endfoot
\bottomrule
\endlastfoot
SANA & 25\% & GICO-global & $\widehat S$ & $0.7998\,\pm\,0.0124$ & $0.8548\,\pm\,0.0035$ \\
SANA & 25\% & GICO-prompt & $\widehat S$ & $0.6780\,\pm\,0.1196$ & $0.8434\,\pm\,0.0130$ \\
SANA & 50\% & GICO-global & $\widehat S$ & $0.7544\,\pm\,0.0117$ & $0.8454\,\pm\,0.0041$ \\
SANA & 50\% & GICO-prompt & $\widehat S$ & $0.7428\,\pm\,0.0620$ & $0.8448\,\pm\,0.0083$ \\
SANA & 100\% & GICO-global & $\widehat S$ & $0.7746\,\pm\,0.0136$ & $0.8502\,\pm\,0.0038$ \\
SANA & 100\% & GICO-prompt & $\widehat S$ & $0.7949\,\pm\,0.0169$ & $0.8526\,\pm\,0.0046$ \\
\midrule
SD1.5 & 25\% & GICO-global & $\widehat S$ & $-0.0202\,\pm\,0.0121$ & $0.7684\,\pm\,0.0028$ \\
SD1.5 & 25\% & GICO-prompt & $\widehat S$ & $-0.0811\,\pm\,0.0304$ & $0.7608\,\pm\,0.0023$ \\
SD1.5 & 50\% & GICO-global & $\widehat S$ & $-0.0326\,\pm\,0.0099$ & $0.7638\,\pm\,0.0043$ \\
SD1.5 & 50\% & GICO-prompt & $\widehat S$ & $-0.0815\,\pm\,0.0587$ & $0.7602\,\pm\,0.0034$ \\
SD1.5 & 100\% & GICO-global & $\widehat S$ & $-0.0230\,\pm\,0.0075$ & $0.7663\,\pm\,0.0016$ \\
SD1.5 & 100\% & GICO-prompt & $\widehat S$ & $-0.0358\,\pm\,0.0204$ & $0.7608\,\pm\,0.0027$ \\
\end{longtable}
\endgroup

\begingroup
\setlength{\tabcolsep}{2pt}
\setlength{\LTcapwidth}{\linewidth}
\renewcommand{\arraystretch}{0.9}
\begin{longtable}{@{}>{\small}c>{\small}l>{\small}r>{\small}r@{}}
\caption{Post hoc transfer-minus-direct differences at NFE 6, full budget.}\label{tab:t2i-transfer-paired}\\
\toprule
NFE & Candidate minus baseline & $\Delta$ IR & $\Delta$ VQA \\
\midrule
\endfirsthead
\caption[]{Continued.}\\
\toprule
NFE & Candidate minus baseline & $\Delta$ IR & $\Delta$ VQA \\
\midrule
\endhead
\bottomrule
\endfoot
\bottomrule
\endlastfoot
6 & SANA global: transfer $-$ direct & $+0.0215\;[+0.0054,\,+0.0382]$ & $+0.0038\;[-0.0011,\,+0.0086]$ \\
6 & SANA prompt: transfer $-$ direct & $+0.0248\;[+0.0097,\,+0.0399]$ & $-0.0007\;[-0.0054,\,+0.0039]$ \\
6 & SD1.5 global: transfer $-$ direct & $+0.0013\;[-0.0086,\,+0.0110]$ & $-0.0003\;[-0.0038,\,+0.0033]$ \\
6 & SD1.5 prompt: transfer $-$ direct & $+0.0120\;[-0.0069,\,+0.0312]$ & $+0.0003\;[-0.0058,\,+0.0062]$ \\
\end{longtable}
\endgroup

\subsection{Utility, support, and surrogate controls}
\label{app:t2i-controls}
Controls use SANA at NFE 6 and the paired GICO-prompt baseline in Tab.~\ref{tab:t2i-controls}. IR/VQA controls change scalar utility weights while retaining both regressed components. Nested 6/12/25-clock supports have observation allowances of 1,536/3,072/6,400, with the same collection and selection rules. Surrogate top-1 selects the highest-scored reference instead of decoding the density policy.

IR-only weighting raises IR by 0.0236, whereas VQA-only weighting lowers both scores. Six-clock support and surrogate top-1 reduce IR by 0.0233 and 0.0481. Their VQA intervals, and both intervals for 12-clock support, include zero (Tab.~\ref{tab:t2i-controls-paired}); these intervals do not establish equivalence. The controls distinguish utility weighting, reference coverage, and density learning from discrete reference selection.

\begingroup
\setlength{\tabcolsep}{2pt}
\setlength{\LTcapwidth}{\linewidth}
\renewcommand{\arraystretch}{0.9}
\begin{longtable}{@{}>{\small}l>{\small}l>{\small}c>{\small}r>{\small}r@{}}
\caption{SANA utility, support, and surrogate controls at NFE 6.}\label{tab:t2i-controls}\\
\toprule
Method / control & Utility & Support & IR $\uparrow$ & VQA $\uparrow$ \\
\midrule
\endfirsthead
\caption[]{Continued.}\\
\toprule
Method / control & Utility & Support & IR $\uparrow$ & VQA $\uparrow$ \\
\midrule
\endhead
\bottomrule
\endfoot
\bottomrule
\endlastfoot
GICO-prompt baseline & Balanced $\widehat S$ & 25 & $0.7647\,\pm\,0.0282$ & $0.8540\,\pm\,0.0023$ \\
IR-utility control & $\widehat u_{\mathrm{IR}}$ & 25 & $0.7884\,\pm\,0.0151$ & $0.8530\,\pm\,0.0025$ \\
VQA-utility control & $\widehat u_{\mathrm{VQA}}$ & 25 & $0.7052\,\pm\,0.0937$ & $0.8449\,\pm\,0.0102$ \\
6-clock support & Balanced $\widehat S$ & 6 & $0.7415\,\pm\,0.0086$ & $0.8526\,\pm\,0.0015$ \\
12-clock support & Balanced $\widehat S$ & 12 & $0.7647\,\pm\,0.0229$ & $0.8573\,\pm\,0.0036$ \\
Surrogate top-1 & Balanced $\widehat S$ & 25 & $0.7166\,\pm\,0.0446$ & $0.8518\,\pm\,0.0036$ \\
\end{longtable}
\endgroup

\begingroup
\setlength{\tabcolsep}{2pt}
\setlength{\LTcapwidth}{\linewidth}
\renewcommand{\arraystretch}{0.9}
\begin{longtable}{@{}>{\small}c>{\small}l>{\small}r>{\small}r@{}}
\caption{Control-minus-GICO-prompt differences: mean [95\% prompt interval].}\label{tab:t2i-controls-paired}\\
\toprule
NFE & Candidate minus baseline & $\Delta$ IR & $\Delta$ VQA \\
\midrule
\endfirsthead
\caption[]{Continued.}\\
\toprule
NFE & Candidate minus baseline & $\Delta$ IR & $\Delta$ VQA \\
\midrule
\endhead
\bottomrule
\endfoot
\bottomrule
\endlastfoot
6 & IR-utility control $-$ GICO-prompt & $+0.0236\;[+0.0054,\,+0.0422]$ & $-0.0010\;[-0.0066,\,+0.0046]$ \\
6 & VQA-utility control $-$ GICO-prompt & $-0.0595\;[-0.0840,\,-0.0358]$ & $-0.0091\;[-0.0154,\,-0.0031]$ \\
6 & 6-clock support $-$ GICO-prompt & $-0.0233\;[-0.0458,\,-0.0011]$ & $-0.0014\;[-0.0070,\,+0.0042]$ \\
6 & 12-clock support $-$ GICO-prompt & $+0.0000\;[-0.0220,\,+0.0218]$ & $+0.0033\;[-0.0021,\,+0.0089]$ \\
6 & Surrogate top-1 $-$ GICO-prompt & $-0.0481\;[-0.0730,\,-0.0231]$ & $-0.0022\;[-0.0082,\,+0.0039]$ \\
\end{longtable}
\endgroup

\subsection{Additional James--Stein clock-policy comparison}
\label{app:t2i-js}
Tab.~\ref{tab:sana_jsreinforce_additional} compares GICO-global with our paper-based JS-REINFORCE reconstruction~\citep{yu2026instance} on SANA-600M at \(512\times512\), with a 3,200-observation allowance per method. Comparisons use this table's matched uniform baseline. JS samples a joint Dirichlet schedule, uses two rollouts per context, and applies REINFORCE with a James--Stein-shrunken leave-one-out baseline, without PPO clipping or KL/entropy regularization. Its head conditions on initial Gaussian image noise and frozen text features; GICO-global uses neither. This compares complete methods rather than isolating their optimizers.

For \(b\) field evaluations, the JS action defines \(b+1\) intervals, supplies \(b\) interior evaluation times, and appends the terminal endpoint for \(b\) Euler updates. Uniform anchors and sampled trajectories count toward its allowance. GICO uses collected pairs and the generator-free selector in Appx~\ref{app:training-settings}. GICO has higher mean IR at all three NFEs and higher mean VQA at 6/8; JS has higher mean VQA at NFE 4. The table reports point estimates.

\begin{table}[H]
\centering
\caption{
Additional JS-REINFORCE policy comparison on SANA-600M at $512{\times}512$ resolution with
a 3,200-observation allowance per method. ImageReward (IR) and VQAScore (VQA)
are higher-is-better.
}
\label{tab:sana_jsreinforce_additional}

\setlength{\tabcolsep}{5.5pt}
\small
\begin{tabular}{lcccccc}
\toprule
& \multicolumn{2}{c}{NFE 4}
& \multicolumn{2}{c}{NFE 6}
& \multicolumn{2}{c}{NFE 8} \\
\cmidrule(lr){2-3}
\cmidrule(lr){4-5}
\cmidrule(lr){6-7}
Method
& IR $\uparrow$ & VQA $\uparrow$
& IR $\uparrow$ & VQA $\uparrow$
& IR $\uparrow$ & VQA $\uparrow$ \\
\midrule
Uniform
& $-0.7697$ & $0.6676$
& $0.1025$ & $0.8193$
& $0.4822$ & $0.8669$ \\

JS-REINFORCE
& $0.1510$ & $\mathbf{0.8274}$
& $0.3733$ & $0.8355$
& $0.5328$ & $0.8652$ \\

GICO-global
& $\mathbf{0.5789}$ & $0.8211$
& $\mathbf{0.6128}$ & $\mathbf{0.8678}$
& $\mathbf{0.7169}$ & $\mathbf{0.8777}$ \\
\bottomrule
\end{tabular}
\end{table}
\subsection{Computation and accounting}
\label{app:t2i-costs}
Tab.~\ref{tab:t2i-costs} records study-wide generation and scorer costs across both backbones, separately from per-fit observation allowances. These are measurement-phase totals, not surrogate/policy optimization costs. GICO fitting and checkpoint selection use saved evidence and surrogate predictions; generator-backed validation reports do not alter the selected policy. The GPU-hour totals exclude HPC queue and launch delays. The separate JS comparison is accounted independently.

\begin{table}[H]
\centering

\setlength{\tabcolsep}{4pt}
\renewcommand{\arraystretch}{1.02}
\caption{Instrumented generation and reward-scoring costs across both latent models.}
\label{tab:t2i-costs}
\small
\begin{tabular}{@{}lrrr@{}}
\toprule
Phase & Completed trajectories & Generation GPU-h & IR + VQA GPU-h \\
\midrule
calibration & 231,936 & 23.674 & 8.942 \\
locked\_test & 258,048 & 40.369 & 10.173 \\
pilot & 768 & 0.138 & 0.031 \\
validation & 64,512 & 10.118 & 2.568 \\
\bottomrule
\end{tabular}
\end{table}

\subsection{Matched qualitative examples}
\label{app:t2i-visuals}
\begin{figure}[H]

\centering

\includegraphics[width=\linewidth]{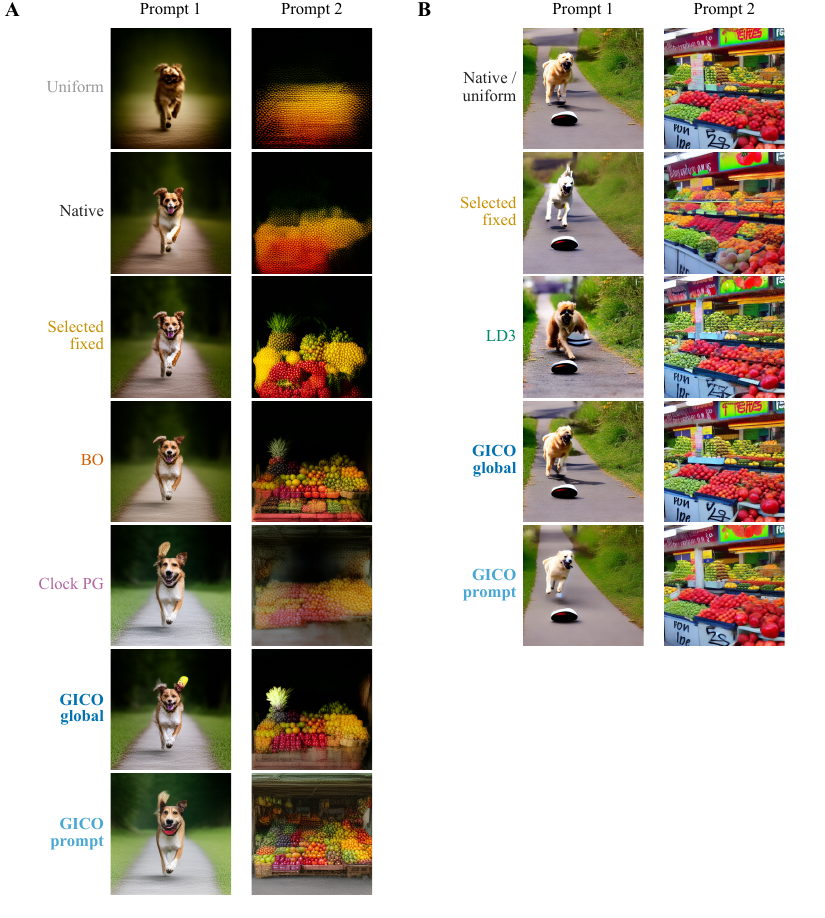}

\caption{Full gallery of Fig.~\ref{fig:t2i-main-gallery}. Rows use the same two prompts and noise.}

\label{fig:t2i-full-gallery}

\end{figure}

Score-independent prompt selection uses a fixed-prefix ordering of prompt IDs. Fig.~\ref{fig:t2i-full-gallery} extends Fig.~\ref{fig:t2i-main-gallery} with all methods for ``A dog runs along a path carrying a frisbee in its mouth.'' and ``this is a market that sells fresh fruit''. All images are uncropped 512-pixel outputs with generation seed 17011 and optimizer seed 3109. SD1.5 native/uniform outputs coincide and share a row.

\subsection{Reference-hull and decoded-grid diagnostics}
\label{app:hull-diagnostics}
For each backbone/solver/NFE setting, let
\(\mathcal H_\xi=\operatorname{conv}\{\vp_i\}_{i=1}^{25}\)
be the hull of the guarded 64-bin reference masses (Appx~\ref{app:density-representation}).
The hull distance is
\[
d_{\mathrm{TV}}(\vp,\mathcal H_\xi)
=\min_{\vw\in\Delta_{25}}\frac12
\left\|\vp-\sum_{i=1}^{25}w_i\vp_i\right\|_1.
\]
For policy nodes \(\tau_k=F_{\rho_\vp}^{-1}(k/K)\),
an exact in-hull match exists iff some \(\vw\in\Delta_{25}\) satisfies
\(\sum_i w_i F_{\rho_{\vp_i}}(\tau_k)=k/K\),
\(k=1,\ldots,K-1\).
This linear feasibility test searches the full hull, not just the nearest-TV projection.
We classify densities as outside the hull when TV exceeds \(10^{-7}\),
use LP feasibility tolerance \(10^{-9}\), and verify returned mixtures by
maximum decoded-node error below \(10^{-7}\) on normalized time \([0,1]\).

\begin{table}[H]
\centering
\caption{Reference-hull diagnostics. Top: six audited deterministic clocks.
Bottom: 768 stochastic clocks per row, all outside the hull; ``Prompt'' means
prompt-conditioned. Brackets give p10--p90 over sampled clocks, not confidence
intervals. Node match reports the stated feasibility/verification test.}
\label{tab:hull-diagnostics}
\small
\begin{tabular*}{\linewidth}{@{\extracolsep{\fill}}lcrc@{}}
\toprule
\multicolumn{4}{@{}l}{\textit{Deterministic policies}} \\
Backbone / solver & NFE & Hull TV & In-hull node match \\
\midrule
SANA / FlowEuler & 4 & $0.008432$ & No \\
 & 6 & $0.006952$ & No \\
 & 8 & $0.006328$ & Yes \\
\midrule
SD1.5 / iPNDM-2 & 4 & $0.002117$ & No \\
 & 6 & $0.002971$ & Yes \\
 & 8 & $0.035513$ & No \\
\bottomrule
\end{tabular*}
\par\medskip
\begin{tabular*}{\linewidth}{@{\extracolsep{\fill}}lclcc@{}}
\toprule
\multicolumn{5}{@{}l}{\textit{Stochastic policies}} \\
Backbone / solver & NFE & Policy & Median hull TV [p10--p90] & Node match \\
\midrule
SANA / FlowEuler & 4 & Global & $0.0730\;[0.0580,\,0.0934]$ & $52.9\%$ \\
 & 4 & Prompt & $0.0763\;[0.0602,\,0.0972]$ & $37.2\%$ \\
 & 6 & Global & $0.0612\;[0.0482,\,0.0788]$ & $64.1\%$ \\
 & 6 & Prompt & $0.0645\;[0.0506,\,0.0821]$ & $47.8\%$ \\
 & 8 & Global & $0.0548\;[0.0425,\,0.0712]$ & $81.3\%$ \\
 & 8 & Prompt & $0.0581\;[0.0449,\,0.0746]$ & $65.5\%$ \\
\midrule
SD1.5 / iPNDM-2 & 4 & Global & $0.0245\;[0.0178,\,0.0345]$ & $66.8\%$ \\
 & 4 & Prompt & $0.0278\;[0.0199,\,0.0382]$ & $53.4\%$ \\
 & 6 & Global & $0.0312\;[0.0226,\,0.0431]$ & $43.1\%$ \\
 & 6 & Prompt & $0.0346\;[0.0248,\,0.0470]$ & $59.5\%$ \\
 & 8 & Global & $0.0584\;[0.0195,\,0.1140]$ & $22.1\%$ \\
 & 8 & Prompt & $0.0712\;[0.0280,\,0.1315]$ & $13.8\%$ \\
\bottomrule
\end{tabular*}
\end{table}

All six deterministic densities lie outside the reference hull, only two grids have an in-hull match. Density-hull departure and decoded-grid reproducibility are therefore distinct.

\subsection{Additional analyses: protocols and remaining diagnostics}
\label{app:t2i-new-controls}
This section documents the controls in Sec.~\ref{sec:mechanism-reliability} without repeating its main results. It specifies the ranking panels, sparse-data controls, and generated-clock audits, then reports additional prompt-coverage, KID, reference-pool, and compute diagnostics. Utility scales are fitted on collection data and frozen for evaluation (Appx.~\ref{app:t2i-reward}); new generator runs are distinguished from re-analysis of existing observations.

\subsubsection{Locked-test utility and reference rankings}
\label{app:t2i-locked-utility}
Fig.~\ref{fig:additional-overview}a reports the prespecified balanced IR/VQA utility on 512 locked COCO prompts, using paired uniform anchors and fitting-only scales. G/P denote global/prompt policies; F is the calibration-selected fixed reference; O is the test-best global reference among the same 25 clocks, including uniform. Spearman and Kendall correlations compare measured mean reference rankings on calibration and locked-test prompts. O is a retrospective diagnostic, not a deployable schedule or an upper bound on GICO. At SANA NFE 4, the raw VQA difference is unresolved despite positive paired joint-utility gain; metric-wise rankings should not be conflated with the selection objective.

\subsubsection{Utility weighting, centroid, and refinement controls}
\label{app:t2i-weighting-refinement}
Tab.~\ref{tab:additional-controls}a and Fig.~\ref{fig:additional-overview}b report matched controls using 256 held-out prompts, two generation seeds, and three fitting seeds. Within each NFE, controls share logs/scales and a frozen surrogate per fit. Trainable controls share initialization, warm-up, updates, and a fixed final checkpoint; no KL-based checkpoint selection is used. Calibration top-1 uses sparse collection logs, whereas the locked-test analysis above uses dense calibration. The two panels are not numerically interchangeable. Centroids average densities followed by inverse-CDF decoding; they do not average utilities or grid nodes. Anchor-only distills the exact weighted centroid. No-KL removes only the anchor penalty during refinement.

Intervals in Fig.~\ref{fig:additional-overview}b are pointwise 95\% prompt-bootstrap intervals conditional on fitted runs, not training-run uncertainty. Fixed controls have no fitting SD. The controls do not exclude regularization benefits from averaging itself.

\subsubsection{Crossed context--clock evaluation and generated-clock audit}
\label{app:t2i-crossed-contexts}
Tab.~\ref{tab:additional-controls}b uses shared held-out contexts/classes to test counterfactual reference rankings. Here $r$ is the median within-context predicted/measured Spearman; $R$ is independently evaluated top-1 regret normalized by the reference-utility range; $\Delta U$ is prompt-minus-global utility. Traffic and Molecular Set 1 use Euler NFE 8, and ImageNet uses RF++ NFE 8, retaining batch/ensemble metrics. The COCO rows in Tab.~\ref{tab:additional-controls}b evaluate every reference clock on the same 256 held-out prompts and two noise seeds at SANA NFEs 4/6/8 and SD1.5 NFEs 6/8.

With 4$\times$/8$\times$ fitting prompts, mean prompt-minus-global utility is 0.021/0.081 (SANA 4), 0.117/0.197 (SANA 6), 0.065/0.091 (SANA 8), 0.014/0.084 (SD1.5 6), and 0.063/0.089 (SD1.5 8) on one frozen scale. Some intervals include zero; greater coverage is not a fixed-cost or universal advantage.

The generated-clock audit in Tab.~\ref{tab:additional-audit}a evaluates frozen SANA NFE-6 policies on 256 held-out prompts and two noise seeds. Raw and clipped/rescaled MAEs use the balanced-utility units of Appx.~\ref{app:t2i-reward}; gains are measured against the exact weighted anchor. The reported gain correlation is distinct from within-prompt ranking Spearman. The following sensitivity test compares each temperature with its own anchor, without using audit outcomes for selection:

\begin{table}[H]
\centering
\caption{Measured gain over the corresponding anchor across raw tilt temperature and auxiliary refinement coefficient.}
\label{tab:t2i-generated-clock-sensitivity}
\small
\begin{tabular}{@{}lrrrr@{}}
\toprule
$T_{\mathrm{raw}}$ / $\eta_{\mathrm{aux}}$ & 0 & 0.025 & 0.05 & 0.10 \\
\midrule
0.05 & -0.004 & 0.029 & 0.047 & 0.035 \\
0.10 & -0.004 & 0.034 & 0.052 & 0.041 \\
0.50 & -0.006 & 0.022 & 0.036 & 0.028 \\
\bottomrule
\end{tabular}
\end{table}

Here $T_{\mathrm{tilt}}=T_{\mathrm{raw}}/s_{\mathrm{cal}}$; at $\eta_{\mathrm{aux}}=0$, the student distills the anchor. All nine nonzero settings have positive pointwise 95\% prompt-bootstrap intervals (minimum lower endpoint 0.004), conditional on fitted runs. The measured refinement gain in Tab.~\ref{tab:additional-audit}a has a paired 95\% interval [0.031,0.073]. Mean MAE does not bound error at individual actions, and anchor KL does not certify the calibration condition of Proposition~\ref{prop:calibrated-refinement}.

\subsubsection{Representation--optimization comparison}
\label{app:t2i-representation-optimizer}
The SANA NFE-6 2$\times$2 comparison (Tab.~\ref{tab:additional-audit}b) matches inputs, capacity, endpoints, and observation budgets within each optimizer. Stochastic policy families and deployment match within each representation. The JS-REINFORCE arm is a controlled adaptation, not the separate complete-method reconstruction in Appx.~\ref{app:t2i-js}. Contrasts are descriptive: data collection and updates differ across optimizers, so only the within-optimizer representation comparison is isolated. The full policy in Tab.~\ref{tab:additional-controls}a is deterministic.

\subsubsection{Independent metrics and additional audits}
\label{app:t2i-independent-metrics}
The independent evaluation in Tab.~\ref{tab:additional-audit}c uses 30,000 COCO images per method at SANA NFE 6, with prompts and generation noise shared across methods and a panel disjoint from fitting/validation. Neither metric enters fitting or selection.

A separate 256-prompt audit compares anchor-to-refined predictions and measurements. VQA-only refinement predicts 0.858$\to$0.880 but measured VQA changes from 0.852$\to$0.845. Balanced refinement predicts 0.854$\to$0.858 and measured VQA changes from 0.851$\to$0.854. Both reward heads remain in the surrogate; only scalarization changes. The submitted VQA-only-minus-balanced test VQA difference is -0.0091 [-0.0154,-0.0031] (Tab.~\ref{tab:t2i-controls-paired}).

For SANA NFE 8, BO selected uniform after 25 acquisition panels (Appx.~\ref{app:t2i-absolute}). A separate BO run with reference initialization charged to the same observation budget achieves balanced utility 0.381 versus GICO-global's 0.408, a paired gain of 0.027 [0.009,0.045]. This comparison does not imply an intrinsic BO limitation.

\subsubsection{Repeated KID estimation and ranking stability}
\label{app:t2i-kid-repeatability}
The submitted image experiments use KID as fitting supervision and FID/IS/precision/recall as evaluation-only metrics. Additional repeated-estimation runs use five independent generated blocks at the collection-repeat sizes: 200 images per CIFAR clock and 32 images per ImageNet class. Uncertainty is conditional on fixed real-reference panels. $r_R$ is repeat-level Spearman agreement of clock rankings; $r_F$ is dataset-level KID/FID50k Spearman agreement across clocks.

\begin{table}[H]
\centering
\caption{Repeated KID estimation and agreement with FID50k rankings.}
\label{tab:t2i-kid-repeatability}
\small
\setlength{\tabcolsep}{4pt}
\begin{tabular}{@{}lrrrr@{}}
\toprule
Dataset/model & NFE & Label SD & $r_R$ & $r_F$ \\
\midrule
CIFAR/RF++ & 2 & 0.0042 & 0.88 & 0.92 \\
CIFAR/RF++ & 8 & 0.0016 & 0.86 & 0.90 \\
CIFAR/EDM & 2 & 0.0046 & 0.87 & 0.89 \\
CIFAR/EDM & 8 & 0.0018 & 0.85 & 0.89 \\
ImageNet/RF++ & 2 & 0.0105 & 0.83 & 0.91 \\
ImageNet/RF++ & 8 & 0.0042 & 0.81 & 0.86 \\
ImageNet/EDM & 2 & 0.0112 & 0.82 & 0.83 \\
ImageNet/EDM & 8 & 0.0045 & 0.80 & 0.85 \\
\bottomrule
\end{tabular}
\end{table}

Here, EDM denotes EDM-VE$\to$RF. At 0.5$\times$/1$\times$/2$\times$/4$\times$ block size, the repeat correlations are 0.73/0.84/0.90/0.94 and top-1 agreement is 0.60/0.76/0.84/0.92. Independent larger-block regret is at most 0.0012 KID at the original block size. ImageNet classwise rankings and class-balanced global KID/FID agreement are distinct evaluations. These results support ranking stability under the tested sampling conditions, not universal reliability across arbitrary sample sizes or datasets.

\subsubsection{Observation-matched COCO transfer}
\label{app:t2i-matched-transfer}
The differences in Fig.~\ref{fig:additional-overview}c are derived from submitted Tables~\ref{tab:t2i-sana-100}, \ref{tab:t2i-sd15-100}, and~\ref{tab:t2i-transfer} by matching 25\%/50\% transfer budgets to 50\%/100\% direct-fit budgets. Transfer fits at NFEs 4/8; target NFE 6 is excluded from fitting, normalization, and selection.

The full transfer experiment uses 12,800 observations versus 6,400 for direct fitting. Its results establish deployment at an unseen NFE without refitting, but do not isolate a sample-efficiency advantage.

\subsubsection{Reference-pool sensitivity}
\label{app:t2i-reference-pool-sensitivity}
Additional SANA NFE-6 runs match the total observation budget at 6,400 solves for each pool size. The submitted 6/12/25-clock nested-support experiment in Appx.~\ref{app:t2i-controls} uses different observation allowances.

\begin{table}[H]
\centering
\caption{Matched-budget reference-pool sensitivity.}
\label{tab:t2i-reference-pool-sensitivity}
\small
\begin{tabular}{@{}lrrrr@{}}
\toprule
Pool & 6 clocks & 12 clocks & 25 clocks & 12 clocks, reversals replaced \\
\midrule
Balanced utility U & 0.810 & 0.838 & 0.842 & 0.833 \\
\bottomrule
\end{tabular}
\end{table}

The 25-minus-original-12 difference is 0.004 [-0.010,0.018]; the 25-minus-modified-12 difference is 0.009 [-0.006,0.024]. Neither is resolved; this does not establish equivalence or robustness to arbitrary pool changes.

\subsubsection{Additional compute accounting}
\label{app:t2i-compute-new}
For the SANA NFE-6 matched-budget comparison, each method uses 6,400 completed solves (including anchors and selection), 38,400 field evaluations, and 12,800 reward scores. Table~\ref{tab:t2i-compute-new} gives fresh per-fit elapsed phase times on one H100, measured without queue or job-launch delays:

\begin{table}[H]
\centering
\caption{Fresh per-fit single-H100 wall-clock hours at SANA NFE 6; excludes reporting evaluations and HPC queue delays.}
\label{tab:t2i-compute-new}
\small
\begin{tabular}{@{}lrrr@{}}
\toprule
Phase & GICO & JS & BO \\
\midrule
Generation & 1.99 & 2.10 & 1.83 \\
Reward scoring & 1.12 & 1.34 & 1.22 \\
Surrogate / GP & 0.07 & 0 & 0.08 \\
Policy / search / selection & 0.02 & 0.08 & 0.03 \\
\midrule
Total & 3.20 & 3.52 & 3.16 \\
\bottomrule
\end{tabular}
\end{table}

GICO is not the lowest-cost procedure in this comparison. Its post-collection fitting and selection use saved evidence without generator calls. Tab.~\ref{tab:t2i-costs} separately records study-wide generation and scoring GPU-hours across calibration, testing, pilots, and validation; these larger totals are not per-fit costs. HPC scheduling and launch delays may further increase campaign elapsed time but are not included in the GPU-hour totals.

\clearpage

\end{document}